%% file: paper.tex
\input{preamble}

\title{textGrain: Entropy-Calibrated Watermarking\\for Language Model Text}
\author{\setlength{\unitlength}{1bp}%
\begin{picture}(468,62)(0,-2)
\put(68.000,59.000){\makebox[0pt][c]{\fontfamily{lmr}\fontsize{12}{14}\selectfont Xiang Li}}
\put(68.000,47.000){\makebox[0pt][c]{\fontfamily{lmr}\fontsize{10}{12}\selectfont University of Pennsylvania}}
\put(182.000,59.000){\makebox[0pt][c]{\fontfamily{lmr}\fontsize{12}{14}\selectfont Garrett Wen}}
\put(182.000,47.000){\makebox[0pt][c]{\fontfamily{lmr}\fontsize{10}{12}\selectfont Yale University}}
\put(279.020,59.000){\makebox[0pt][c]{\fontfamily{lmr}\fontsize{12}{14}\selectfont Xiaohong Chen}}
\put(279.020,47.000){\makebox[0pt][c]{\fontfamily{lmr}\fontsize{10}{12}\selectfont Yale University}}
\put(402.390,59.000){\makebox[0pt][c]{\fontfamily{lmr}\fontsize{12}{14}\selectfont Qi Long}}
\put(402.390,47.000){\makebox[0pt][c]{\fontfamily{lmr}\fontsize{10}{12}\selectfont University of Pennsylvania}}
\put(68.000,32.000){\makebox[0pt][c]{\fontfamily{lmr}\fontsize{12}{14}\selectfont Jiayu Bai}}
\put(68.000,20.000){\makebox[0pt][c]{\fontfamily{lmr}\fontsize{10}{12}\selectfont OpenAI}}
\put(182.000,32.000){\makebox[0pt][c]{\fontfamily{lmr}\fontsize{12}{14}\selectfont Arzav Jain}}
\put(182.000,20.000){\makebox[0pt][c]{\fontfamily{lmr}\fontsize{10}{12}\selectfont OpenAI}}
\put(279.020,32.000){\makebox[0pt][c]{\fontfamily{lmr}\fontsize{12}{14}\selectfont Florent Joly}}
\put(279.020,20.000){\makebox[0pt][c]{\fontfamily{lmr}\fontsize{10}{12}\selectfont OpenAI}}
\put(402.390,32.000){\makebox[0pt][c]{\fontfamily{lmr}\fontsize{12}{14}\selectfont Mike Lam}}
\put(402.390,20.000){\makebox[0pt][c]{\fontfamily{lmr}\fontsize{10}{12}\selectfont OpenAI}}
\put(68.000,5.000){\makebox[0pt][c]{\fontfamily{lmr}\fontsize{12}{14}\selectfont Victor Snyder-Graf}}
\put(68.000,-7.000){\makebox[0pt][c]{\fontfamily{lmr}\fontsize{10}{12}\selectfont OpenAI}}
\put(182.000,5.000){\makebox[0pt][c]{\fontfamily{lmr}\fontsize{12}{14}\selectfont Qingquan Song}}
\put(182.000,-7.000){\makebox[0pt][c]{\fontfamily{lmr}\fontsize{10}{12}\selectfont OpenAI}}
\put(279.020,5.000){\makebox[0pt][c]{\fontfamily{lmr}\fontsize{12}{14}\selectfont Minglei Zhu}}
\put(279.020,-7.000){\makebox[0pt][c]{\fontfamily{lmr}\fontsize{10}{12}\selectfont OpenAI}}
\put(402.390,5.000){\makebox[0pt][c]{\fontfamily{lmr}\fontsize{12}{14}\selectfont Weijie Su$^{*}$}}
\put(402.390,-7.000){\makebox[0pt][c]{\fontfamily{lmr}\fontsize{10}{12}\selectfont OpenAI}}
\end{picture}}
\date{December 2026}
\begin{document}
\maketitle
\renewcommand{\thefootnote}{\fnsymbol{footnote}}
\footnotetext[1]{Correspondence to \texttt{suw@openai.com}.}
\renewcommand{\thefootnote}{\arabic{footnote}}

\begin{abstract}

Text watermarking enables the detection of model-generated text by embedding a statistical signal during generation. A central challenge is to achieve reliable detection while preserving generation quality and diversity. We introduce \methodname{}, an unbiased watermarking method that balances detection power and generation diversity through a continuously adjustable budget for entropy reduction. The method is entropy-calibrated by specifying the allowable entropy reduction at each token position as a fraction of the original next-token sampling entropy. We formulate watermarking as entropy-regularized optimal transport where the regularizer is the reduction in sampling entropy, which equals the mutual information between the sampled token and keyed pseudorandomness. This formulation directly connects the watermark signal used for detection to the reduction in sampling randomness. To reduce computational cost, we develop a construction based on vocabulary blocks and integrate it with speculative sampling. Our experiments demonstrate competitive trade-offs between detection power and generation diversity across a range of settings.

\end{abstract}

\addtocontents{toc}{\protect\setcounter{tocdepth}{-1}}
\input{sections/01-introduction}
\input{sections/02-framework}
\input{sections/03-method}
\input{sections/04-main-experiments}
\input{sections/05-ablations-analyses}
\input{sections/06-discussion}
\clearpage
\appendix
\addtocontents{toc}{\protect\setcounter{tocdepth}{2}}
\renewcommand{\contentsname}{Appendix contents}
\tableofcontents
\clearpage
\crefalias{section}{suppsection}
\crefalias{subsection}{suppsection}
\crefalias{appendix}{suppsection}
\crefalias{subappendix}{suppsection}
\setcounter{section}{0}
\renewcommand{\thesection}{\Alph{section}}
\renewcommand{\thesubsection}{\thesection.\arabic{subsection}}
\renewcommand{\thesubsubsection}{\thesubsection.\arabic{subsubsection}}
\renewcommand{\theHsection}{supp.\arabic{section}}
\renewcommand{\theHequation}{supp.\Alph{section}.\arabic{equation}}
\renewcommand{\theHalgorithm}{supp.\Alph{section}.\arabic{algorithm}}
\renewcommand{\theHfigure}{supp.\Alph{section}.\arabic{figure}}
\renewcommand{\theHtable}{supp.\Alph{section}.\arabic{table}}
\counterwithin{figure}{section}
\renewcommand{\thefigure}{\thesection.\arabic{figure}}
\counterwithin{table}{section}
\renewcommand{\thetable}{\thesection.\arabic{table}}
\counterwithin{equation}{section}
\renewcommand{\theequation}{\thesection.\arabic{equation}}
\counterwithin{algorithm}{section}
\renewcommand{\thealgorithm}{\thesection.\arabic{algorithm}}
\input{tex/S1-related-work}

\input{tex/S2-transport-framework}
\input{tex/S3-block-method}
\input{tex/S4-detection-theory}
\input{tex/S5-speculative-shared-key}
\input{tex/S6-experimental-details}
\FloatBarrier
\input{tex/S7-proofs}
\FloatBarrier
\bibliographystyle{plainnat}
\bibliography{bib/chatgpt,bib/privacy,bib/stat,bib/ot,bib/experiment-datasets}
\end{document}

%% file: preamble.tex
\documentclass[11pt]{article}

\usepackage[margin=1in]{geometry}
\usepackage[T1]{fontenc}
\usepackage[utf8]{inputenc}
\usepackage{lmodern}
\usepackage{amsthm,amsmath,amsfonts,amssymb}
\usepackage{bm}
\usepackage{mathtools}
\usepackage{microtype}
\usepackage{booktabs,array,tabularx}
\usepackage[shortlabels]{enumitem}
\usepackage{algorithm}
\usepackage{algpseudocode}
\usepackage{multirow}
\usepackage[authoryear,round]{natbib}
\usepackage[colorlinks=true,citecolor=blue,linkcolor=blue,urlcolor=black]{hyperref}
\providecommand{\theHalgorithm}{\arabic{algorithm}}
\makeatletter
\providecommand{\theHALG@line}{\thealgorithm.\arabic{ALG@line}}
\makeatother
\usepackage{aliascnt}
\usepackage[capitalize,noabbrev]{cleveref}
\usepackage{graphicx}
\usepackage{capt-of}
\makeatletter
\let\textgrain@makecaption\@makecaption
\long\def\@makecaption#1#2{%
  \begingroup
  \def\textgrain@figuretype{figure}%
  \ifx\@captype\textgrain@figuretype
    \setlength{\abovecaptionskip}{4pt}%
  \fi
  \textgrain@makecaption{#1}{#2}%
  \endgroup
}
\makeatother
\usepackage{placeins}

\usepackage{xcolor,longtable}
\usepackage[normalem]{ulem}
\usepackage{fancyhdr}
\allowdisplaybreaks[3]

\theoremstyle{plain}
\newtheorem{theorem}{Theorem}[section]
\newaliascnt{proposition}{theorem}
\newtheorem{proposition}[proposition]{Proposition}
\aliascntresetthe{proposition}
\newaliascnt{lemma}{theorem}

\aliascntresetthe{lemma}
\newaliascnt{corollary}{theorem}
\newtheorem{corollary}[corollary]{Corollary}
\aliascntresetthe{corollary}
\newaliascnt{conjecture}{theorem}

\aliascntresetthe{conjecture}

\theoremstyle{definition}
\newaliascnt{definition}{theorem}
\newtheorem{definition}[definition]{Definition}
\aliascntresetthe{definition}
\newaliascnt{assumption}{theorem}
\newtheorem{assumption}[assumption]{Assumption}
\aliascntresetthe{assumption}
\newaliascnt{workinghypotheses}{theorem}
\newtheorem{workinghypotheses}[workinghypotheses]{Working hypotheses}
\aliascntresetthe{workinghypotheses}
\newaliascnt{example}{theorem}

\aliascntresetthe{example}
\newaliascnt{remark}{theorem}
\newtheorem{remark}[remark]{Remark}
\aliascntresetthe{remark}

\newcommand{\R}{\mathbb R}
\newcommand{\E}{\mathbb E}
\newcommand{\PP}{\mathbb P}
\newcommand{\1}{\mathbf 1}
\newcommand{\bP}{\boldsymbol P}
\newcommand{\bu}{\boldsymbol u}
\newcommand{\Voca}{\mathcal V}

\newcommand{\rd}{\,\mathrm d}
\newcommand{\KL}[2]{D_{\mathrm{KL}}\!\left(#1\middle\|#2\right)}
\newcommand{\TV}{\mathrm{TV}}
\newcommand{\Var}{\operatorname{Var}}

\newcommand{\supp}{\operatorname{supp}}

\newcommand{\Bern}{\operatorname{Bern}}
\newcommand{\argmax}{\operatorname*{arg\,max}}
\newcommand{\argmin}{\operatorname*{arg\,min}}

\newcommand{\methodname}{textGrain}

\crefname{assumption}{assumption}{assumptions}
\crefname{workinghypotheses}{working hypotheses}{working hypotheses}
\Crefname{workinghypotheses}{Working hypotheses}{Working hypotheses}
\crefname{definition}{definition}{definitions}
\crefname{remark}{remark}{remarks}
\crefname{suppsection}{Appendix}{Appendices}
\Crefname{suppsection}{Appendix}{Appendices}

\makeatletter
\AtBeginDocument{\def\theHALG@line{\theHalgorithm.\arabic{ALG@line}}}
\makeatother

\newif\ifshowexperimentnotes
\showexperimentnotesfalse

\usepackage{xcolor}

%% file: sections/01-introduction.tex
\section{Introduction}

The widespread use of large language models (LLMs) in education, scientific writing, and journalism has created a pressing need to identify the origin of generated text.
This need is underscored by the European Commission's 2026 guidance on marking and detecting LLM-generated content under the European Union Artificial Intelligence Act \citep{eu2026transparencyguidelines}.
Watermarking offers a principled approach by embedding a statistical signal during generation \citep{kirchenbauer2023watermark,scott2023watermarking,dathathri2024scalable}.
A language model generates text sequentially, sampling each token from a next-token prediction (NTP) distribution determined by the preceding text. A watermark modifies this sampling step so that the sampled token depends on pseudorandom numbers derived from a secret key and the preceding context. Given the text and the key, a detector can reconstruct these pseudorandom numbers and test whether the observed tokens depend on them, without access to the LLM \citep{li2024statistical}.

Modifying the sampling process can affect both the quality and diversity of generated text.
A watermark is \textit{unbiased} if, at any fixed context, averaging its next-token distribution over the keyed pseudorandomness recovers the original NTP distribution \citep{hu2023unbiased,li2024statistical,dathathri2024scalable}. In practice, however, a key is often reused across responses, and unbiasedness alone does not ensure that sampling remains random under a fixed key. For example, Gumbel-max watermarking selects the token with the largest sum of its log-probability and a keyed pseudorandom Gumbel variable \citep{scott2023watermarking}. At a fixed context and key, these Gumbel variables are fixed, making token selection deterministic. Repeated generation from the same prompt can therefore produce identical responses \citep{kuditipudi2023robust,he2025empirical}. This loss of diversity limits applications that require distinct answers or solutions to the same prompt, including best-of-$n$ generation, which selects the best among $n$ sampled solutions \citep{expgsm8k}.

Preserving diversity requires retaining randomness in token sampling after the key is fixed. Detection, in turn, relies on dependence between the sampled tokens and the keyed pseudorandomness. If they are independent, there is no watermark signal to detect; if the keyed pseudorandomness determines every token, no sampling randomness remains. Recent methods balance these requirements in different ways.
SynthID-Text uses keyed scores to conduct tournaments among randomly sampled candidate tokens, with additional tournament layers increasing the influence of these scores on token selection \citep{dathathri2024scalable}.
TextSeal applies Gumbel-max watermarking with two keys and randomly selects between them according to a routing probability \citep{sander2026textseal}.
These parameters allow generation diversity to vary, but their effects depend on the model's NTP distribution, and their values are not directly comparable across methods.
Higher detection power may therefore reflect a greater reduction in sampling randomness.
Comparing methods at the same level of retained sampling diversity requires a common and interpretable measure of this reduction.

In this work, we quantify the loss of sampling diversity through the average reduction in next-token entropy induced by watermarking. This reduction is the difference between the original NTP entropy and the conditional sampling entropy averaged over keyed pseudorandomness.
An unbiased watermark naturally defines a coupling between the original NTP distribution and the distribution of keyed pseudorandomness \citep{li2024statistical,xie2024debiasing,tsur2025optimized,tsur2025heavywater,he2025theoretically,gloaguen2026unified}. Under this representation, the average entropy reduction equals the mutual information between the sampled token and the keyed pseudorandomness. Equivalently, it is the Kullback--Leibler (KL) divergence between their joint distribution and the product of its marginals. This identity relates the statistical dependence introduced for detection to the reduction in sampling randomness.

Building on this formulation, we introduce \methodname{}, an unbiased watermark constructed by solving an entropy-regularized optimal transport (OT) problem in which the KL divergence serves as the regularizer \citep{peyre2019computational,nutz2022introduction}. The transport cost favors token--pseudorandomness pairs that contribute to the detection signal, while the regularizer controls the associated entropy reduction.
At each token position, a user-specified parameter sets a budget for entropy reduction as a fraction of the original NTP entropy, making the watermark \textit{entropy-calibrated}. This parameter has the same interpretation across token positions and allows model providers to adjust the budget continuously when balancing detection power and generation diversity. To reduce the cost of solving the OT problem, we construct the coupling over keyed vocabulary blocks and sample within the selected block in proportion to the model's original token probabilities. This block construction reduces computational cost while preserving unbiasedness.
It also supports integration with speculative sampling, a widely used technique for accelerating language model inference \citep{leviathan2023fast,chen2023accelerating}.

Our experiments show that \methodname{} achieves competitive trade-offs between detection power and generation diversity across models and generation settings. At comparable detection power, it often retains more sampling entropy and generally produces more diverse responses than several existing watermarks. As of December 2026, OpenAI applies \methodname{} to eligible text outputs from ChatGPT and Codex in the European Union. API customers worldwide can opt in to \methodname{} for supported models.

%% file: sections/02-framework.tex
\section{Framework: watermarking as OT}\label{sec:framework-main}

\paragraph{Sampling and coupling.}
Given a token sequence $w_{1:n}$ over a vocabulary $\mathcal V$, let $\boldsymbol P_t$ denote the NTP distribution determined by the prefix $w_{1:t-1}$. At position $t$, the watermark uses a pseudorandom value $\Xi_t$ derived from the secret key and a window of up to $L_{\rm ctx}$ preceding tokens, where $L_{\rm ctx}$ is a positive integer. For a single position, we suppress $t$ and write $\boldsymbol P$, $\Xi$, and $W$ for the NTP distribution, keyed pseudorandomness, and sampled token. At a fixed prefix, a randomly drawn key induces a distribution $\mu$ over $\Xi$. Averaging over keys means averaging over $\Xi\sim\mu$, whereas fixing the keyed pseudorandomness means conditioning on $\Xi$.

A watermark is unbiased if averaging its conditional token distribution over $\Xi\sim\mu$ recovers $\boldsymbol P$. Thus the joint distribution of $(W,\Xi)$ has marginals $\boldsymbol P$ and $\mu$. We call this joint distribution a coupling $\pi$ and write $\Pi(\boldsymbol P,\mu)$ for the set of all such couplings. Once $\Xi=\xi$ is fixed, the sampling distribution is $\pi(\cdot\mid\Xi=\xi)$, abbreviated as $\pi(\cdot\mid\xi)$. Unwatermarked sampling corresponds to the independent coupling $\boldsymbol P\otimes\mu$, for which $\pi(\cdot\mid\xi)=\boldsymbol P$ for every $\xi$ \citep{li2024statistical}. A watermark makes $\pi(\cdot\mid\xi)$ depend on $\xi$ while preserving its average over $\mu$.

\paragraph{Regularized optimal transport.}
OT selects a coupling by minimizing its expected cost subject to fixed marginals \citep{peyre2019computational}. We assign each token--pseudorandomness pair a cost $c(w,\xi)$, with smaller values for pairs favored by the watermark. To limit dependence, we penalize departure from the independent coupling using the KL divergence \citep{kullback1951information,cover2006elements},
\[
\KL{\pi}{\boldsymbol P\otimes\mu}=\int\log\!\left(\frac{\rd\pi}{\rd(\boldsymbol P\otimes\mu)}\right)\rd\pi.
\]
All logarithms are natural and the ratio $\frac{\rd\pi}{\rd(\boldsymbol P\otimes\mu)}$ compares the joint distribution with the distribution obtained under independence.
With a regularization parameter $\lambda>0$, we choose
\begin{equation*}
\pi_\lambda\in\argmin_{\pi\in\Pi(\boldsymbol P,\mu)}\{\E_\pi c(W,\Xi)+\lambda\KL{\pi}{\boldsymbol P\otimes\mu}\}.
\end{equation*}
The cost favors particular token--pseudorandomness pairs, while the KL penalty limits the resulting dependence. The marginal constraints preserve the NTP distribution after averaging over keys.

Appendix~\ref{app:transport-framework} extends this formulation to general $f$-divergences. Within this framework, several existing watermarks arise from specific choices of the pseudorandom distribution, cost and regularizer (Appendix~\ref{sec:existing-costs}). Appendix~\ref{sec:divergence-endpoints} further characterizes the limiting behavior of the optimal coupling as $\lambda\to0$ and $\lambda\to\infty$.

\paragraph{Information and entropy.}
The coupling determines how much sampling randomness remains once the keyed pseudorandomness is fixed. We measure uncertainty in the original NTP distribution by its Shannon entropy, $H(\boldsymbol P)=-\sum_{w\in\mathcal V}P_w\log P_w$, with the convention $0\log0=0$.
Given $\Xi=\xi$, the conditional sampling entropy is $H\{\pi(\cdot\mid\xi)\}$. Averaging over $\Xi$ gives the average retained entropy, equal to the \emph{conditional entropy} $H_\pi(W\mid\Xi)=\E_\Xi H\{\pi(\cdot\mid\Xi)\}$. The reduction from the original entropy is the \emph{mutual information}, denoted by $I_\pi(W;\Xi)$, which measures dependence between the token and the keyed pseudorandomness. For every coupling with marginals $\boldsymbol P$ and $\mu$, this reduction also equals the KL divergence from independence \citep{cover2006elements}:
\[
\KL{\pi}{\boldsymbol P\otimes\mu}=I_\pi(W;\Xi)=H(\boldsymbol P)-\E_\Xi H\{\pi(\cdot\mid\Xi)\}.
\]
The KL divergence thus equals the average entropy loss caused by watermarking.

%% file: sections/03-method.tex
\section{textGrain: watermarking with block OT}\label{sec:our-method}

\FloatBarrier

\subsection{Watermark embedding}
\begin{figure}[!htbp]
	\centering\includegraphics[width=\linewidth]{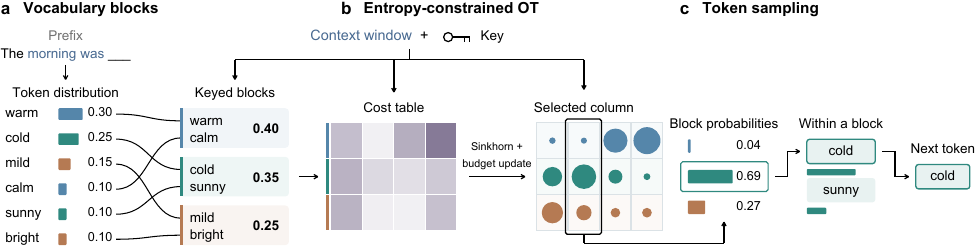}
\caption{\textbf{Embedding a watermark with block OT.}
	\textbf{a,} The key and context window determine how tokens are grouped into blocks, shown in different colors. Each block's probability is the sum of its tokens' NTP probabilities.
	\textbf{b,} OT uses the cost table to construct a coupling under the entropy budget. Darker cells indicate lower costs, and larger circles indicate higher joint probabilities. The four columns each have probability $1/4$.
	\textbf{c,} Normalizing a keyed column gives the probabilities for sampling a block. A token is then sampled within the selected block in proportion to its original NTP probability.
	The blue tokens show the two-token context window used by the watermark in this example.}
\label{fig:block-overview}
\end{figure}

We apply OT to blocks of tokens to reduce computational cost while retaining relative token probabilities within each block. An entropy budget limits the average loss of sampling entropy to a fraction $\beta\in[0,1]$ of the NTP entropy. \Cref{fig:block-overview} illustrates the construction: (a) partition the vocabulary, (b) construct a coupling under the budget, then (c) sample a block and a token. Algorithm~\ref{alg:main-block} summarizes the embedding procedure at a single position.

\begin{algorithm}[t]
\caption{Embedding a watermark with block OT and an entropy budget}\label{alg:main-block}
\begin{algorithmic}[1]
\Require NTP distribution $\boldsymbol P$, secret key, context window, block count $B$, column count $m$, and target entropy-loss fraction $\beta$
\State Construct the keyed partition $g$
\State Aggregate the block probabilities using \eqref{eq:overview-block-mass}
\State Generate the cost table $c(b,j)=-G_{bj}$ from standardized Gumbel variables
\State Compute a coupling with the prescribed marginals, targeting loss $\beta H(\boldsymbol P)$ using Algorithm~\ref{alg:accelerated-ot}.
\State Select the keyed column $J$, then sample a block and token using \eqref{eq:overview-lift}
\end{algorithmic}
\end{algorithm}

\paragraph{Vocabulary blocks.}
Let $\boldsymbol P$ be the NTP distribution after any temperature scaling, top-$k$ truncation or top-$p$ (nucleus) truncation \citep{holtzman2020curious}, and let $\mathcal A=\{w:P_w>0\}$ be its support. For a chosen number of blocks $B$, write $[B]=\{1,\ldots,B\}$. A keyed partition $g:\mathcal V\to[B]$ assigns each token to a block. The partition depends only on the key and context window, so the detector can reconstruct it without access to $\boldsymbol P$. The block probabilities are
\begin{equation}\label{eq:overview-block-mass}
P_b^{\rm blk}=\sum_{w\in\mathcal A:g(w)=b}P_w,\qquad b\in[B].
\end{equation}

\paragraph{Coupling under an entropy budget.}
We couple the block distribution $\boldsymbol P^{\rm blk}$ to $m$ equally likely columns. The coupling $\boldsymbol\pi$ assigns joint probability $\pi(b,j)$ to each pair $(b,j)\in[B]\times[m]$. Its row sums equal the block probabilities $P_b^{\rm blk}$, and each column sums to $1/m$. These constraints ensure that selecting a column uniformly and then sampling a block from its conditional distribution recovers $\boldsymbol P^{\rm blk}$ on average.

To guide the choice of coupling, we assign a pseudorandom cost to each block--column pair. The key and context window generate standard Gumbel variables $Z_{bj}$ with distribution function $F_G(z)=\exp\{-\exp(-z)\}$. We standardize them as $G_{bj}=(Z_{bj}-\gamma)/(\pi/\sqrt6)$, giving zero mean and unit variance, where $\gamma$ is the Euler--Mascheroni constant and $\pi\approx3.14159$ is the mathematical constant. Setting $c(b,j)=-G_{bj}$ makes lower-cost pairs correspond to larger Gumbel values. Under an idealized pseudorandomness assumption, the $Z_{bj}$ at each context are independent standard Gumbel variables.\footnote{This assumption means that, when the key is drawn randomly from its prescribed distribution, distinct contexts generate independent draws, while repeated contexts reuse the same values. The partition, cost table and column selection use distinct input labels in the keyed pseudorandom construction, so their outputs are treated as mutually independent under this idealization. See \Cref{ass:idealized-pseudorandomness}.}

We limit the dependence introduced by this coupling through an entropy budget. Write $\boldsymbol u_m=(1/m,\ldots,1/m)$ as the uniform distribution over $[m]$. Because relative probabilities within each block are unchanged, $\KL{\boldsymbol\pi}{\boldsymbol P^{\rm blk}\otimes\boldsymbol u_m}$ equals the average loss of NTP entropy across columns.
We therefore minimize the expected cost subject to an upper bound $\beta H(\boldsymbol P)$ on this loss:
\begin{equation}\label{eq:overview-block-budget}
	\min_{\boldsymbol\pi\in\Pi(\boldsymbol P^{\rm blk},\boldsymbol u_m)}
	\sum_{b=1}^B\sum_{j=1}^m\pi(b,j)c(b,j)
	\quad\text{subject to}\quad
	\KL{\boldsymbol\pi}{\boldsymbol P^{\rm blk}\otimes\boldsymbol u_m}
	\leq\beta H(\boldsymbol P).
\end{equation}
Introducing a nonnegative multiplier $\lambda \ge 0$ for the constraint gives the regularized problem:
\begin{equation}\label{eq:overview-block-ot}
	\boldsymbol\pi_\lambda\in
	\argmin_{\boldsymbol\pi\in\Pi(\boldsymbol P^{\rm blk},\boldsymbol u_m)}
	\left\{
	\sum_{b=1}^B\sum_{j=1}^m\pi(b,j)c(b,j)
	+\lambda\KL{\boldsymbol\pi}{\boldsymbol P^{\rm blk}\otimes\boldsymbol u_m}
	\right\}.
\end{equation}
The constrained and regularized formulations in \eqref{eq:overview-block-budget} and \eqref{eq:overview-block-ot} are equivalent for a suitable choice of $\lambda$ under mild regularity conditions (see \cref{prop:lambda-budget}). The target fraction $\beta$ specifies how much of the NTP entropy may be lost, while the regularization parameter $\lambda$ controls the penalty on that loss. Larger $\lambda$ generally leads to less entropy loss and is therefore used to target smaller $\beta$ (see Proposition~\ref{prop:main-information-monotone}). A zero budget forces independence, whereas a positive budget need not be fully used, as the marginals constrain the attainable loss.

\paragraph{Numerical solution and configuration.}
We solve the regularized OT problem in \eqref{eq:overview-block-ot} by alternating a single step of Sinkhorn iteration with an adjustment of $\lambda$ toward the target entropy-loss fraction. A Sinkhorn iteration rescales the rows of the current candidate coupling matrix to match the block probabilities $\boldsymbol P^{\rm blk}$, then rescales its columns to sum to $1/m$ \citep{cuturi2013sinkhorn}. Since the column update can change the row sums, a marginal correction is used to enforce both marginal constraints before evaluating the entropy loss and sampling \citep[Algorithm~2]{altschuler2017nearlinear}. The solver stops when the achieved entropy-loss fraction is within tolerance of the target $\beta$, or after $N_{\rm it}$ iterations. At termination, marginal correction ensures that the returned coupling preserves unbiasedness regardless of $N_{\rm it}$. With too few iterations, the achieved entropy-loss fraction may differ from $\beta$ by more than the specified tolerance. Nevertheless, our experiments show that even a small number of iterations can yield a detectable watermark signal. Algorithm~\ref{alg:accelerated-ot} in Appendix~\ref{sec:block-method} gives the full algorithm.

The tuple $(B,m,N_{\rm it},\beta)$ specifies the watermark configuration: the block count, column count, maximum number of solver iterations, and target entropy-loss fraction, respectively. The cost table has $B$ rows and $m$ columns. In the full-vocabulary configuration, each token has its own block, so $B=|\Voca|$. Smaller $B$ reduces the size of the OT problem by grouping tokens.

\paragraph{Token sampling.}
Let $\boldsymbol\pi^\star$ denote the coupling returned by Algorithm~\ref{alg:accelerated-ot} for target entropy-loss fraction $\beta$. The key and context window select a column $J$. Under the idealized pseudorandomness assumption, $J$ is uniform over $[m]$ given the partition and cost table. If $J=j$, we sample a block $b$ with probability $r(b\mid j)=m\pi^\star(b,j)$, then sample a token within that block in proportion to its original NTP probability. This gives the conditional token distribution $\boldsymbol Q(\cdot\mid j)$:
\begin{equation}\label{eq:overview-lift}
	Q(w\mid j)=m\pi^\star\{g(w),j\}\frac{P_w}{P_{g(w)}^{\rm blk}},\qquad w\in\mathcal A,
\end{equation}
with $Q(w\mid j)=0$ outside $\mathcal A$.
In this construction, taking expectation over $J$ recovers the NTP distribution: $m^{-1}\sum_jQ(w\mid j)=P_w$.
Moreover, the average retained entropy is
\[
\E_J H\{\boldsymbol Q(\cdot\mid J)\}
=\frac1m\sum_{j=1}^m H\{\boldsymbol Q(\cdot\mid j)\}
=H(\boldsymbol P)
-\KL{\boldsymbol\pi^\star}{\boldsymbol P^{\rm blk}\otimes\boldsymbol u_m}.
\]
A coupling satisfying \eqref{eq:overview-block-budget} thus retains at least a fraction $1-\beta$ of NTP entropy on average across columns.

\paragraph{Compatibility with speculative sampling.}
To accelerate watermarked generation, \methodname{} can be combined with speculative sampling \citep{leviathan2023fast,chen2023accelerating}. In speculative sampling, a smaller draft model proposes several tokens, which a larger target model evaluates in parallel in a single forward pass to determine which to accept. Both models apply \methodname{} using a shared secret key, and the block construction reduces the watermarking cost for each model. One can further use block verification to jointly evaluate the draft tokens and determine how many consecutive tokens to retain. It retains at least as many draft tokens on average as standard token-by-token verification and can reduce the number of target-model calls needed for generation \citep{hu2024accelerated,sun2025blockverification}. Appendix~\ref{sec:shared-key-speculative} gives the full algorithm and its guarantees.

\FloatBarrier

\subsection{Watermark detection}\label{sec:methods-detection}
\begin{figure}[!htbp]
\centering\includegraphics[width=\linewidth]{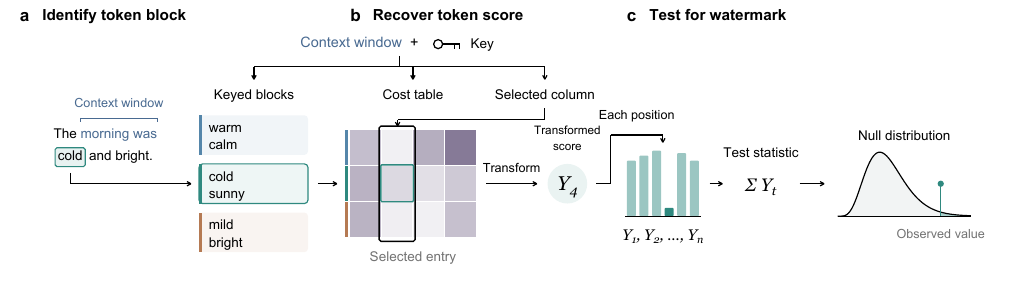}
\caption{\textbf{Detecting the watermark from the observed text.}
	\textbf{a,} The detector identifies the block containing the observed token. Blue text shows the two-token watermark context window used in this example.
	\textbf{b,} The key and context window reconstruct the cost table and selected column (black outline). The observed entry (jade outline) is transformed into the score $Y_4$ for the token \texttt{cold}.
	\textbf{c,} Scores from the retained positions are summed and compared with the distribution expected for unwatermarked text.}
\label{fig:block-detection}
\end{figure}

\paragraph{Reconstructing the scores.}
The coupling favors block--column pairs with smaller costs, so detection tests whether the observed tokens produce smaller costs than expected without watermarking (Figure~\ref{fig:block-detection}).
 Using the same tokenizer and watermark configuration as generation, the detector reconstructs the partition, cost table and selected column from the key and context window. The observed token identifies its block, which together with the selected column determines the cost. This requires neither the coupling nor access to the generating model or entropy budget.

\paragraph{Detection statistic and calibration.}
Let $c_t$ be the reconstructed cost at scored position $t$. Reversing the standardization recovers the original Gumbel value $Z_t=\gamma-(\pi/\sqrt6)c_t$. We transform these values into detection scores and sum them \citep{scott2023watermarking}:
\begin{equation}
\label{eq:test-score}
Y_t=-\log\{1-F_G(Z_t)\},\qquad S_n=\sum_{t=1}^nY_t,
\end{equation}
where $n$ is the number of scored positions. Smaller costs give larger scores, so a large value of $S_n$ provides evidence of watermarking. We also evaluate the proxy-entropy-weighted statistic $\sum_t\omega_tY_t$ from \citet{sander2026textseal}. Its weight $\omega_t$ increases with the NTP entropy at position $t$, which is estimated by an open-source proxy model.

Our default calibration uses Monte Carlo simulation with $M=10{,}000$ independent keys unless otherwise stated, drawing keys from the same distribution as the tested key while keeping the observed text fixed \citep{kuditipudi2023robust,piet2023mark}. For both the tested key and each simulated key, we reconstruct the scores and retain only the first occurrence of each (context window, block) pair to avoid counting repeated table entries. The simulated statistics determine the upper-tail threshold at the chosen false positive rate (FPR) $\alpha$, and we declare a watermark when the statistic under the tested key exceeds this threshold. Under the idealized pseudorandomness assumption, the unweighted sum after deduplication follows a Gamma distribution for unwatermarked text. Monte Carlo calibration does not require independent exponential scores. Appendix~\ref{sec:detection-thresholds} gives the calibration rule and its false positive guarantee. Increasing $\beta$ allows more entropy loss and can improve detection power at the expense of diversity. Appendix~\ref{sec:theoretical-pareto} characterizes this trade-off under a Gaussian likelihood-ratio limit.

%% file: sections/04-main-experiments.tex
\FloatBarrier
\section{Main experiments}
\label{sec:experiment-settings}
We evaluate the trade-off between watermark detection and generation diversity, then examine whether \methodname{} changes performance across tasks and reasoning settings.

\subsection{Models, datasets, and baselines}
\label{sec:main-experiment-setup}

\paragraph{Models and generation.}
Unless otherwise stated, experiments use GPT-5.6 Sol \citep{openai2026gpt56} without speculative sampling, with temperature $1.0$, top-$p = 1.0$, and top-$k = 100$. We evaluate 1,000 distinct questions randomly sampled from the KILT ELI5 validation split \citep{expeli5}. Every watermarking scheme is evaluated on the same set of questions, and each method's watermark key configuration is held fixed across all questions and generation attempts. We use a watermark context length of $L_{\rm ctx}=3$ native model tokens.
We analyze the first 300 native model tokens of each response. Responses shorter than 300 tokens are discarded and not regenerated.

\paragraph{Baselines and parameters.}

We compare \methodname{} with SynthID-Text \citep{dathathri2024scalable} and TextSeal \citep{sander2026textseal}, varying the number of tournament layers $L_{\mathrm{layer}}$ for SynthID-Text and the key-switching probability $p_{\rm mix}$ for TextSeal. For \methodname{}, we vary the target entropy-loss fraction $\beta$ and report three configurations: $(B, m, N_{\rm it}) = (32, 64, 5)$, $(32, 64, 20)$, and $(|\Voca|, 64, 20)$. The last is the full-vocabulary configuration, in which each block contains a single token. Unwatermarked generation serves as the diversity reference. Figure~\ref{fig:ordinary-tradeoff-current} reports detection power at a nominal false positive rate of 1\%. Appendix~\ref{app:experiment-calibration} describes how the thresholds are calibrated.

\subsection{Detectability--diversity trade-off}
\label{sec:detectability-diversity}

\paragraph{Diversity metrics.}
We now examine the detectability--diversity trade-off of \methodname{} and compare it with the baselines. We quantify generation diversity with two metrics.
The first is Self-BLEU-4, which measures the $n$-gram overlap, for
$n = 1, \dots, 4$, among responses generated for the same question
\citep{zhu2018texygen}. For each question, we make 20 generation
attempts with different random seeds and keep the responses that meet
the length requirement above. Each retained response is scored against
the other retained responses to the same question, and the scores are
averaged. A lower Self-BLEU-4 indicates less overlap and therefore
greater diversity. The second is empirical entropy retention, denoted by $\widehat R_n$, evaluated at $n=300$ tokens per response. This metric
is the ratio of total conditional sampling entropy to total original
NTP entropy across the evaluated responses. It measures how much sampling randomness the
watermark preserves, and it ties the empirical comparison directly to
our entropy-based formulation of diversity.
Appendix~\ref{app:experiment-diversity} details the metric
computations.

\begin{figure}[!htbp]
\centering
\includegraphics[width=\linewidth]{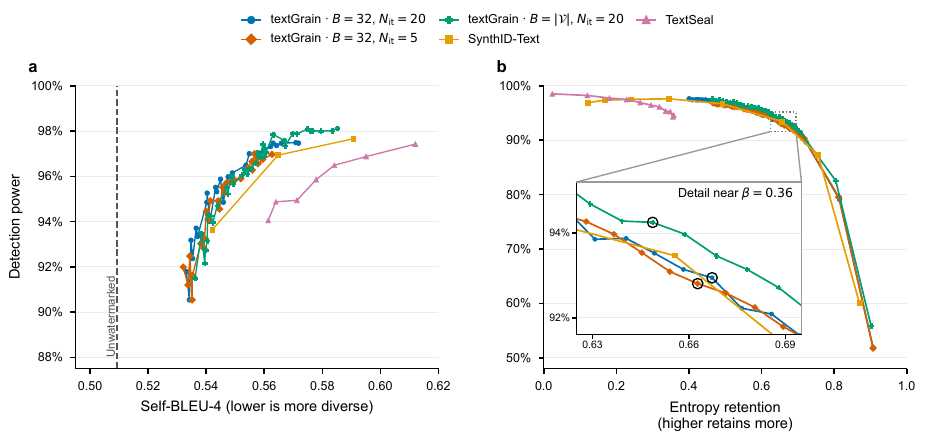}
\caption{\textbf{Trade-off between detection power and generation
diversity.}
\textbf{a},~Detection power versus Self-BLEU-4 for \methodname{},
SynthID-Text and TextSeal. The dashed line marks unwatermarked generation.
\textbf{b},~Detection power versus entropy retention. The
gray box marks the region enlarged in the inset. Circles mark the three
\methodname{} configurations at $\beta = 0.36$.
Each \methodname{} curve varies $\beta$ continuously, whereas each
SynthID-Text point corresponds to an integer $L_{\mathrm{layer}}$.}
\label{fig:ordinary-tradeoff-current}
\end{figure}

\paragraph{Detectability--diversity trade-off results.}

At comparable detection power, \methodname{} generally attains lower
Self-BLEU-4 than the TextSeal settings tested and remains competitive
with SynthID-Text (Figure~\ref{fig:ordinary-tradeoff-current}a). Across
the high-power range shown, stronger detection comes with higher
Self-BLEU-4 for all methods. The comparison thus reveals both the
diversity cost of a stronger watermark and the more favorable balance
that \methodname{} strikes relative to the baselines.

Entropy retention gives a consistent picture
(Figure~\ref{fig:ordinary-tradeoff-current}b). At comparable detection
power, \methodname{} retains more sampling entropy than TextSeal and
follows a trend similar to that of SynthID-Text. In this experiment,
TextSeal reaches a maximum entropy retention of 35.82\% at
$p_{\rm mix} = 0.5$, where the two keys are selected with equal
probability, whereas \methodname{} and SynthID-Text also cover higher
retention levels.   \methodname{} and SynthID-Text differ in how the trade-off is
parameterized. SynthID-Text adjusts watermark strength through the
integer number of tournament layers $L_{\mathrm{layer}}$, which yields
a discrete set of operating points. \methodname{} instead sets the
target entropy-loss fraction $\beta$ continuously, so intermediate
levels of entropy reduction can be targeted directly.

At $\beta = 0.36$, the two $B = 32$ configurations retain 66.27\% and
66.72\% of the original NTP entropy, with detection powers of 92.80\%
and 92.94\% for $N_{\rm it} = 5$ and $20$, respectively. The
full-vocabulary configuration retains 64.87\% with a detection power of
94.25\%, comparable to the 94.62\% power of TextSeal at
$p_{\rm mix} = 0.5$ at a higher entropy retention. Among the
\methodname{} configurations at the same $\beta$, the higher power of
the full-vocabulary configuration comes at the cost of lower entropy
retention. The inset highlights these differences, while the full
curves allow comparison at matched entropy retention. We observe
similar trade-offs with the open-weight Qwen3-8B model, where settings
with similar Self-BLEU-4 scores can differ in entropy retention
(Appendix~\ref{app:qwen-tradeoffs}).

\begin{figure}[!htbp]
\centering
\includegraphics[width=\linewidth]{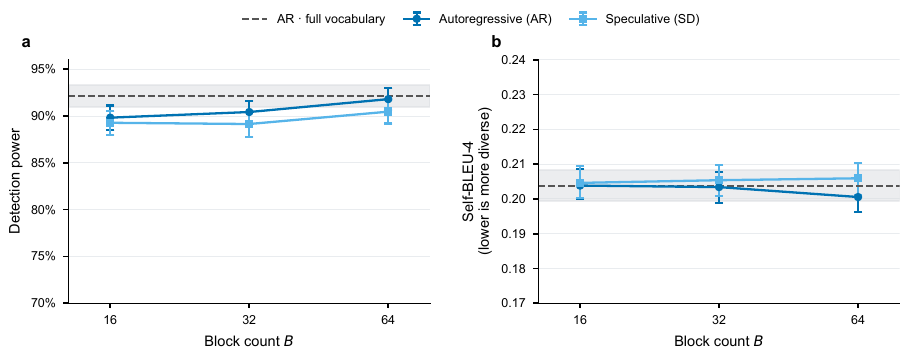}
\caption{\textbf{Detection power and diversity under speculative
sampling.} Detection power and Self-BLEU-4 of \methodname{} as a
function of the block count $B$, under direct AR and SD generation. The dashed line and shaded band show the
full-vocabulary AR reference. Error bars and shaded bands are 90\%
confidence intervals from 20,000 prompt-paired bootstrap resamples. Self-BLEU-4 here compares two complete responses per question
and is not directly comparable with Figure~\ref{fig:ordinary-tradeoff-current}a.}
\label{fig:speculative-current}
\end{figure}

\paragraph{Speculative sampling.}
We next ask whether the detection power and diversity of \methodname{}
carry over to speculative sampling. Under the idealized pseudorandomness
assumption, shared-key speculative sampling preserves both unbiasedness
and the average retained entropy. We compare autoregressive (AR) and speculative (SD) generation on 1,000 KILT ELI5 questions with GPT-5.6 Sol \citep{openai2026gpt56} as the target model, generating two responses per question at each block count $B \in \{16, 32, 64\}$ to compute Self-BLEU-4.
We set $(m, N_{\rm it}, \beta) = (64, 5, 0.36)$ for \methodname{}, and include
full-vocabulary AR as a reference.
Appendix~\ref{app:experiment-reporting} gives the generation settings.

Figure~\ref{fig:speculative-current} shows that AR and SD achieve
similar detection power and Self-BLEU-4 at all three block counts.
Increasing $B$ to $64$ brings detection power closer to the full-vocabulary
reference. Self-BLEU-4 varies little across the tested block counts under
both AR and SD. These results indicate that
the detectability--diversity trade-off of \methodname{} is largely
preserved under speculative sampling, supporting its integration
into accelerated LLM inference.

\subsection{Performance across tasks and reasoning settings}
\label{sec:quality-benchmarks}

\begin{figure}[!htbp]
\centering
\includegraphics[width=\linewidth]{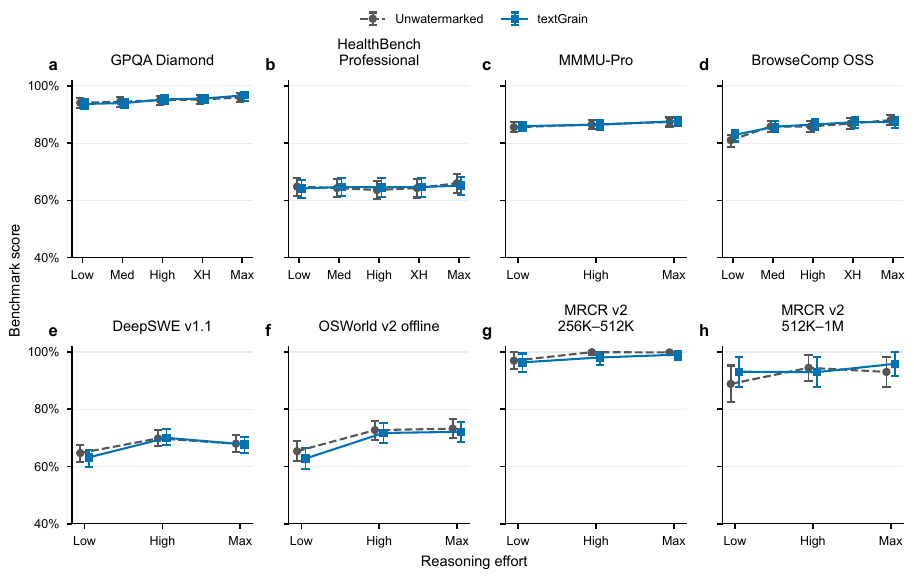}
\caption{\textbf{Task performance across reasoning levels.}
Benchmark scores for GPT-6 Astra with and without \methodname{} in
Standard reasoning mode across reasoning-effort levels. Gray circles
denote unwatermarked generation and blue squares denote \methodname{}.
Med and XH denote medium and extra-high effort, respectively. Error
bars show the reported 90\% confidence intervals, truncated at 100\%
where necessary.}
\label{fig:benchmark-reasoning-current}
\end{figure}

To assess whether \methodname{} affects task performance, we evaluate
GPT-6 Astra \citep{openai2026gpt6astra} with and without
\methodname{} on benchmarks spanning four categories. For
domain-specific question answering, we use GPQA Diamond for science
\citep{expgpqa} and HealthBench Professional for clinical tasks
\citep{exphealthbenchprofessional}. For multimodal reasoning, we use
MMMU-Pro \citep{expmmmupro}. For agentic tasks, we use BrowseComp OSS
for browsing \citep{expbrowsecomp}, DeepSWE v1.1 for software
engineering \citep{expdeepswe}, and OSWorld v2 offline for computer use
\citep{exposworld}. We run DeepSWE using our own evaluation software. For
long-context retrieval, we use MRCR v2 at two context-length ranges
\citep{expmrcr}. All benchmarks are run in Standard reasoning mode at
low, high, and max reasoning effort, with medium and extra-high effort
added for GPQA Diamond, HealthBench Professional, and BrowseComp OSS.
Across these benchmarks, \methodname{} uses the fixed configuration
$(B, m, N_{\rm it}, \beta) = (32, 64, 5, 0.36)$.
Response generation uses temperature $1.0$ and top-$p = 1.0$, and scoring and
generation protocols follow each benchmark.

Figure~\ref{fig:benchmark-reasoning-current} shows that \methodname{} and
unwatermarked scores remain close across all benchmarks and
reasoning-effort levels. On GPQA Diamond, HealthBench Professional, and
MMMU-Pro, the two curves nearly coincide, with small observed score differences across
reasoning-effort levels. On BrowseComp OSS, \methodname{} retains the
gain from low to higher reasoning effort, and on DeepSWE and OSWorld it
follows the same broad trends. On MRCR, both context-length ranges
maintain high scores, with wider uncertainty at the longer range.
Together, these results suggest that the tested watermark configuration
preserves task performance across a range of capabilities, not only on
the open-ended generation task used to measure diversity.
Further details of the experimental setup are provided in
Appendix~\ref{app:experiment-benchmarks}.

\begin{figure}[!htbp]
\centering
\includegraphics[width=\linewidth]{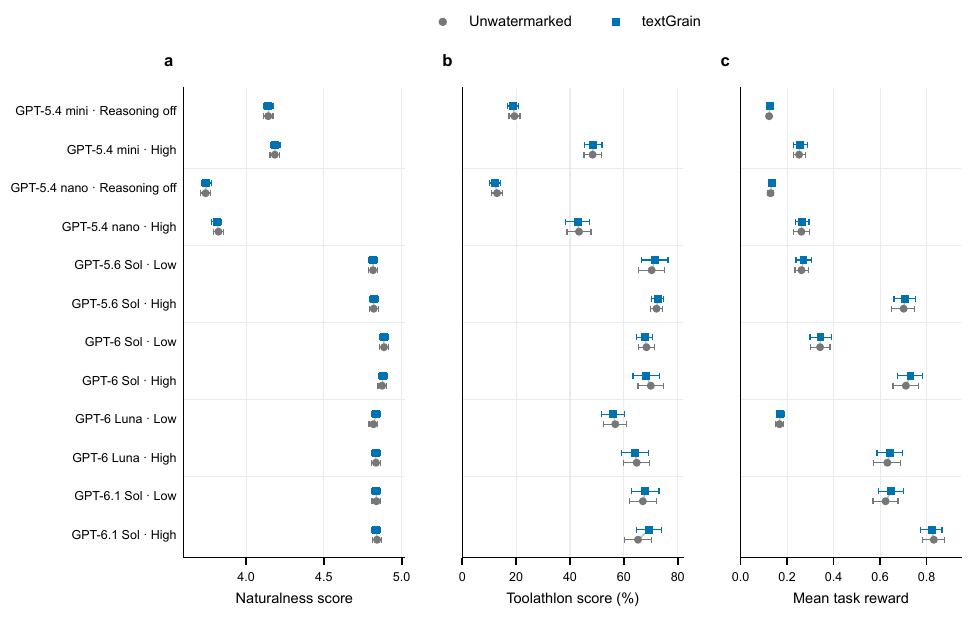}
\caption{\textbf{Additional capabilities across model families.}
\textbf{a},~Text naturalness on its native rating scale.
\textbf{b},~Toolathlon mean task score (\%).
\textbf{c},~Multilingual software-engineering mean task reward.
Each row identifies a model and reasoning-effort setting. Gray circles
and blue squares denote unwatermarked and \methodname{} means,
respectively. Horizontal bars show the reported intervals.}
\label{fig:additional-model-evaluations}
\end{figure}

\subsection{Additional capabilities across model families}
\label{sec:additional-model-evaluations}
We evaluate six models from several model families on text
naturalness (a rating of how natural the generated text reads),
multi-tool task completion on Toolathlon \citep{li2026toolathlon}, and software
engineering across programming languages
(Figure~\ref{fig:additional-model-evaluations}). Each comparison uses
the same model, task and reasoning-effort setting, with and without
\methodname{}. Naturalness scores remain close, while tool-use and
software-engineering scores show small differences with no consistent
direction of change. These results suggest that \methodname{}
preserves generation quality and task performance across the
evaluated model families.
Appendix~\ref{app:additional-evaluations} extends the comparison to
additional models and tasks, including coding problems, retail and
airline customer-service tasks from $\tau$-bench \citep{yao2024taubench},
multimodal reasoning,
scientific and clinical tasks, browsing, computer use and long-context
retrieval. These evaluations show broadly similar performance with
and without \methodname{}, although the size and direction of the
differences vary across tasks and reasoning settings.

%% file: sections/05-ablations-analyses.tex
\FloatBarrier
\section{Additional analyses}
\label{sec:ablations}
The following analyses examine parameter choices, detection rules, performance across languages, false positive calibration and robustness to editing.

\subsection{Sensitivity to block count and column count}
\label{sec:block-parameter-ablation}
We assess the sensitivity of \methodname{} to the block count $B$ and
the column count $m$, fixing $N_{\rm it} = 5$ and a block-normalized information target of $0.36$ (Appendix~\ref{app:experiment-ablation}). This
separate evaluation uses GPT-5.4 on 1,000 ELI5 questions, with ten
generation attempts per question, and analyzes the first 300 native
model tokens of each eligible response. We test all nine combinations
of $B, m \in \{16, 32, 64\}$.

\begin{figure}[!htb]
\centering
\includegraphics[width=\linewidth]{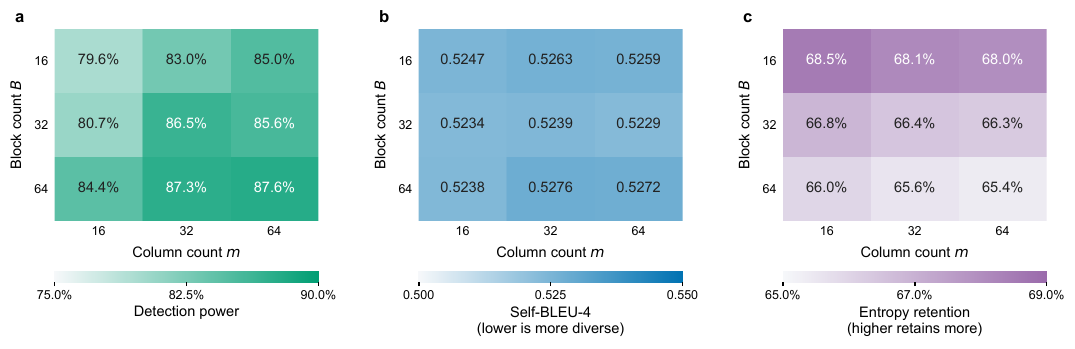}
\caption{\textbf{Sensitivity to block count and column count.}
GPT-5.4 results at a block-normalized information target of $0.36$
and $N_{\rm it} = 5$, using 1,000
ELI5 questions and ten attempts per question.
\textbf{a},~Detection power at nominal 1\% FPR.
\textbf{b},~Self-BLEU-4, using each setting's eligible responses as
within-question references. Lower values indicate less overlap.
\textbf{c},~Entropy retention. Higher values indicate more retained
sampling entropy.}
\label{fig:parameter-ablation}
\end{figure}

Detection power varies moderately across block and column counts,
ranging from 79.61\% to 87.60\%, while Self-BLEU-4 remains nearly
unchanged (0.5229--0.5276), despite a 3.13-percentage-point
range in entropy retention
(Figure~\ref{fig:parameter-ablation}). Under this budget convention,
larger $B$ is associated with higher power and lower entropy retention
at each fixed $m$. Because larger $B$ generally raises block entropy, the fixed
block-normalized information target permits more token-level entropy loss,
which can contribute to this pattern. Increasing $m$ from 16 to 32 also improves power,
although a further increase to 64 does not consistently do so.
Increasing the iteration limit from 5 to 20 has little effect on
any of the three metrics: power and entropy retention change by at most
0.56 and 0.47 percentage points, respectively, and Self-BLEU-4 by less
than 0.0014 for every $(B,m)$ pair
(Figure~\ref{fig:parameter-ablation-n20}).
Appendix~\ref{app:qwen-tradeoffs} further examines configuration
selection on Qwen3-8B.

\subsection{Detection-rule comparison}
\label{sec:detector-ablation}
We assess whether alternative detection rules improve detection power
without changing the watermark or the generated text. All detectors
score the first 300 native model tokens of the same \methodname{}
responses. Besides the unweighted statistic $S_n$ in \eqref{eq:test-score}, we evaluate the proxy-entropy-weighted statistic of \citet{sander2026textseal}, which
gives more weight to positions with higher NTP entropy, estimated by
gpt-oss-20b or gpt-oss-120b \citep{openai2025gptoss}. As a
supplementary comparison, we also include a
Kolmogorov--Smirnov (KS) test \citep{smirnov1948table}.
Appendix~\ref{app:experiment-diversity} gives the weighting formula
and implementation details.

\begin{figure}[!htb]
\centering
\includegraphics[width=\linewidth]{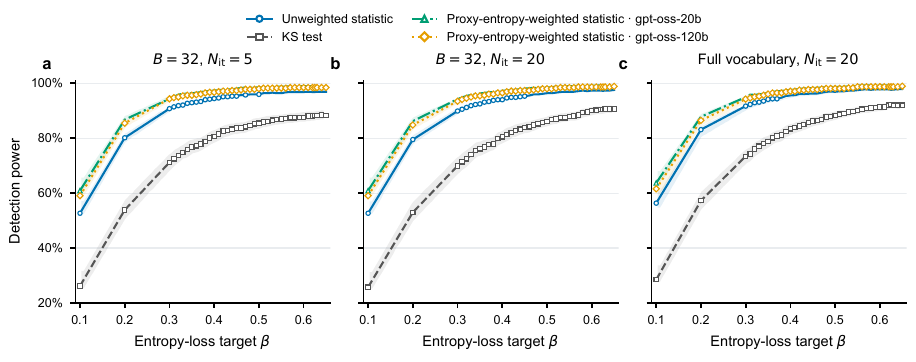}
\caption{\textbf{Detection power with different scoring rules.} Detection power versus the entropy-loss target $\beta$ for different detectors. Panels show three watermark configurations, each evaluated at 300 native model tokens. Shading indicates 90\% pointwise confidence intervals from 2,000 question-cluster bootstrap resamples.}
\label{fig:detection-score-current}
\end{figure}

We find that entropy weighting improves detection power across all
three configurations, $(B, m, N_{\rm it}) = (32, 64, 5)$,
$(32, 64, 20)$ and $(|\Voca|, 64, 20)$
(Figure~\ref{fig:detection-score-current}). The gains are largest at
smaller $\beta$, where the watermark signal is weaker. At larger
$\beta$, both statistics approach saturation and their difference
narrows. Because all detectors score the same responses, the
improvement requires no change to generation and leaves diversity
unaffected. The two proxy models give similar power, suggesting limited
benefit from the larger proxy. The supplementary KS test
has lower power throughout the displayed
range. The trends are similar for the block-based and full-vocabulary
configurations, indicating that the benefit of weighting does not
depend on a particular block configuration. In our main evaluations, we
nevertheless use the unweighted statistic. It avoids the cost of
proxy-model inference and achieves detection power similar to entropy
weighting in the high-power regime.

\subsection{Performance across the 24 official European Union languages}
\label{sec:generalization-ablation}
We evaluate all 24 official languages of the European Union (EU), examining variation in detection power and the effect of adjusting watermark strength. We start from 500 synthetic open-ended English prompts, with 100 prompts in each of five categories: science, history and culture, practical tasks, products, and notices. Translations into the other 23 official EU languages give 500 prompts per language. GPT-5.6 Sol with speculative sampling generates one complete response per prompt, using temperature $1.0$, top-$p=1.0$ and top-$k=100$. Responses are not truncated to a fixed analysis length. Our watermark uses the configuration $(B,m,N_{\rm it},\beta)=(32,64,5,0.36)$. We manually increase $\beta$ for 11 languages with initial detection power below 60\%, retaining $\beta=0.36$ for the other 13 languages.

\begin{figure}[!htbp]
\centering
\includegraphics[width=\linewidth]{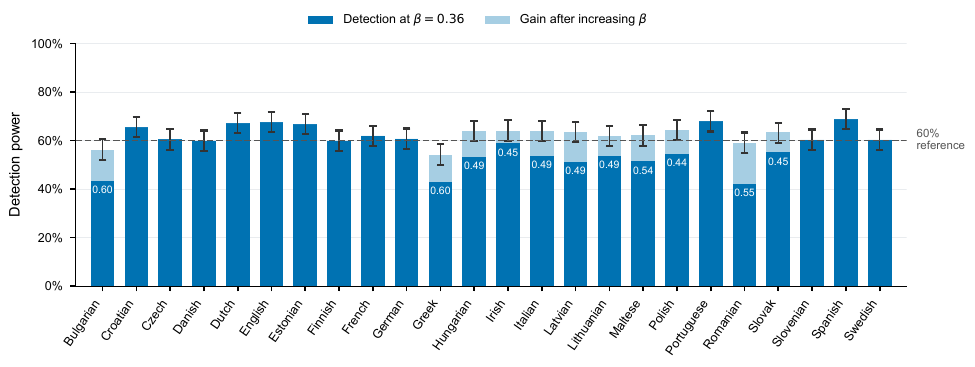}
\caption{\textbf{Watermark detection across the 24 official EU languages.} Dark blue bars show detection at $\beta=0.36$. Light blue extensions show the increase after raising $\beta$ for languages with initial detection power below 60\%. White numbers inside the dark blue bars, immediately below the light blue extensions, indicate the adjusted $\beta$ values for those 11 languages. The other 13 languages retain $\beta=0.36$. The dashed line marks 60\% detection power. Error bars are 95\% Wilson confidence intervals \citep{wilson1927probable} for the final detection power.}
\label{fig:multilingual-current}
\end{figure}

We observe detectable watermark signals across all 24 languages, with substantial variation in power at $\beta=0.36$ (Figure~\ref{fig:multilingual-current}). Raising $\beta$ improves power in the adjusted languages and narrows the gap to languages with higher initial detection power. This illustrates how the entropy-loss budget can adapt watermark strength across languages without changing the underlying construction. Some languages remain below the 60\% target, so the adjustment does not eliminate all variation. These findings describe the prompt set used to select $\beta$ and require evaluation on independent prompts to establish performance beyond that set.

\subsection{Calibration at low false positive rates}
\label{sec:null-length-key}
The detection experiments above use a nominal FPR of 1\%.
We now assess calibration across a wider range of nominal levels,
using one million deduplicated, unwatermarked English Wikipedia
articles, with one 256-token prefix per article. Following prior natural-text checks of empirical Type I
error \citep{fernandez2023three,sander2026textseal}, we compare
empirical FPRs with nominal levels from $10^{-1}$ to $10^{-5}$.
We evaluate the unweighted statistic and its proxy-entropy-weighted
version. Motivated by prior work on goodness-of-fit testing for
watermark detection \citep{he2025empirical}, we also include a
KS test \citep{smirnov1948table}.
We fix $m = 64$ and $\beta = 0.36$ and compare three configurations:
$(B, N_{\rm it}) = (32, 5)$, $(32, 20)$ and $(|\Voca|, 20)$.

\begin{figure}[!htbp]
\centering
\includegraphics[width=\linewidth]{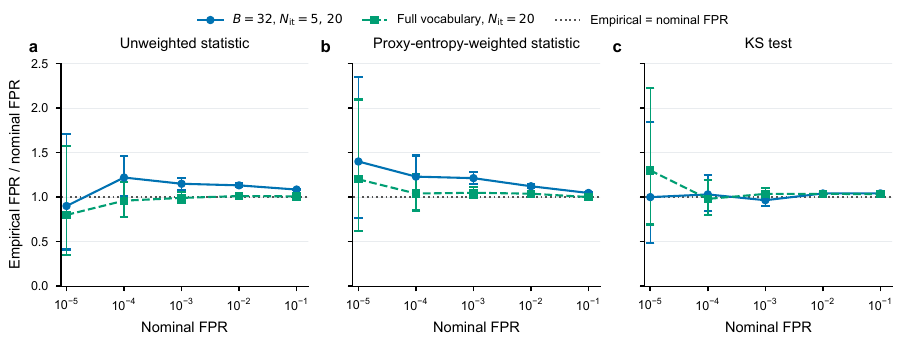}
\caption{\textbf{Calibration at low false positive rates.}
Ratio of empirical to nominal FPR on one million unwatermarked English
Wikipedia articles, using one 256-token prefix per article.
\textbf{a},~Unweighted statistic.
\textbf{b},~Proxy-entropy-weighted statistic.
\textbf{c},~KS test.
The $B = 32$ curve covers both $N_{\rm it} = 5$ and $20$, which give
identical detection statistics. The dotted line at 1 marks equality between
empirical and nominal FPR. Error bars show pointwise exact 95\% binomial
confidence intervals divided by the corresponding nominal FPR.}
\label{fig:low-fpr-calibration}
\end{figure}

Empirical FPRs broadly track the nominal levels across four orders
of magnitude (Figure~\ref{fig:low-fpr-calibration}). For the unweighted
and proxy-entropy-weighted statistics, the full-vocabulary
configuration ($B = |\Voca|$) has empirical-to-nominal FPR ratios close to 1, while
the $B = 32$ configuration shows modest upward deviations at several
levels. The KS test also shows close agreement with the
nominal levels for both the block-based and full-vocabulary
configurations. At a nominal FPR of $10^{-5}$, false positive counts
are small, and the confidence intervals remain wide relative to the
nominal level. These results provide an empirical check of the
implemented thresholds. Further experimental details are provided in
Appendix~\ref{app:experiment-ablation}.

\subsection{Robustness to text editing}
\label{sec:robustness-evaluation}
We evaluate whether the watermark signal survives word deletion and
synonym substitution, following prior text-editing evaluations
\citep{piet2023mark,liang2025waterpark}. The experiment uses GPT-5.4
on 1,000 ELI5 questions, with 20 generation attempts per question and
configuration. We edit the first 300 native model tokens of each
eligible response. Deletion removes 10\% or 20\% of the words, and
synonym substitution attempts to replace each word with probability
0.1 or 0.2. Each edit is applied to the original response, and
detection is run on the complete edited text at a nominal FPR of 1\%.
To make the comparison fair, we choose configurations with similar
empirical entropy retention: \methodname{} with
$(B, m, N_{\rm it}, \beta) = (32, 64, 20, 0.68)$, SynthID-Text with
$L_{\mathrm{layer}} = 14$, and TextSeal with $p_{\rm mix} = 0.5$. On
the original responses, they retain 37.39\%, 36.60\% and 36.79\% of the
NTP entropy, respectively.

\begin{figure}[!htb]
\centering
\includegraphics[width=\linewidth]{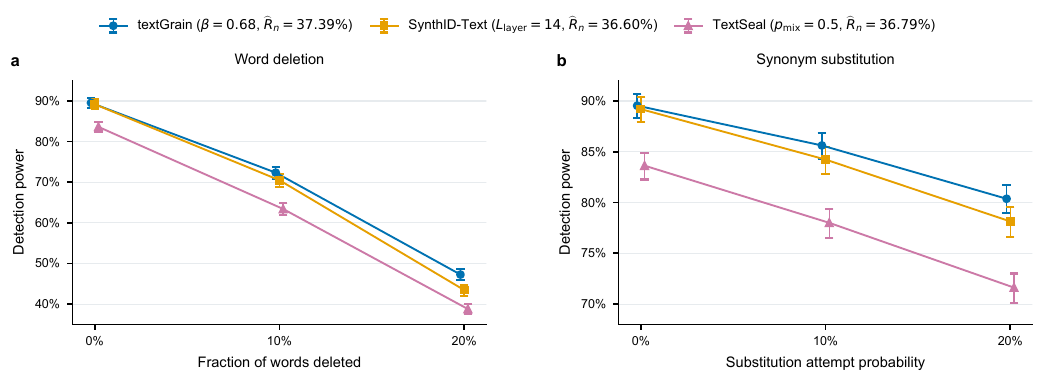}
\caption{\textbf{Robustness to text editing at similar entropy retention.}
Detection power of GPT-5.4 responses under \textbf{a},~word deletion
and \textbf{b},~synonym substitution. Zero denotes unedited text.
Legend values give the empirical entropy retention $\widehat R_n$ of
each configuration. Error bars are pointwise 95\% intervals from 2,000
question-cluster bootstrap resamples.}
\label{fig:robustness-gpt54}
\end{figure}

Under all four editing conditions, \methodname{} attains higher
detection power than both baselines
(Figure~\ref{fig:robustness-gpt54}). After 20\% of the words are
deleted, its power is 47.26\%, compared with 43.45\% for SynthID-Text
and 38.78\% for TextSeal. At a substitution probability of 0.2, the
corresponding powers are 80.37\%, 78.14\% and 71.62\%. Deletion reduces
power more than substitution, partly because it changes more of the
text. Substitution at probabilities 0.1 and 0.2 actually changes only
about 3\% and 6\% of the words, since many words have no eligible
synonym. The advantage of \methodname{} is even larger for Qwen3.5-27B \citep{qwen35},
including at higher entropy retention
(Appendix~\ref{app:experiment-robustness}).

%% file: sections/06-discussion.tex
\FloatBarrier
\section{Discussion}
Watermarking language model outputs requires balancing two competing
goals: a detectable signal and diverse, high-quality text. Existing
unbiased watermarks preserve the next-token distribution on average
over keys, but they do not directly control how much sampling
randomness remains once the key is fixed. \methodname{} makes this
loss of sampling entropy an explicit design parameter. Through the OT
formulation, the parameter has a direct information-theoretic meaning,
namely the fraction of NTP entropy that the watermark may remove, and
it can be set continuously rather than chosen from a few discrete
settings.

Our experiments show that this control is practical. With vocabulary
blocking, the coupling is inexpensive to compute and closely
reproduces the full-vocabulary trade-off. \methodname{} achieves
competitive detectability--diversity trade-offs, retains its detection
advantage after common text edits at matched entropy retention, and
integrates with speculative sampling without changing its output
distribution. Across models, reasoning settings and benchmarks, task
performance remains close to that of unwatermarked generation. These
properties make \methodname{} suitable for large-scale deployment,
where efficiency, output quality and diversity all matter.

Our results are specific to the evaluated models, configurations and
editing procedures. Extensive edits can remove watermark evidence or
disrupt the contexts used to reconstruct detection scores
\mbox{\citep{dathathri2024scalable}}, and short or low-entropy responses
provide less evidence to begin with. Failure to detect a watermark
therefore does not establish its absence. In addition, with a finite
number of solver iterations, the achieved entropy loss can differ
from the requested budget.

More broadly, we view \methodname{} as a principled tool for trading
detection power against generation diversity in a controlled and
interpretable way. The OT perspective also provides a common framework
for understanding existing watermarks as particular choices of
pseudorandom distribution, cost and regularizer, and for constructing
new ones with explicitly controlled diversity costs. Natural
extensions include semantic watermarks, which couple pseudorandomness
with meaning-level rather than token-level choices, and watermarks for
other generative modalities such as images and audio, where the same
tension between detectability and diversity arises.

%% file: tex/S1-related-work.tex
\clearpage
\section{Related work}\label{app:related-work}

\subsection{Watermarking methods for language models}
\label{app:rw-keyed-generation}

We briefly review several overlapping directions in text watermarking
to place our work in context, without attempting an exhaustive survey.
For broader overviews, see \citet{zhao2025sok,liu2024textsurvey}
and, for a statistical perspective, \citet[Section~4.2]{ji2025overview}.

Many watermarking methods bias the next-token prediction (NTP) distribution to improve
detectability. Green-list methods, for example, favor a keyed subset
of tokens \citep{kirchenbauer2023watermark,kirchenbauer2023reliability}.
Adaptive variants adjust the strength of this bias
across tokens and contexts to balance detectability and text quality
\citep{liu2024adaptive,huo2024token,cai2024towards}. In contrast, we focus on unbiased watermarking methods, which preserve the original NTP distribution after averaging over the secret key.
This helps preserve the model's generative capabilities acquired
through large-scale pretraining and post-training.

Other work seeks to equip watermarking methods with additional properties, such as attribution, security and robustness,  which can be pursued alongside unbiasedness and diversity control.
Multi-bit watermarking methods encode identifiers or other metadata associated with a user, model version, or generation session, to support source attribution
\citep{fernandez2023three,yoo2023robust,xu2026reliable,chen2026selective}.
Cryptographic approaches also study preservation of the model's output distribution, often through computational indistinguishability: observers without the secret key should be unable to efficiently distinguish watermarked outputs from ordinary model outputs, even under repeated adaptive queries \citep{christ2023undetectable,christ2024pseudorandom}.
We take a statistical perspective, studying the trade-off between
detection power and fixed-key generation diversity under the constraint
that averaging over keyed pseudorandomness exactly preserves the
original NTP distribution.
Finally, robustness to text modification has been studied through both
practical design and theoretical impossibility results.
Some token-level methods improve detection robustness by searching for text segments that remain consistent with the watermark signal
\citep{kirchenbauer2023reliability,kuditipudi2023robust}.
Semantic watermarking methods embed signals using sentence-level
representations to improve robustness to paraphrasing
\citep{hou2024semstamp,huo2026pmark}.
\citet{zhang2023watermarks} establish limits on robustness by showing
that, under specified assumptions, watermarks can be removed without
substantially degrading text quality.

\subsection{Unbiasedness and fixed-key diversity}
\label{app:rw-fixed-key-diversity}

Unbiased watermarks preserve the model's NTP distribution after averaging over keyed pseudorandomness.
Such watermarks are variously called unbiased, distribution-preserving, or distortion-free. We use the term \emph{unbiased}, following the statistical literature \citep{hu2023unbiased,li2024statistical}.
From this perspective, an unbiased watermark defines a coupling between the keyed pseudorandomness $\Xi$ and the generated token $W$ whose token marginal equals the original NTP distribution.
This coupling perspective encompasses a growing number of token-sampling rules driven by keyed pseudorandomness, including Gumbel-max sampling \citep{scott2023watermarking,sander2026textseal}, distribution-preserving reweighting \citep{hu2023unbiased,wu2023dipmark,chen2025improved}, inverse-transform sampling \citep{kuditipudi2023robust}, coupling-optimized methods \citep{xie2024debiasing,tsur2025heavywater}, and tournament sampling \citep{dathathri2024scalable}.

Although these methods are described as unbiased, their guarantees may hold at different levels.
Token-level unbiasedness requires that, at a fixed prefix, averaging over $\Xi$ recovers the NTP distribution $\boldsymbol P$.
Sequence-level unbiasedness further requires the joint distribution of the entire generated sequence to match that of the original model.
This is a stronger guarantee: because keyed pseudorandomness
is computed from the key and context window, repeated contexts
reuse the same values and create dependence across positions. Such reuse can make detection scores dependent even in unwatermarked text \citep{fernandez2023three,cai2025optimal}.
SynthID-Text handles these issues by masking repeated context windows during generation and excluding repeated scores during detection \citep[Supplementary Appendices~G.2 and G.3]{dathathri2024scalable}.
Our formulation is at the token level for simplicity, but it can be extended to the sequence level with appropriate handling of repeated contexts, such as repeated-context masking.

Unbiasedness alone does not determine how much sampling randomness remains under a fixed key. Several methods explicitly address this aspect of generation diversity.
GumbelSoft replaces the deterministic choice in the Gumbel-max  watermark with softmax sampling, restoring randomness without generally preserving the original NTP distribution \citep{fu2024gumbelsoft}.
Among unbiased methods, SynthID-Text retains more sampling randomness by using fewer tournament layers \citep{dathathri2024scalable}, while TextSeal does so by selecting between two keys more evenly \citep{sander2026textseal}.
Our approach quantifies diversity through the entropy remaining after fixing the keyed pseudorandomness and controls its loss within an unbiased OT formulation.

\subsection{Coupling optimization and OT}
\label{app:rw-optimal-transport}

The coupling perspective provides one way to formulate watermark
design as an optimization problem. Related optimization approaches
differ in their objectives and in how much they allow the original
token distribution to change.
\citet{he2025theoretically} allow a bounded deviation from that
distribution and jointly optimize the watermarking scheme and
detector to maximize detection power, subject to a bound on the
worst-case false positive rate. Unbiasedness here corresponds to allowing no deviation.
\citet{gloaguen2026unified} likewise consider both unbiased and biased
watermarks within a broader constrained optimization framework.
Their proposed PPL-based methods control expected log-likelihood,
which does not generally ensure unbiasedness.

Among unbiased methods, different objectives and constraints lead to different forms of coupling.
\citet{tsur2025optimized} maximize worst-case detection power over
a class of NTP distributions, while \citet{huang2026towards} jointly optimize the coupling and a detection statistic to maintain anytime-valid detection when the text length is chosen adaptively.
SimplexWater and HeavyWater use OT objectives based on coding
theory and heavy-tailed distributions, respectively
\citep{tsur2025heavywater}.
They use entropy regularization to facilitate numerical solution,
with a fixed regularization parameter of $0.05$ in their experiments.
Our method adjusts the regularization parameter to meet an
entropy-loss budget, controlling the average retained entropy.
OT-based watermarking also extends beyond presence detection.
For example, ArcMark uses OT to embed and recover multi-byte messages while preserving average next-token predictions \citep{gilani2026arcmark}, which is beyond our scope.

Our watermark construction builds on entropy-regularized OT and Sinkhorn iterations \citep{cuturi2013sinkhorn,peyre2019computational,nutz2022introduction}.
Outside watermarking, Gumbel randomness and entropy regularization
have also been combined for other purposes.
Gumbel--Sinkhorn networks use this combination to obtain a
differentiable relaxation for learning latent permutations
\citep{mena2018learning}.
\citet{taskesen2023semidiscrete} derive entropic OT by smoothing
the semi-discrete dual with independent Gumbel perturbations.
In their formulation, the perturbations induce the regularization.
In ours, keyed Gumbel values specify the cost table, while a separate
KL penalty controls the loss of sampling entropy.

\subsection{Statistical inference for language-model watermarks}
\label{app:rw-detection-robustness}

Given a watermarking method, statistical inference uses its
embedded signal to draw conclusions from observed text while
controlling errors or quantifying uncertainty.
 Three main tasks ask whether a watermark is present, how much of its signal remains, and where it occurs. From an information-theoretic perspective, \citet{li2026watermarkforensics} propose an alternative taxonomy of watermark forensics comprising detection, attribution, payload extraction, and localization.

The first task, global detection, asks whether the text as a whole
contains a watermark. It combines evidence across token positions
while controlling the false positive rate
\citep{huang2023towards,li2024statistical}.
 Robust detection addresses the same question when editing has weakened or removed part of the signal \citep{li2024optimal,zhao2024provable,kuditipudi2023robust,he2025empirical}.
The same detection task can also be performed sequentially,
accumulating evidence as tokens arrive and permitting stopping
at any time without inflating the false positive rate
\citep{su2026online,huang2026towards}.
The second task, proportion estimation, quantifies the fraction of token positions that still carry the watermark signal \citep{li2025optimal}.
The third task, localization, identifies the positions or text segments that carry watermark evidence, for example, by scanning candidate segments or locating boundaries between watermarked and unwatermarked regions \citep{li2024segmenting,zhao2024efficiently,bonnerjee2025wiser,sander2026textseal,blanchet2026localization}.
We focus here on global detection, but existing proportion estimation
and localization methods for Gumbel-max watermarks can be adapted
to textGrain through its Gumbel-based detection scores.

%% file: tex/S2-transport-framework.tex
\section{Unbiased watermarking as regularized OT}
\label{app:transport-framework}

\subsection{Regularized OT for unbiased watermarking}
\label{sec:general-regularized-transport}

In this section, we generalize our OT formulation by replacing the KL penalty with a general $f$-divergence.
Let $\mathcal X$ denote the space of keyed pseudorandom values $\Xi$, with distribution $\mu$.
At a fixed prefix, an unbiased watermark defines a coupling $\pi\in\Pi(\bP,\mu)$ with conditional token law $\pi(\cdot\mid\xi)$ satisfying
\begin{equation*}
 \int \pi(w\mid\xi)\,\mu(\rd\xi)=P_w,
 \qquad w\in\Voca.
\end{equation*}
 For probability measures $\pi,\nu$, the KL divergence is $\KL{\pi}{\nu}=\int\log(\rd\pi/\rd\nu)\,\rd\pi$ when $\pi$ is absolutely continuous with respect to $\nu$ (written $\pi\ll\nu$), and $+\infty$ otherwise.\footnote{All logarithms are natural, and we use the convention $0\log 0=0$.} Define the mutual information between $W$ and $\Xi$ and the conditional entropy of $W$ given $\Xi$ by
 \begin{equation*}
 	I_\pi(W;\Xi)=\KL{\pi}{\bP\otimes\mu},
 	\qquad
 	H_\pi(W\mid\Xi)=\E_{\Xi\sim\mu}H\{\pi(\cdot\mid\Xi)\}.
 \end{equation*}
For finite $\Voca$, they satisfy $I_\pi(W;\Xi)=H(\bP)-H_\pi(W\mid\Xi)$ \citep{cover2006elements}.

\begin{definition}[Normalized generator and $f$-divergence]
\label{def:normalized-f-generator}
A function $f:[0,\infty)\to\mathbb R\cup\{+\infty\}$ is a normalized $f$-divergence generator if it is convex, lower semicontinuous,\footnote{
Lower semicontinuity means $f(r)\leq\liminf_{k\to\infty}f(r_k)$ for every sequence $r_k\to r$ in $[0,\infty)$.
} twice differentiable at $1$, and satisfies $f(1)=f'(1)=0$ and $f''(1)=1$. The corresponding $f$-divergence is
\[
D_f(\pi\Vert\bP\otimes\mu)
=\int f\!\left(\frac{\rd\pi}{\rd(\bP\otimes\mu)}\right)
\rd(\bP\otimes\mu)
\]
when $\pi\ll\bP\otimes\mu$; otherwise, we set it to $+\infty$.
\end{definition}

\begin{remark}[Absolute continuity]
For a finite vocabulary, every coupling
$\pi\in\Pi(\bP,\mu)$ satisfies $\pi\ll\bP\otimes\mu$.
Indeed, its prescribed marginals imply
$\pi(\{w\}\times A)\leq\min\{P_w,\mu(A)\}$
for every token $w$ and measurable set $A$.
Thus, $\pi(\{w\}\times A)=0$ whenever $P_w=0$ or $\mu(A)=0$.
\end{remark}

\begin{remark}[KL and $\chi^2$ divergences]
	Choosing $f(r)=r\log r-r+1$ recovers KL divergence.
	Choosing $f(r)=\tfrac12(r-1)^2$ gives one-half of the Pearson
	$\chi^2$ divergence.
\end{remark}

The classical Kantorovich problem minimizes expected cost over
couplings with prescribed marginals
\citep{villani2009optimal,santambrogio2015optimal,peyre2019computational}.
We add an $f$-divergence penalty to limit dependence between
the token and keyed pseudorandomness. With regularization parameter
$\lambda>0$, the resulting problem is
\citep{dessein2018rot}
\begin{equation}\label{eq:f-transport}
 \pi_\lambda
 \in\argmin_{\pi\in\Pi(\bP,\mu)}
 \left\{
  \E_\pi[c(W,\Xi)]
  +\lambda D_f(\pi\Vert\bP\otimes\mu)
 \right\}.
\end{equation}
The cost favors particular token--pseudorandomness pairs, while
the penalty discourages departure from independence.
Removing the penalty gives the unregularized OT problem.
Sampling from $\pi_\lambda(\cdot\mid\xi)$ preserves the token
distribution $\bP$ after averaging over $\Xi\sim\mu$.

\subsection{Divergence, regularization and diversity}
\label{sec:divergence-regularization}

The following proposition gives the conditional sampling law in our finite-vocabulary setting, following the convex-duality characterization of regularized OT
\citep{dimarino2020generalconvex,terjek2022fdivergence}.

\begin{proposition}[Conditional sampling law]\label{prop:f-decoder}
Suppose $P_w>0$ for every $w\in\Voca$ and $\int\max_w|c(w,\xi)|\,\mu(\rd\xi)<\infty$, with $c$ measurable. Let $f$ be a normalized generator that is finite and continuous on $[0,\infty)$ and continuously differentiable on $(0,\infty)$. For $\lambda>0$, let $\pi_\lambda$ be a solution of \eqref{eq:f-transport}. There exist token-specific adjustments $u_w\in\mathbb R$,
a normalization function $v:\mathcal X\to\mathbb R$,
and nonnegative corrections $\eta_w:\mathcal X\to[0,\infty)$
such that, for every $w$ and $\mu$-almost every $\xi$,\footnote{
	At zero-probability entries, $f'$ denotes the right derivative.
	Such entries cannot occur if $f'(0+)=-\infty$.
}
\begin{equation}\label{eq:kkt-general}
 f'\!\left(\frac{\pi_\lambda(w\mid\xi)}{P_w}\right)
 =\frac{u_w+v(\xi)+\eta_w(\xi)-c(w,\xi)}{\lambda},
 \qquad \eta_w(\xi)\pi_\lambda(w\mid\xi)=0.
\end{equation}
Conversely, any coupling in $\Pi(\bP,\mu)$ satisfying
\eqref{eq:kkt-general} solves \eqref{eq:f-transport}.
\end{proposition}
\begin{proof}[Proof of \cref{prop:f-decoder}]
See \Cref{app:proof-transport-representation}.
\end{proof}

\paragraph{Choice of divergence.}

KL is the standard entropic OT regularizer \citep{cuturi2013sinkhorn,peyre2019computational}, while Pearson chi-square is covered by generalized OT formulations \citep{dessein2018rot}. As \cref{cor:kl-pearson-decoder} shows, KL reweights the NTP probabilities exponentially. Pearson instead uses an affine adjustment, setting negative values to zero.

\begin{corollary}[KL and Pearson sampling laws]\label{cor:kl-pearson-decoder}
Under the assumptions of \cref{prop:f-decoder}, KL regularization gives
\begin{equation}\label{eq:kl-pearson-laws}
 \pi_\lambda(w\mid\xi)
 =\frac{P_w\exp\{(u_w-c(w,\xi))/\lambda\}}
 {\sum_{a\in\Voca}P_a\exp\{(u_a-c(a,\xi))/\lambda\}}.
\end{equation}
The vector $\bu=(u_w)_{w\in\Voca}$ is obtained by maximizing
\begin{equation}\label{eq:semi-dual-criterion}
 H_\lambda(\bu)
 =\sum_wP_wu_w
 -\lambda\E_{\Xi\sim\mu}
 \log\!\left[\sum_wP_w\exp\{(u_w-c(w,\Xi))/\lambda\}\right].
\end{equation}

Pearson chi-square regularization gives
\[
 \pi_\lambda(w\mid\xi)
 =P_w\left[1+\frac{u_w+v(\xi)-c(w,\xi)}{\lambda}\right]_+,
\]
Here, $[x]_+=\max\{x,0\}$. For each $\xi$ and a given $\bu$, $v(\xi)$ is the unique solution of $\sum_wP_w[1+\{u_w+v(\xi)-c(w,\xi)\}/\lambda]_+=1$. The values $u_w$ are chosen to satisfy $\E_{\Xi\sim\mu}\pi_\lambda(w\mid\Xi)=P_w$ for every $w$.
\end{corollary}
\begin{proof}[Proof of \cref{cor:kl-pearson-decoder}]
See \Cref{app:proof-transport-representation}.
\end{proof}

\paragraph{Regularization parameter and divergence budget.}
Instead of choosing $\lambda$ directly, we can specify a divergence budget $\bar D\geq0$ and minimize cost subject to that budget:
\begin{equation}\label{eq:constrained-f-budget}
 \min_{\pi\in\Pi(\bP,\mu)}\E_\pi[c(W,\Xi)]
 \quad\text{subject to}\quad
 D_f(\pi\Vert\bP\otimes\mu)\leq\bar D.
\end{equation}
\begin{definition}[Slater's condition]\label{def:slater-condition}
Problem \eqref{eq:constrained-f-budget} satisfies Slater's condition if there exists a coupling $ \widetilde\pi\in\Pi(\bP,\mu)$ that strictly satisfies the divergence budget:
\begin{equation*}
 \E_{\widetilde\pi}[c(W,\Xi)]<\infty,
 \qquad
 D_f(\widetilde\pi\Vert\bP\otimes\mu)<\bar D.
\end{equation*}
\end{definition}

\begin{proposition}[Budget calibration]\label{prop:lambda-budget}
Let $P_{\min}=\min_{w\in\supp(\bP)}P_w$. Suppose that $f$ is finite
on $[0,P_{\min}^{-1}]$ and that $c$ is measurable with
$\int\max_{w\in\supp(\bP)}|c(w,\xi)|\,\mu(\rd\xi)<\infty$.
If \eqref{eq:constrained-f-budget} satisfies Slater's condition
(Definition~\ref{def:slater-condition}), then every minimizer
of \eqref{eq:constrained-f-budget} also minimizes
\eqref{eq:f-transport} for some $\lambda\geq0$.
The divergence attained by a regularized
minimizer is nonincreasing in $\lambda$.
\end{proposition}
\begin{proof}[Proof of \cref{prop:lambda-budget}]
See \Cref{app:proof-transport-representation}.
\end{proof}

Thus, under the stated conditions, setting $\bar D=\beta H(\bP)$
yields a constrained optimum $\pi_\lambda$  that also solves the regularized OT problem \eqref{eq:f-transport} for a suitable $\lambda\geq0$.
Conversely, a regularized optimum $\pi_\lambda$ solves the constrained problem
with $\beta=D_f(\pi_\lambda\Vert\bP\otimes\mu)/H(\bP)$,
provided that $H(\bP)>0$.

\paragraph{Fixed-key diversity.}
We quantify fixed-key diversity by the fraction of the original NTP
entropy retained after conditioning on $\Xi$, averaged over its values.

\begin{definition}[Entropy retention]\label{def:entropy-retention}
	For a coupling $\pi\in\Pi(\bP,\mu)$ with $H(\bP)>0$, its entropy retention is
	\begin{equation*}
		\operatorname{EntRet}(\pi)
		:=\frac{\E_\Xi H\{\pi(\cdot\mid\Xi)\}}{H(\bP)}.
	\end{equation*}
\end{definition}

Since $\operatorname{EntRet}(\pi)=1-I_\pi(W;\Xi)/H(\bP)$,
the entropy-loss constraint $I_\pi(W;\Xi)\leq\beta H(\bP)$
guarantees retention of at least a fraction $1-\beta$ on average.

\subsection{Existing watermarks in the OT framework}
\label{sec:existing-costs}
\enlargethispage{\baselineskip}

We describe representative watermarks through the OT formulation
in \eqref{eq:f-transport}. Their constructions differ in the law of
the keyed pseudorandomness $\Xi$, the cost function $c$, the divergence generator $f$ and the regularization parameter $\lambda$, as summarized in \Cref{tab:watermark-transport-map}.

\paragraph{Gumbel-max.}
The Gumbel-max watermark selects a token by adding keyed Gumbel noise to its log NTP probability and taking the largest value \citep{scott2023watermarking}. Let the keyed pseudorandomness $\Xi=\boldsymbol Z=(Z_w)_{w\in\Voca}$ consist of $|\Voca|$ independent standard Gumbel variables, whose distribution function is  $F_G(z)=\exp\{-\exp(-z)\}$. The token selection rule is
\begin{equation}
	\label{eq:rw-gumbel-max}
	W_{\mathrm{next}}=\mathcal S_{\mathrm{Gum}}(\bP,\boldsymbol Z)
	=\argmax_{w\in\Voca}\{\log P_w+Z_w\}.
\end{equation}
Taking expectation over $\boldsymbol Z$ recovers the NTP distribution $\bP$ \citep{maddison2014sampling}. At a fixed prefix, fixing $\boldsymbol Z$ determines the next token $W_{\mathrm{next}}$, leaving zero conditional sampling entropy. Its average is therefore also zero: $H_\pi(W_{\mathrm{next}}\mid\boldsymbol Z)=0$. Detection reconstructs the observed token's Gumbel value $Z_{W_{\mathrm{next}}}$ and sums $-\log\{1-F_G(Z_{W_{\mathrm{next}}})\}$ across different positions. Large sums provide evidence of watermarking \citep{scott2023watermarking,fernandez2023three}.

In \eqref{eq:f-transport}, this construction corresponds to
$\mu=\operatorname{Gumbel}(0,1)^{\otimes|\Voca|}$,
$c_{\rm Gum}(w,\boldsymbol Z)=-Z_w$ and $\lambda=0$.
The selection rule \eqref{eq:rw-gumbel-max} is the
$\lambda\downarrow0$ limit of the softmax sampling rule in
Corollary~\ref{cor:kl-pearson-decoder}, with $u_w=\log P_w$.
These potentials $(u_w)_{w\in\Voca}$ maximize $H_0(\cdot)$,
the zero-regularization limit of the dual objective \eqref{eq:semi-dual-criterion}, and yield the required token marginal $\bP$. They are thus available in closed form without numerical optimization.

\begin{table}[t!]
\centering
\scriptsize
\renewcommand{\arraystretch}{1.0}
\newcommand{\wmrowstrut}{\rule[-2.0ex]{0pt}{6.4ex}}
\setlength{\tabcolsep}{3.5pt}
\begin{tabularx}{\textwidth}{@{}
  >{\raggedright\arraybackslash}p{0.147\textwidth}
  >{\raggedright\arraybackslash}p{0.15\textwidth}
  >{\centering\arraybackslash}p{0.14\textwidth}
  >{\centering\arraybackslash}p{0.095\textwidth}
  >{\centering\arraybackslash}p{0.075\textwidth}
  >{\centering\arraybackslash}p{0.085\textwidth}
  >{\raggedright\arraybackslash}X@{}}
\toprule
\wmrowstrut Watermark & Law of $\Xi$ & Cost & Regularizer & $\lambda$ & Explicit? & Comments \\
\midrule
\wmrowstrut Gumbel-max
& $\operatorname{Gumbel}(0,1)^{\otimes|\Voca|}$
& $-Z_w$
& None
& $0$
& Yes
& Zero conditional sampling entropy\\
\wmrowstrut TextSeal
& $\operatorname{Gumbel}(0,1)^{\otimes 2|\Voca|}$
& $-\log q_{\rm TS}(w\mid\Xi)$
& KL
& $1$
& Yes
& Conditional sampling entropy at most $\log 2$  \\

\wmrowstrut HeavyWater
& $\operatorname{Unif}([m])$
& $-X_{w,j}$
& KL
& 0.05
& No
& Fixed regularization; no prescribed entropy budget \\

\wmrowstrut 1-layer SynthID-Text
& $\operatorname{Bern}(1/2)^{\otimes|\Voca|}$
& $-G_w$
& Pearson $\chi^2$
& $1$
& Yes
& More layers reduce diversity on average \\

\midrule
\wmrowstrut\methodname{} (ours)
& $\operatorname{Unif}([m])$
& $-G_{bj}$
& KL
& Adaptive
& No
& Controls the fraction of entropy lost \\
\bottomrule
\end{tabularx}
\caption{Representative watermark constructions in the OT formulation
	\eqref{eq:f-transport}.
``Explicit'' indicates a closed-form sampling rule. Otherwise, the coupling has to be computed numerically.}
\label{tab:watermark-transport-map}
\end{table}

\paragraph{TextSeal.}
TextSeal randomly selects between two Gumbel-max outputs to retain sampling randomness under fixed keys \citep{sander2026textseal}. Let $\Xi=(\boldsymbol Z^{(1)},\boldsymbol Z^{(2)})$ contain two independent vectors of standard Gumbel variables, with joint law $\mu=\operatorname{Gumbel}(0,1)^{\otimes 2|\Voca|}$. Denote the two Gumbel-max outputs by $W^{(a)}=\mathcal S_{\mathrm{Gum}}(\bP,\boldsymbol Z^{(a)})$, $a\in\{1,2\}$, one for each key.
TextSeal selects the second with probability $p_{\rm mix}$, independently of $\Xi$, giving
\begin{equation*}
	q_{\mathrm{TS}}(w\mid\Xi)
	=(1-p_{\rm mix})\1\{w=W^{(1)}\}+p_{\rm mix}\1\{w=W^{(2)}\},
	\qquad 0\leq p_{\rm mix}\leq\tfrac12.
\end{equation*}
Each output has marginal distribution $\bP$, so this mixture defines an unbiased coupling $\pi^{\rm TS}\in\Pi(\bP,\mu)$.
An equivalent KL-regularized OT representation uses the cost $c_{\rm TS}(w,\Xi)=-\log q_{\mathrm{TS}}(w\mid\Xi)$ with $\lambda=1$, where $c_{\rm TS}=+\infty$ wherever $q_{\mathrm{TS}}=0$.\footnote{The unique minimizer is exactly $\pi^{\rm TS}$ with the specified mixing
	probability $p_{\rm mix}$, since the objective in
	\eqref{eq:f-transport} equals $\KL{\pi}{\pi^{\rm TS}}+H(\bP)$ in the TextSeal construction.}
When $p_{\rm mix}=0$, the decoder $q_{\mathrm{TS}}$ reduces to Gumbel-max, although the cost differs from the Gumbel case above. Detection reconstructs the exponential score
$-\log\{1-F_G(Z_w^{(a)})\}$ under each key and combines the two
scores with weights $1-p_{\rm mix}$ and $p_{\rm mix}$.
The two scores can also be weighted by the next-token entropy estimated by a proxy model, which gives more weight to higher-entropy positions \citep[Section~3.2]{sander2026textseal}.

The average retained entropy here is bounded by $\log 2$.
To see this, random key selection contributes entropy only when
the two keys select different tokens, which happens with probability
$1-\sum_wP_w^2$.
Therefore, $\E_\Xi H\{q_{\mathrm{TS}}(\cdot\mid\Xi)\}
=\left(1-\sum_{w\in\Voca}P_w^2\right)h_2(p_{\rm mix})$,
where $h_2(p)=-p\log p-(1-p)\log(1-p)\leq\log 2$.
In contrast, our entropy budget guarantees average retention of
at least $(1-\beta)H(\bP)$, which can exceed this ceiling.

\paragraph{HeavyWater.}
HeavyWater constructs a cost table from heavy-tailed random variables and uses OT to favor high-valued token--column pairs \citep{tsur2025heavywater}.\footnote{The paper also evaluates a tilted version that further favors low-cost tokens and generally biases the NTP distribution. Here we consider only the unbiased, untilted version.}  Given a table $\boldsymbol X=(X_{w,j})_{w,j} \in \R^{|\Voca| \times m}$ with one row per token and $m$ columns, it solves
\[
\pi_{\mathrm{HW}} = \argmin_{\pi\in\Pi(\bP,\boldsymbol u_m)}
\left\{
-\sum_{w,j}\pi(w,j)X_{w,j}
+\lambda\KL{\pi}{\bP\otimes\boldsymbol u_m}
\right\}.
\]
This construction favors pairs with large $X_{w,j}$, while the marginal constraints preserve the token probabilities $\bP$ and assign equal probability to each column.
Their experiments construct $\boldsymbol X$ from log-normal entries $A_{w,j}=\exp(Z_{w,j})$, where $Z_{w,j}\overset{\rm iid}{\sim}\mathcal N(0,1)$, and standardize each token row across its $m$ columns \citep[Appendix~C.4]{tsur2025heavywater}:
\[
X_{w,j}=\frac{A_{w,j}-\bar A_w}{s_w},\qquad
\bar A_w=\frac1m\sum_{j=1}^m A_{w,j},\qquad
s_w^2=\frac1m\sum_{j=1}^m(A_{w,j}-\bar A_w)^2.
\]
This standardization makes the entries within each row dependent. After computing the coupling, HeavyWater selects a column $J$ uniformly and samples a token $w$ with probability $m\pi_{\mathrm{HW}} (w,J)$. Averaging over $J$ recovers $P_w$. As a summary, in the OT formulation \eqref{eq:f-transport}, the construction corresponds to $\Xi=J$, $\mu=\operatorname{Unif}([m])$, $c(w,j)=-X_{w,j}$, and KL regularization. Detection reconstructs the selected column and reads the observed token's entry $X_{w,J}$. An unusually large average across scored positions provides evidence of watermarking.

\begin{remark}[Role of entropy regularization]
Entropy regularization serves different purposes in HeavyWater
and our \methodname{}.
HeavyWater uses it to facilitate numerical solution with standard
Sinkhorn iterations. Its experiments rescale the cost to $[0,1]$
and fix $\lambda=0.05$ \citep[Appendix~D.1]{tsur2025heavywater}.
In contrast, \methodname{} adapts $\lambda$ to meet an entropy-loss budget and control fixed-key diversity, using the algorithm described in Appendix~\ref{sec:methods-transport}.
\end{remark}
\paragraph{SynthID-Text.}
\label{sec:generic-synthid}

SynthID-Text embeds a watermark through multiple tournament layers. Each layer draws two candidates independently from the current token distribution and retains the one with the higher keyed binary score, breaking ties uniformly \citep{dathathri2024scalable}. For one layer, let the keyed pseudorandomness $\Xi=\boldsymbol G=(G_w)_{w\in\Voca}$ consist of independent $\Bern(1/2)$ variables. If the candidates have distribution $\bP$, then, conditional on $\boldsymbol G$, the winner has distribution
\begin{equation}\label{eq:synthid-token-kernel}
	\pi^{\rm Syn}(w\mid\boldsymbol G)
	=P_w\{1+G_w-q(\boldsymbol G)\},
	\qquad
	q(\boldsymbol G)=\sum_{w\in\Voca}P_wG_w.
\end{equation}
Here $q(\boldsymbol G)$ is the probability that a candidate receives score one. The tournament favors score-one tokens, while averaging over $\boldsymbol G$ recovers $\bP$. \citet{gloaguen2026unified} relate this sampling rule to Pearson $\chi^2$ regularization.
As the following proposition shows, this tournament corresponds to
$c(w,\boldsymbol G)=-G_w$, $f_{\chi^2}(r)=(r-1)^2/2$ and $\lambda=1$ in the OT formulation \eqref{eq:f-transport}.

\begin{proposition}[A SynthID-Text layer solves Pearson $\chi^2$-regularized OT]
	\label{thm:synthid-chi2}
	Let $\mu_{\rm Ber}=\Bern(1/2)^{\otimes|\Voca|}$ be the law of $\boldsymbol G$. The coupling with $\boldsymbol G$-marginal $\mu_{\rm Ber}$ and conditional law \eqref{eq:synthid-token-kernel} uniquely solves
	\[
	\min_{\pi\in\Pi(\bP,\mu_{\rm Ber})}
	\left\{
	\E_\pi[-G_W]
	+D_{\chi^2}(\pi\Vert\bP\otimes\mu_{\rm Ber})
	\right\},
	\]
	where $D_{\chi^2}$ uses the generator $f_{\chi^2}(r)=(r-1)^2/2$.
\end{proposition}
\begin{proof}[Proof of \cref{thm:synthid-chi2}]
	See \Cref{app:proof-exponential-tournament}.
\end{proof}

Each subsequent layer uses the preceding layer's winner distribution as its candidate distribution and an independent binary score vector. Thus multiple layers compose unbiased Pearson-regularized OT updates and still preserve $\bP$ on average. This correspondence applies to the two-candidate, fair-binary construction described here. Detection reconstructs the observed token's binary scores at each layer and combines them across layers and positions. Unusually large values provide evidence of watermarking \citep{dathathri2024scalable}.

\subsection{Limiting behaviors of the regularized OT coupling}
\label{sec:divergence-endpoints}

In this subsection, we analyze the limiting behavior of the coupling and objective value as $\lambda\to\infty$ and $\lambda\to0$. The results below are stated for token-pseudorandom couplings, and apply equally to our block construction, with $w$ and $\bP$ replaced by $b$ and $\boldsymbol P^{\rm blk}$,
respectively.

\paragraph{Large-$\lambda$ regime.}

Let $\Xi\in[m]$ with probabilities $\mu_j=\mathbb{P}(\Xi=j)$. The costs then form a finite $|\Voca| \times m$ table, with entries $c_{wj}=c(w,j)$.
Adding a term that depends only on the row or column does not change the optimizer in \eqref{eq:f-transport}.\footnote{ This is because  replacing $c_{wj}$ by $c_{wj}+a_w+b_j$ adds
	$\sum_{w,j}\pi(w,j)(a_w+b_j)
	=\sum_wP_wa_w+\sum_j\mu_jb_j$
	to the objective, which does not depend on the coupling $\pi$.
} We therefore remove these terms by centering the cost in both directions:
\begin{equation}\label{eq:weighted-double-centering}
 c^\circ_{wj}
 :=c_{wj}-\sum_{s=1}^m\mu_sc_{ws}
 -\sum_{v\in\Voca}P_vc_{vj}
 +\sum_{v\in\Voca}\sum_{s=1}^mP_v\mu_sc_{vs}.
\end{equation}
For any array, the superscript $\circ$ denotes the same centering
operation, using weights $\bP$ and $\mu$. By construction, $c^\circ$ has zero $\mu$-weighted row means
and zero $\bP$-weighted column means, that is,
$\sum_{j=1}^m\mu_jc^\circ_{wj}=0$ for every $w$ and
$\sum_{w\in\Voca}P_wc^\circ_{wj}=0$ for every $j$. The weighted second and third moments of the centered cost are, respectively,
\begin{equation}\label{eq:centered-cost-moments}
	\sigma_c^2:=\sum_{w,j}P_w\mu_j(c^\circ_{wj})^2,
	\qquad
	M_{3,c}:=\sum_{w,j}P_w\mu_j(c^\circ_{wj})^3.
\end{equation}

\begin{theorem}[Large-$\lambda$ regime]
\label{thm:f-local}
Assume $P_w>0$ and $\mu_j>0$ for every $w,j$, and that $c$ is finite. Let $f$ satisfy \Cref{def:normalized-f-generator} and be three times continuously differentiable near one. Then, for all sufficiently large $\lambda$, the regularized OT problem in \eqref{eq:f-transport} has a unique interior optimizer $\pi_\lambda^f$.

\begin{subequations}
\begin{itemize}[leftmargin=*,itemsep=0.4em]
\item \emph{Coupling.} Uniformly in $(w,j)$,
\begin{equation}\label{eq:local-expansion}
 \frac{\pi_\lambda^f(w\mid j)}{P_w}
 =1-\frac{c^\circ_{wj}}{\lambda}
 -\frac{f'''(1)}{2\lambda^2}
   \left\{(c^\circ)^2\right\}_{wj}^\circ
 +o(\lambda^{-2}).
\end{equation}

\item \emph{Cost and divergence.} Moreover,
\begin{align}
 \E_{\pi_\lambda^f}c-\E_{\bP\otimes\mu}c
 &=-\frac{\sigma_c^2}{\lambda}
   -\frac{f'''(1)M_{3,c}}{2\lambda^2}
   +o(\lambda^{-2}),\\
 D_f(\pi_\lambda^f\Vert\bP\otimes\mu)\label{eq:local-divergence-expansion}
 &=\frac{\sigma_c^2}{2\lambda^2}
   +\frac{f'''(1)M_{3,c}}{3\lambda^3}
   +o(\lambda^{-3}).
\end{align}
\end{itemize}
\end{subequations}
\end{theorem}
\begin{proof}[Proof of \cref{thm:f-local}]
See \Cref{app:proof-local-universality}.
\end{proof}

The expansion shows that the leading change in
$\pi_\lambda^f(w\mid j)/P_w$ is $-c^\circ_{wj}/\lambda$,
the same for every smooth normalized divergence generator $f$.
The choice of $f$ makes a difference through $f'''(1)$ in the
second-order term, which also depends on the centered cost.
For KL, $f'''(1)=-1$, whereas for Pearson chi-square, $f'''(1)=0$. Their couplings therefore agree to first order in $\lambda^{-1}$ but generally differ at second order. This agreement is local to the large-$\lambda$ regime.
The same expansion also quantifies the difference between the
conditional sampling laws. For two such generators $f$ and $g$,
their total-variation distance $\TV$ satisfies
\begin{equation*}
	\lim_{\lambda\to\infty}\lambda^2\E_\Xi\TV\bigl(\pi_\lambda^f(\cdot\mid\Xi),
	\pi_\lambda^g(\cdot\mid\Xi)\bigr)
	=
	\frac{|f'''(1)-g'''(1)|}{4}
	\sum_{w,j}P_w\mu_j
	\left|\left\{(c^\circ)^2\right\}_{wj}^\circ\right|.
\end{equation*}

\begin{remark}[Third moment of centered costs]
   To interpret $M_{3,c}$, consider a cost table whose negated entries
	$-c(w,j)$ are iid with distribution $F$ and finite third
	absolute moment. Let $\kappa_{3,F}:=\E[(Y-\E Y)^3]$ for $Y\sim F$.
	Although $M_{3,c}$ depends on the realized table, its expectation
	over the table construction is
	\begin{equation*}
		\E[M_{3,c}]
		=-\kappa_{3,F}
		\left(1-3\sum_wP_w^2+2\sum_wP_w^3\right)
		\left(1-3\sum_j\mu_j^2+2\sum_j\mu_j^3\right).
	\end{equation*}
	When $\mu=\operatorname{Unif}([m])$, the second factor is
	$(m-1)(m-2)/m^2$. For standardized Gumbel variables,
	$\kappa_{3,F}=12\sqrt{6}\,\zeta(3)/\pi^3>0$, where $\zeta$
	is the Riemann zeta function, so $\E[M_{3,c}]\leq0$.
\end{remark}

\paragraph{Small-$\lambda$ regime.}

As $\lambda\to0$, the objective approaches the unregularized OT cost.
The following theorem shows that every limit point is an unregularized
OT solution. If this solution is unique, the coupling converges to it
regardless of $f$. In this case, KL converges exponentially, whereas
Pearson $\chi^2$ reaches the solution exactly for all sufficiently
small $\lambda$.

\begin{theorem}[Small-$\lambda$ regime]
\label{thm:hard-limit}
Suppose that $\Xi\in[m]$ and all entries $c_{wj}$ of the cost table are finite.
Let $f$ satisfy \Cref{def:normalized-f-generator}. For each $\lambda>0$, let $\pi_\lambda^f$ be a solution of
\eqref{eq:f-transport}, and let $\mathcal A_0$ denote the set
of minimizers of its unregularized counterpart ($\lambda=0$). Assume that some $\pi_0\in\mathcal A_0$ has finite expected cost and finite divergence $D_f(\pi_0\Vert\bP\otimes\mu)$.

\begin{subequations}
\begin{itemize}[leftmargin=*,itemsep=0.4em]
\item \emph{Value.} For every $\lambda>0$,
\begin{equation}\label{eq:hard-value-rate}
 0\leq \E_{\pi_\lambda^f}c-\E_{\pi_0}c
 \leq \lambda D_f(\pi_0\Vert\bP\otimes\mu).
\end{equation}

\item \emph{Endpoint.} Any entrywise limit of $\pi_\lambda^f$ along
 a sequence $\lambda\downarrow0$ belongs to $\mathcal A_0$.
If $\mathcal A_0=\{\pi_0\}$, every entry converges to that of $\pi_0$:
\begin{equation}\label{eq:hard-endpoint}
 \pi_\lambda^f(w,j)\longrightarrow\pi_0(w,j)
 \quad\text{for every }w\in\Voca,\ j\in[m],
 \qquad\lambda\downarrow0.
\end{equation}

\item \emph{Rates for KL and Pearson $\chi^2$.} If $\mathcal A_0=\{\pi_0\}$, there exist constants $a,b,\lambda_*>0$, depending on the cost table and marginals, such that
\begin{equation}
 \|\pi_\lambda^{\rm KL}-\pi_0\|_1\leq a e^{-b/\lambda}
 \quad(\lambda>0),
 \qquad
 \pi_\lambda^{\chi^2}=\pi_0
 \quad(0<\lambda<\lambda_*).
\end{equation}
Here $\|\pi-\pi_0\|_1=\sum_{w,j}|\pi(w,j)-\pi_0(w,j)|$.
\end{itemize}
\end{subequations}
\end{theorem}

\begin{proof}[Proof of \cref{thm:hard-limit}]
See \Cref{app:proof-hard-limit}.
\end{proof}

\begin{remark}[Related OT results]
	For a general class of convex regularizers,
	\citet[Proposition~3.8]{dimarino2020generalconvex} establish
	qualitative convergence to independence as $\lambda\to\infty$
	and to unregularized OT as $\lambda\to0$.
	In our case, for large $\lambda$, we give an explicit second-order asymptotic expansion in the finite-table setting, showing how the departure from independence depends on the cost, marginals and divergence.
	For small $\lambda$, exponential convergence in finite-dimensional
	entropic problems was established by
	\citet{cominetti1994asymptotic}, with explicit nonasymptotic bounds
	given by \citet{weed2018explicit}.
The cost bound in \eqref{eq:hard-value-rate} follows directly
from the comparison argument in
\citet[Proposition~A.1]{eckstein2024quantization}.
The convergence in \eqref{eq:hard-endpoint} follows from Tikhonov regularization \citep[Theorem~3.2]{mentagui2018robust}.
\end{remark}

%% file: tex/S3-block-method.tex
\section{Block OT with entropy calibration: solver and guarantees}
\label{sec:block-method}

\subsection{Solving the OT problem under an entropy constraint}
\label{sec:methods-transport}

We solve the KL-regularized OT problem in \eqref{eq:overview-block-ot} by alternating a coupling update with an adjustment of $\lambda$ towards the target entropy-loss fraction. Recall that $\boldsymbol P^{\rm blk}$ is the block distribution, $\boldsymbol u_m$ is the uniform column distribution, and $c(b,j)=-G_{bj}$ is the cost assigned to block $b$ and column $j$. For $\lambda>0$, the equivalent maximization problem is

\begin{equation}\label{eq:main-block-ot}
 \boldsymbol\pi_\lambda
 \in\argmax_{\boldsymbol\pi\in\Pi(\boldsymbol P^{\rm blk},\boldsymbol u_m)}
 \left\{\langle\boldsymbol\pi,\boldsymbol G\rangle
 -\lambda\KL{\boldsymbol\pi}{\boldsymbol P^{\rm blk}\otimes\boldsymbol u_m}\right\}.
\end{equation}
\Cref{alg:accelerated-ot} gives the full procedure for one token position.

\begin{algorithm}[!t]
\caption{Alternating updates of the block coupling and regularization}
\label{alg:accelerated-ot}
\begin{algorithmic}[1]
\Require Block probabilities $\boldsymbol P^{\mathrm{blk}}$,
cost table $c$, NTP entropy $H(\boldsymbol P)$ and target fraction $\beta\geq0$
\item[\textbf{Initialization:}]
$\lambda=1$, $\boldsymbol v=\boldsymbol u_m$, $a=1/2$,
$\lambda_{\min}=10^{-2}$, $\lambda_{\max}=10^2$
\item[\textbf{Stopping criteria:}]
Tolerance $\varepsilon_I\geq0$ and maximum iterations $N_{\rm it}\geq1$
\State Remove zero-mass blocks and the corresponding rows of $c$ \label{algline:support}
\If{$\beta=0$ or $H(\boldsymbol P^{\mathrm{blk}})=0$}
 \State \textbf{return} $\boldsymbol P^{\mathrm{blk}}\otimes\boldsymbol u_m$, zero entropy loss and status ``independent coupling''
\EndIf
\State $\beta\gets\min\!\left\{\beta,\,(1-10^{-8})H(\boldsymbol P^{\mathrm{blk}})/H(\boldsymbol P),\,\log m/H(\boldsymbol P)\right\}$ \label{algline:cap}
\State If $\beta=0$, return the independent coupling with zero entropy loss
\State Set $\delta_{\rm num}=10^{-12}H(\boldsymbol P^{\mathrm{blk}})/H(\boldsymbol P)$
\For{$s=0,\ldots,N_{\rm it}-1$}
 \State Form $\boldsymbol K_\lambda=\exp \{-c(b,j)/\lambda\}_{bj}$ \label{algline:kernel} \Comment{Evaluate updates in the log domain}
 \State $\boldsymbol u\gets\boldsymbol P^{\mathrm{blk}}/(\boldsymbol K_\lambda\boldsymbol v)$; $\boldsymbol v\gets\boldsymbol u_m/(\boldsymbol K_\lambda^\top\boldsymbol u)$ \label{algline:scaling} \Comment{One Sinkhorn iteration}
 \State $\log\boldsymbol v\gets\log\boldsymbol v-m^{-1}(\1^\top\log\boldsymbol v)\1$ \label{algline:center} \Comment{Center the column factors}
 \State $\boldsymbol u\gets\boldsymbol P^{\mathrm{blk}}/(\boldsymbol K_\lambda\boldsymbol v)$ \label{algline:refresh} \Comment{Form the current coupling}
 \State Rescale each column of $\operatorname{diag}(\boldsymbol u)\boldsymbol K_\lambda$ independently to sum to $1/m$, giving $\boldsymbol\pi_s$\label{algline:normalize}
 \State $\widetilde{\boldsymbol\pi}_s\gets\mathcal R(\boldsymbol\pi_s)$ using \eqref{eq:app-rank-one-rounding} \label{algline:repair} \Comment{Restore both marginals}
 \State  Compute the entropy-loss fraction $\widehat\beta_s$ using \eqref{eq:beta-s}\label{algline:loss} \Comment{Measure loss fraction}
 \If{$|\widehat\beta_s-\beta|\leq\varepsilon_I$ or $s=N_{\rm it}-1$}
  \State \textbf{return} $\widetilde{\boldsymbol\pi}_s$, $\widehat\beta_s$ and whether $|\widehat\beta_s-\beta|\leq\varepsilon_I$
 \EndIf
 \State $\lambda_{\rm new}\gets\operatorname{clip}_{[\lambda_{\min},\lambda_{\max}]}\!\left[\lambda\left\{\max(\widehat\beta_s,\delta_{\rm num})/\beta\right\}^{a}\right]$ \label{algline:lambda} \Comment{Adjust loss fraction}
 \State Rescale $\boldsymbol v\gets\exp\!\left\{(\lambda/\lambda_{\rm new})\log\boldsymbol v\right\}$; then set $\lambda\gets\lambda_{\rm new}$\label{algline:rescale}
\EndFor
\end{algorithmic}
\end{algorithm}

\paragraph{Initialization.}
We first remove zero-mass blocks and adjust the target to respect the entropy-loss bound. Line~\ref{algline:support} removes these blocks before the iterations. If the target or block entropy is zero, the algorithm returns the independent coupling, avoiding division by zero when $H(\boldsymbol P)=0$.  Otherwise, line~\ref{algline:cap} caps the entropy-loss budget $\beta H(\boldsymbol P)$ at $\min\{(1-10^{-8})H(\boldsymbol P^{\rm blk}),\log m\}$
to avoid unnecessary iterations towards an unattainable loss.
This cap follows the upper bound in \cref{thm:main-block-structure},
with a small margin (from the factor $1-10^{-8}$) below the block entropy.

\paragraph{Sinkhorn iterations.}
For each $\lambda>0$, Sinkhorn iterations adjust the coupling towards the prescribed marginals. Define $K_\lambda(b,j)=\exp\{-c(b,j)/\lambda\}$. The optimal coupling has the form $\boldsymbol\pi_\lambda=\operatorname{diag}(\boldsymbol u)\boldsymbol K_\lambda\operatorname{diag}(\boldsymbol v)$, where $\boldsymbol u$ and $\boldsymbol v$ scale its rows and columns \citep{cuturi2013sinkhorn}. To avoid numerical overflow and underflow, we store the kernel and scaling vectors in logarithmic form and evaluate the required sums using log-sum-exp \citep{schmitzer2019stabilized}. Line~\ref{algline:scaling} performs one Sinkhorn iteration by updating $\boldsymbol u$ and then $\boldsymbol v$.
We then form the current coupling from the updated scaling vectors. Line~\ref{algline:center} centers $\log\boldsymbol v$ by subtracting
its mean to prevent the overall scale from drifting. The row update
in line~\ref{algline:refresh} compensates for this rescaling through
$\boldsymbol u$, leaving the coupling unchanged. Line~\ref{algline:normalize} then normalizes each column of $\operatorname{diag}(\boldsymbol u)\boldsymbol K_\lambda$ to sum to $1/m$, giving the current coupling $\boldsymbol\pi_s$.

\paragraph{Marginal correction.}
After one or a few Sinkhorn iterations, the current matrix
$\boldsymbol\pi_s$ may not satisfy both marginal constraints:
each row update can alter the column sums, and vice versa.
Line~\ref{algline:normalize} fixes the column sums at $1/m$,
but the row sums may still differ from $\boldsymbol P^{\rm blk}$.
We therefore apply a correction $\mathcal R$ to restore both marginals before sampling from it.

The correction first removes excess mass, then fills the remaining
deficits \citep[Algorithm~2]{altschuler2017nearlinear}.
Write $\boldsymbol X=\boldsymbol\pi_s$,
$\boldsymbol a=\boldsymbol P^{\rm blk}$ and
$\boldsymbol b=\boldsymbol u_m$ for simplicity.
We scale down each row whose sum exceeds its target $a_i$,
leaving the other rows unchanged:
\[
X'_{ij}=x_iX_{ij},
\qquad
x_i=\min\left\{\frac{a_i}{\sum_jX_{ij}},1\right\}.
\]
We then do the same for columns whose sums exceed $b_j$:
\[
X''_{ij}=y_jX'_{ij},
\qquad
y_j=\min\left\{\frac{b_j}{\sum_iX'_{ij}},1\right\}.
\]
If a denominator is zero, set the corresponding scaling factor
$x_i$ or $y_j$ to one.
Multiplying row $i$ by $x_i$ makes its sum at most $a_i$.
Then multiplying column $j$ by $y_j$ makes its sum at most $b_j$
without increasing any row sum.

To fill the missing mass, define the row and column deficits
$\boldsymbol e_a=\boldsymbol a-\boldsymbol X''\1$ and
$\boldsymbol e_b=\boldsymbol b-(\boldsymbol X'')^\top\1$.
These vectors are nonnegative and have the same total mass
$\delta=\1^\top\boldsymbol e_a=\1^\top\boldsymbol e_b$.
If $\delta=0$, both marginals are already correct.
If $\delta>0$, adding $\boldsymbol e_a\boldsymbol e_b^\top/\delta$
fills both deficits exactly, giving
\begin{equation}\label{eq:app-rank-one-rounding}
	\mathcal R(\boldsymbol X)=
	\begin{cases}
		\boldsymbol X''+\boldsymbol e_a\boldsymbol e_b^\top/\delta,
		&\delta>0,\\
		\boldsymbol X'',&\delta=0.
	\end{cases}
\end{equation}
Thus $\mathcal R(\boldsymbol X)$ is nonnegative and satisfies $\mathcal R(\boldsymbol{X})\1=\boldsymbol{a}$ and $\mathcal R(\boldsymbol{X})^\top\1=\boldsymbol{b}$. The correction is small whenever the original marginal errors are small, due to the bound $\|\mathcal R(\boldsymbol X)-\boldsymbol X\|_1 \leq 2\bigl( \|\boldsymbol X\1-\boldsymbol a\|_1+ \|\boldsymbol X^\top\1-\boldsymbol b\|_1 \bigr)$ from \citet[Lemma~7]{altschuler2017nearlinear}.
Although this bound controls the correction through the marginal residuals, it does not by itself imply convergence to the OT optimum. We use the corrected coupling $\widetilde{\boldsymbol\pi}_s=\mathcal R(\boldsymbol\pi_s)$ both to evaluate entropy loss and to sample tokens through \eqref{eq:overview-lift}.

\paragraph{Stopping criterion and regularization update.}
We use the achieved entropy-loss fraction to decide whether to stop or update $\lambda$. Line~\ref{algline:loss} computes the corrected coupling's entropy-loss fraction,
\begin{equation}\label{eq:beta-s}
 \widehat\beta_s=
 \frac{\KL{\widetilde{\boldsymbol\pi}_s}{\boldsymbol P^{\mathrm{blk}}\otimes\boldsymbol u_m}}
 {H(\boldsymbol P)}.
\end{equation}
If $|\widehat\beta_s-\beta|\leq\varepsilon_I$ or the maximum number
of iterations is reached, the algorithm returns the corrected coupling.
The achieved entropy-loss fraction and whether the tolerance was met can
also be reported.

Otherwise, line~\ref{algline:lambda} updates $\lambda$ on the
logarithmic scale. Before clipping to the permitted interval, the update is
$\log\lambda_{\rm new}=\log\lambda+a\log\{\max(\widehat\beta_s,\delta_{\rm num})/\beta\}$, where $\delta_{\rm num}>0$ prevents taking the logarithm of zero.
Thus $\lambda$ increases when the achieved fraction exceeds the target
and decreases when it falls below the target.
The step size $a=1/2$ moderates this adjustment. Line~\ref{algline:rescale} then rescales $\log\boldsymbol v$ so that $\lambda_{\rm new}\log\boldsymbol v_{\rm new}=\lambda_{\rm old}\log\boldsymbol v_{\rm old}$, which preserves
the column adjustment $\lambda\log\boldsymbol v$ when $\lambda$
changes and provides a warm start for the next Sinkhorn iteration.

\begin{remark}[Marginal correction does not enforce the entropy budget]
The returned coupling retains a fraction $1-\widehat\beta_s$ of NTP entropy on average. Stopping within tolerance allows $\widehat\beta_s$ to exceed $\beta$ by at most $\varepsilon_I$. Stopping at the iteration limit provides no such guarantee. Marginal correction alone does not enforce the entropy budget.
\end{remark}

\paragraph{Batching and computational cost.}
In practice, we can process several available NTP distributions in
parallel by stacking their cost tables and scaling vectors.
Each problem uses its own $\lambda$, target and stopping criterion.
This accelerates the OT computations, while autoregressive
generation still requires sequential model evaluations.
Note that each Sinkhorn iteration and marginal correction costs $O(Bm)$.
Including the aggregation of token probabilities into blocks,
the total cost per position is $O(|\mathcal A|+N_{\rm it}Bm)$,
where $\mathcal A$ is the active vocabulary and $N_{\rm it}$
is the maximum number of iterations.

\subsection{Convergence and accuracy of entropy calibration}
\label{sec:accelerated-ot}

Meeting the target entropy-loss fraction $\beta$ requires choosing a suitable regularization parameter $\lambda$. Here $\beta>0$ denotes the target after the cap in line~\ref{algline:cap}. To understand how the algorithm finds this value, we first describe the entropy-loss fraction of the exact OT solution as a function of $\lambda$. For $H(\boldsymbol P)>0$, we write $\theta=\log\lambda$ and define
\[
\beta_{\rm eff}(\theta)
=\frac{\KL{\boldsymbol\pi_{e^\theta}}{\boldsymbol P^{\rm blk}\otimes\boldsymbol u_m}}{H(\boldsymbol P)}.
\]
The calibration problem is therefore to find $\theta^\star$ such that $\beta_{\rm eff}(\theta^\star)=\beta$.
The achieved entropy-loss fraction $\widehat\beta_s$ in \eqref{eq:beta-s} approximates $\beta_{\rm eff}(\theta_s)$. We analyze convergence in terms of the OT approximation error and the numerical lower bound used in the update. With $\theta_s=\log\lambda_s$, line~\ref{algline:lambda} of
Algorithm~\ref{alg:accelerated-ot} becomes
\begin{equation}\label{eq:main-single-loop-update}
 \theta_{s+1}=\operatorname{proj}_{\Theta}\left\{\theta_s+a\log\left(\frac{\max\{\widehat\beta_s,\delta_{\rm num}\}}{\beta}\right)\right\}
 \quad\text{with} \quad \Theta=[\log\lambda_{\min},\log\lambda_{\max}].
\end{equation}

\paragraph{Entropy loss decreases with increased regularization.}
Increasing $\lambda$ cannot increase the entropy loss of the exact
OT solution. This explains why the algorithm increases $\lambda$
when the achieved fraction exceeds the target (that is, when $\widehat\beta_s>\beta$).

\begin{proposition}[Monotonicity of the KL divergence]
\label{prop:main-information-monotone}
For the OT problem in \eqref{eq:main-block-ot}, the divergence $\KL{\boldsymbol\pi_\lambda}{\boldsymbol P^{\rm blk}\otimes\boldsymbol u_m}$ is nonincreasing in $\lambda>0$.
Moreover, if $0<\lambda_1<\lambda_2$ and
$\boldsymbol\pi_{\lambda_1}\neq\boldsymbol\pi_{\lambda_2}$, then
$\KL{\boldsymbol\pi_{\lambda_1}}{\boldsymbol P^{\rm blk}\otimes\boldsymbol u_m}
>
\KL{\boldsymbol\pi_{\lambda_2}}{\boldsymbol P^{\rm blk}\otimes\boldsymbol u_m}$.
\end{proposition}

\begin{proof}[Proof of \Cref{prop:main-information-monotone}]
See Appendix~\ref{app:proof-block-solver}.
\end{proof}

\paragraph{Convergence rate.}
To reach the target $\beta$, each adjustment of $\lambda$ must
bring $\beta_{\rm eff}(\theta)$ closer to $\beta$.
We quantify this change by
$\nu(\theta):=-\rd\log\beta_{\rm eff}(\theta)/\rd\theta$,
where $\theta=\log\lambda$.
Thus $\nu(\theta)$ measures the relative decrease in the entropy-loss fraction
per relative increase in $\lambda$.
For example, $\nu\approx2$ means that a small $1\%$ increase in
$\lambda$ reduces the entropy-loss fraction by about $2\%$.
The following assumption bounds this sensitivity and relates
the step size $a$ to these bounds to ensure convergence.

\begin{assumption}[Regularity of the entropy-loss response]
\label{ass:main-feedback-regularity}
The exact entropy-loss fraction $\beta_{\rm eff}(\theta)$ is positive and continuously differentiable on a closed interval $\Theta$ containing the initial iterate $\theta_0$ and a solution $\theta^\star$ of $\beta_{\rm eff}(\theta^\star)=\beta$. Its relative sensitivity $\nu(\theta)$ and the step size $a>0$ satisfy
\begin{equation*}
 0<\underline\nu\leq\nu(\theta)\leq\overline\nu<\infty\quad(\theta\in\Theta),
 \qquad
 q:=\max\{|1-a\underline\nu|,|1-a\overline\nu|\}<1.
\end{equation*}
\end{assumption}

\begin{remark}[Sensitivity at large $\theta$]
\label{rem:large-theta-sensitivity}
	The sensitivity conditions in \Cref{ass:main-feedback-regularity}
	hold for sufficiently large $\theta$.
	Indeed, the divergence expansion in
	\eqref{eq:local-divergence-expansion} of \cref{thm:f-local} gives
	\[
	\beta_{\rm eff}(\theta)
	=\frac{\sigma_c^2}{2H(\boldsymbol P)}e^{-2\theta}
	\{1+O(e^{-\theta})\},
	\]
	where $\sigma_c^2 > 0$ is the weighted
	second moment of the centered cost defined in
	\eqref{eq:centered-cost-moments}.
	The corresponding derivative expansion gives
	$\nu(\theta)=2+O(e^{-\theta})$, so $\nu(\theta)$ stays close
	to $2$ on a sufficiently large-$\theta$ interval.
	We can therefore choose a proper step size $a$ for which $q<1$.
\end{remark}

\begin{remark}[Rationale for choosing $a=1/2$]
	The expansion in \Cref{rem:large-theta-sensitivity} gives
	$\beta_{\rm eff}(\log\lambda)\approx C/\lambda^2$,
	where $C=\sigma_c^2/\{2H(\boldsymbol P)\}$.
	With an exact OT solution,
	$\widehat\beta_s=\beta_{\rm eff}(\log\lambda_s)
	\approx C/\lambda_s^2$ for large $\lambda_s$.
	Ignoring the numerical lower bound and clipping, choosing $a=1/2$
	gives
	\[
	\lambda_{s+1}
	=\lambda_s\sqrt{\frac{\widehat\beta_s}{\beta}}
	\approx\lambda_s\sqrt{\frac{C/\lambda_s^2}{\beta}}
	=\sqrt{\frac{C}{\beta}}.
	\]
	Thus
	$\beta_{\rm eff}(\log\lambda_{s+1})
	\approx C/\lambda_{s+1}^2=\beta$. It implies that one update approximately reaches the target $\beta$ when both parameters $\lambda_s, \lambda_{s+1}$ lie in the large-$\lambda$ regime.
\end{remark}

\begin{theorem}[Convergence of the regularization update]
\label{thm:main-feedback-rate}
Let $e_s=\log\max\{\widehat\beta_s,\delta_{\rm num}\}
-\log\beta_{\rm eff}(\theta_s)$ denote the error in the
logarithmic entropy-loss fraction.
Under \Cref{ass:main-feedback-regularity}, the iterates in \eqref{eq:main-single-loop-update} satisfy
\begin{equation*}
 |\theta_s-\theta^\star|
 \leq q^s|\theta_0-\theta^\star|+a\sum_{j=0}^{s-1}q^{s-1-j}|e_j|.
\end{equation*}
\end{theorem}

\Cref{thm:main-feedback-rate} shows how the errors $e_s$ affect
the convergence of $\theta_s$ to $\theta^\star$.
When $e_s\equiv0$, the iterates $\theta_s$ converge geometrically to
$\theta^\star$ with contraction factor $q$.
This occurs when each OT problem is solved exactly and its
entropy-loss fraction $\widehat\beta_s$ is at least $\delta_{\rm num}$.
If $|e_s|\leq\varepsilon$ for all $s$, the bound instead gives
$\limsup_{s\to\infty}|\theta_s-\theta^\star|
\leq a\varepsilon/(1-q)$.
If the errors decay geometrically as $|e_s|=O(r^s)$,
where $0<r<1$, then
$|\theta_s-\theta^\star|=O(\max\{q,r\}^s)$ for $r\neq q$
and $O(sq^{s-1})$ for $r=q$.

\begin{proof}[Proof of \Cref{thm:main-feedback-rate}]
See Appendix~\ref{app:proof-block-solver}.
\end{proof}

\subsection{Marginal preservation and entropy loss}\label{sec:block-properties}

\begin{theorem}[Marginal preservation and entropy-loss identity]
\label{thm:main-block-structure}
Fix an NTP distribution $\boldsymbol P$, a partition $g$ with block distribution $\boldsymbol P^{\rm blk}$, and a coupling $\boldsymbol\pi^\star\in\Pi(\boldsymbol P^{\rm blk},\boldsymbol u_m)$. Let $J\sim\operatorname{Unif}([m])$, set $r(b\mid j)=m\pi^\star(b,j)$, and define $\boldsymbol Q(\cdot\mid j)$ by \eqref{eq:overview-lift}. The result applies to both optimal and corrected numerical couplings. Let $W_{\mathrm{next}}\mid J=j\sim\boldsymbol Q(\cdot\mid j)$ and let $B_{\mathrm{next}}=g(W_{\mathrm{next}})$ denote its block. Write $\pi^{\rm tok}(w,j)=Q(w\mid j)/m$ for the induced token--column joint law. Then
\begin{align*}
 \frac1m\sum_{j=1}^m Q(w\mid j)&=P_w,\\
 I_{\pi^{\rm tok}}(W_{\mathrm{next}};J)=I_{\boldsymbol\pi^\star}(B_{\mathrm{next}};J)&=\KL{\boldsymbol\pi^\star}{\boldsymbol P^{\rm blk}\otimes\boldsymbol u_m}\\
 &=H(\boldsymbol{P})-\E_JH\{\boldsymbol{Q}(\cdot\mid J)\}\leq\min\{H(\boldsymbol P^{\rm blk}),\log m\}.
\end{align*}
\end{theorem}

\begin{proof}[Proof of \Cref{thm:main-block-structure}]
See Appendix~\ref{app:proof-block-solver}.
\end{proof}

\begin{remark}[Preservation of the sequence distribution]
\Cref{thm:main-block-structure} establishes unbiasedness at a single
position. To extend this guarantee to the entire response, we use
repeated-context masking: watermark only the first occurrence of each
context window and sample directly from the original NTP distribution
when the window repeats. Under \Cref{ass:idealized-pseudorandomness},
sequence-level unbiasedness then follows by the context-history argument
of \citet[Corollary~15]{hu2023unbiased}, applied to our
single-position guarantee.
\end{remark}

%% file: tex/S4-detection-theory.tex
\section{Watermark detection: calibration and power}
\label{sec:detection}

\subsection{Computing detection thresholds}
\label{sec:detection-thresholds}
For the unweighted score $S_n=\sum_{t=1}^nY_t$ defined in Section~\ref{sec:methods-detection}, larger values provide stronger evidence of watermarking. Unless otherwise stated, the experiments use the random-key Monte Carlo calibration described below at nominal false positive rate $\alpha$. We first give the Gamma threshold as a theoretical reference under \Cref{ass:idealized-pseudorandomness}.

\begin{assumption}[Idealized pseudorandomness]
\label{ass:idealized-pseudorandomness}
Over the random key, distinct context windows generate independent random draws, while repeated context windows reuse the same values. At each context, the variables $Z_{bj}$ used to construct the cost table are independent standard Gumbel variables. The partition, cost table and selected column use mutually independent randomness, and the column is uniform over $[m]$.
\end{assumption}

\paragraph{Deduplication and Gamma critical values.}
We retain only the first occurrence of each (context window, block) pair within a response. The context window determines the cost table and selected column, while the block identifies the row. This rule prevents reuse of the same table entry while allowing different blocks at the same context to contribute.

For unwatermarked text independent of the key, this yields independent scores under \Cref{ass:idealized-pseudorandomness}. Conditional on the text, partitions and selected columns, deduplication selects distinct entries without inspecting their values. The retained Gumbel values are therefore i.i.d. standard Gumbel, and the transformed scores are i.i.d. $\operatorname{Exp}(1)$.

Conditional on the retained count $n\geq1$, their sum $S_n$ follows $\operatorname{Gamma}(n,1)$, with shape $n$ and scale one. We declare a watermark when $S_n$ exceeds its $(1-\alpha)$ quantile, $F^{-1}_{\operatorname{Gamma}(n,1)}(1-\alpha)$, giving a false positive rate of $\alpha$ under these conditions. Responses with no retained positions receive no detection. The independence argument applies to unwatermarked text. It does not assert independence of scores in watermarked text.

\paragraph{Monte Carlo calibration with random keys.}
We calibrate the statistic by resampling keys while keeping the observed text fixed, following the randomization approach of \citet{kuditipudi2023robust,piet2023mark}. Let $x$ denote the text and $\texttt{Key}_0$ the tested key. Draw $M$ independent keys $\texttt{Key}_1,\ldots,\texttt{Key}_M$ from the same key distribution. For each key, reconstruct the partition, cost table and selected columns, apply the same detection rule, and compute $S_b=S(x,\texttt{Key}_b)$. In particular, (context window, block) deduplication is recomputed for each key, so the retained count may vary. The Monte Carlo upper-tail $p$-value is
\[
 \widehat p=\frac{1+\sum_{b=1}^{M}\mathbf 1\{S_b\geq S_0\}}{M+1}.
\]
We reject when $\widehat p\leq\alpha$. Equivalently, let $S_{(1)}\leq\cdots\leq S_{(M)}$ be the ordered simulated statistics and $q=\lfloor\alpha(M+1)\rfloor$. If $q\geq1$, the critical value is $S_{(M-q+1)}$, and rejection requires $S_0>S_{(M-q+1)}$. If $q=0$, the simulation count is too small to reject at level $\alpha$. This order-statistic rule accounts for finite simulation size rather than using an interpolated empirical quantile. If the unwatermarked text is independent of $\texttt{Key}_0$, and $\texttt{Key}_0,\ldots,\texttt{Key}_M$ are i.i.d., then conditional on $x$ the statistics are exchangeable. The rank of $S_0$ among them gives $\mathbb{P}(\widehat p\leq\alpha\mid x)\leq\alpha$, with ties treated conservatively. Thus the probability of no false detection is at least $1-\alpha$ for finite $M$. This guarantee averages over the tested and simulated keys. It does not assert the same error rate for every fixed key.

Unlike Gamma calibration, this argument does not require independent scores across positions or ideal independent PRF outputs. It requires only the stated key sampling and the same fixed statistic for every key. It also applies without deduplication, provided that repeated entries are retained in both the observed and simulated statistics. The simulation must reproduce the full detection procedure rather than replace its scores by independent exponential draws. We choose the detection rule and $M$ before examining the test result.

\subsection{The power--diversity trade-off}
\label{sec:theoretical-pareto}

\paragraph{Hypothesis testing formulation.}
Let $H_0$ denote unwatermarked generation and $H_1$ denote watermarked generation. Consider $n$ token--pseudorandom pairs $(W_t,\Xi_t)$, with the prompt held fixed. Let $\mathcal F_{t-1}=\sigma(W_{1:t-1},\Xi_{1:t-1})$ be the $\sigma$-field representing the history before position $t$. A random variable is $\mathcal F_{t-1}$-measurable if its value is determined by this history. Let $\boldsymbol P_t$ be the corresponding $\mathcal F_{t-1}$-measurable NTP distribution and $\mu$ the pseudorandomness law.

\begin{workinghypotheses}[Conditional token--pseudorandom laws]
\label{hyp:conditional-detection-pairs}
For every $t=1,\ldots,n$, the conditional laws satisfy
\[
\begin{aligned}
H_0:\quad \mathcal L_0(W_t,\Xi_t\mid\mathcal F_{t-1})
&=\boldsymbol P_t\otimes\mu,\\
H_1:\quad \mathcal L_1(W_t,\Xi_t\mid\mathcal F_{t-1})
&=\pi_t,\qquad \pi_t\in\Pi(\boldsymbol P_t,\mu),
\end{aligned}
\]
where $\mathcal L_j(\,\cdot\mid\mathcal F_{t-1})$ denotes the conditional probability distribution under $H_j$, and $\pi_t$ is an $\mathcal F_{t-1}$-measurable coupling. Both hypotheses use the same NTP rule at any given history. Write $P_j^{(n)}$ for the resulting joint law of the $n$ pairs under $H_j$.
\end{workinghypotheses}

Under $H_0$, each token is conditionally independent of its associated pseudorandomness. Under $H_1$, watermarking couples them while preserving both conditional marginals. The coupling $\pi_t$ can be obtained from our block construction through \eqref{eq:overview-lift}. This model allows the NTP distribution to depend on earlier tokens, but requires fresh pseudorandomness at each position. Removing repeated scores alone does not guarantee this condition for watermarked text.

\begin{definition}[Detection power]
\label{def:detection-power}
A possibly randomized test $\varphi$ taking values in $[0,1]$ has level $\alpha$ if $\E_{P_0^{(n)}}\varphi\leq\alpha$. Its power is $\E_{P_1^{(n)}}\varphi$. The optimal level-$\alpha$ power, attainable by a detector that knows both joint laws, is
\[
\operatorname{Power}_\alpha(P_0^{(n)},P_1^{(n)})
:=\sup_{\varphi:\,\E_{P_0^{(n)}}\varphi\leq\alpha}\E_{P_1^{(n)}}\varphi.
\]
\end{definition}

Define the total expected NTP entropy by $\mathcal H_n=\sum_{t=1}^n\E_1 H(\boldsymbol P_t)>0$ and the total expected entropy loss by $\mathcal I_n=\sum_{t=1}^n\E_1[D_{\rm KL}(\pi_t\Vert\boldsymbol P_t\otimes\mu)]<\infty$, where $\E_1$ averages over histories under $H_1$.
The total average retained entropy is therefore $\mathcal H_n-\mathcal I_n$.

\begin{proposition}[Entropy loss is necessary for detection]
\label{prop:power-entropy-bound}
Under \Cref{hyp:conditional-detection-pairs},
\begin{equation}\label{eq:general-power-entropy}
\operatorname{Power}_\alpha(P_0^{(n)},P_1^{(n)})
\leq\min\left\{1,\alpha+\sqrt{\mathcal I_n/2}\right\}.
\end{equation}
In particular, zero entropy loss limits power to $\alpha$, while power at least $\alpha+\varepsilon$ requires $\mathcal I_n\geq2\varepsilon^2$.
\end{proposition}

\begin{proof}[Proof of \Cref{prop:power-entropy-bound}]
See Appendix~\ref{app:proof-detection}.
\end{proof}

This bound applies to every detector in the model. It need not be tight. The Gaussian setting below gives an explicit expression for the optimal power.

\paragraph{An explicit relation in a local Gaussian model.}
When many positions each contribute a weak watermark signal, the log-likelihood ratio may have a Gaussian limit. We state the required limit as an additional assumption following the local asymptotic normality framework \citep[Chapter~7]{van2000asymptotic}.

\begin{assumption}[Local Gaussian likelihood-ratio limit]
\label{ass:local-detection}
Consider a sequence of experiments satisfying \Cref{hyp:conditional-detection-pairs}, allowing $\pi_t$, $\boldsymbol P_t$ and $\mu$ to depend on $n$. Assume $\max_{t\leq n}\E_1[D_{\rm KL}(\pi_t\Vert\boldsymbol P_t\otimes\mu)]\to0$ and $\mathcal I_n\to \mathcal I_\infty\in(0,\infty)$. For $L_n=\log\{\rd P_1^{(n)}/\rd P_0^{(n)}\}$, assume
\[
L_n\Rightarrow N(-\mathcal I_\infty,2\mathcal I_\infty)\quad\text{under }H_0,
\qquad
L_n\Rightarrow N(\mathcal I_\infty,2\mathcal I_\infty)\quad\text{under }H_1.
\]
\end{assumption}

\begin{theorem}[Local oracle Pareto frontier]
\label{thm:local-pareto-frontier}
Under \Cref{ass:local-detection}, the optimal level-$\alpha$ power satisfies
\[
\operatorname{Power}_\alpha(P_0^{(n)},P_1^{(n)})
=\Phi\!\left(\sqrt{2\mathcal I_n}-z_{1-\alpha}\right)+o(1).
\]
If $D_{\rm KL}(\pi_t\Vert\boldsymbol P_t\otimes\mu)=\beta H(\boldsymbol P_t)$ at every position almost surely under $H_1$, then $\mathcal I_n=\beta\mathcal H_n$, giving
\[
\operatorname{Power}_\alpha(P_0^{(n)},P_1^{(n)})
=\Phi\!\left(\sqrt{2\beta\mathcal H_n}-z_{1-\alpha}\right)+o(1).
\]
Here $\Phi$ is the standard normal distribution function, $z_{1-\alpha}=\Phi^{-1}(1-\alpha)$, and $\beta$ may depend on $n$.
\end{theorem}

\begin{proof}[Proof of \Cref{thm:local-pareto-frontier}]
See Appendix~\ref{app:proof-detection}.
\end{proof}

\subsection{Weighted detection for \methodname{}}
\label{sec:score-laws}

\paragraph{Scores and null calibration.}
We apply the same (context window, block) deduplication as in Appendix~\ref{sec:detection-thresholds}, and index the retained positions by $t=1,\ldots,n$. Following Section~\ref{sec:our-method}, write $G_{t,b,j}=(Z_{t,b,j}-\gamma)/(\pi/\sqrt6)$ for the standardized Gumbel entries, so $c_t(b,j)=-G_{t,b,j}$. At the observed block $B_t=g_t(W_t)$ and selected column $J_t$, the detector uses $Y_t=-\log\{1-F_G(Z_{t,B_t,J_t})\}$.

Under $H_0$ in \Cref{hyp:conditional-detection-pairs} and \Cref{ass:idealized-pseudorandomness}, the retained scores satisfy $Y_t\overset{\rm iid}{\sim}\operatorname{Exp}(1)$. We consider the weighted detection statistic $\sum_t\omega_tY_t$, where the weights are nonnegative, not all zero, and chosen without using the Gumbel scores.
One can calibrate this statistic either by a Gamma approximation or by Monte Carlo simulation. For fixed weights, matching its expectation and variance gives a Gamma approximation with shape $k_\omega=(\sum_t\omega_t)^2/\sum_t\omega_t^2$ and scale $\theta_\omega=\sum_t\omega_t^2/\sum_t\omega_t$ \citep[Section~3.2]{sander2026textseal}, which is exact for equal weights. Alternatively, random-key Monte Carlo calibration directly estimates the null distribution, as described in Appendix~\ref{sec:detection-thresholds}. Our experiments use the latter.

\paragraph{Mean shifts and detection power.}
Let $\mathcal F_{t-1}$ contain the information available before observing score $Y_t$, and require $\omega_t$ to be determined by this information. Write $\mu_0$ and $\sigma_0^2>0$ for the common null conditional mean and variance, and define
\[
 Z_n(Y;\boldsymbol\omega)=\frac{\sum_t\omega_t(Y_t-\mu_0)}{s_{0,n}},
 \qquad s_{0,n}^2=\sigma_0^2\sum_t\omega_t^2.
\]
For the exponential scores above, $\mu_0=\sigma_0^2=1$.
Under $H_1$, let $d_t=\E_1(Y_t\mid\mathcal F_{t-1})-\mu_0$ be the mean shift at position $t$. The standardized mean shift and accumulated conditional variance are
\[
 \Delta_n(\boldsymbol\omega)=\frac{\sum_t\omega_td_t}{s_{0,n}},
 \qquad
 V_{1,n}=\sum_t\omega_t^2\Var_1(Y_t\mid\mathcal F_{t-1}).
\]

\begin{assumption}[Conditional moments for weighted scores]
\label{ass:weighted-score-regularity}
The weights $\omega_t$ are $\mathcal F_{t-1}$-measurable, and under $H_0$, $\E_0(Y_t\mid\mathcal F_{t-1})=\mu_0$ and $\Var_0(Y_t\mid\mathcal F_{t-1})=\sigma_0^2\in(0,\infty)$. Under each $H_h$, $h\in\{0,1\}$, there is a deterministic sequence $a_{h,n}>0$ such that $s_{0,n}^2/a_{h,n}^2\to1$ in probability. Define $X_{h,t}=\omega_t\{Y_t-\E_h(Y_t\mid\mathcal F_{t-1})\}$. For every $\epsilon>0$, assume
\[
 \frac{1}{a_{h,n}^2}\sum_t\E_h\left[X_{h,t}^2\1\{|X_{h,t}|>\epsilon a_{h,n}\}\mid\mathcal F_{t-1}\right]\to0
 \quad\text{in probability under }H_h.
\]
\end{assumption}

\begin{theorem}[Power of weighted-score detectors]
\label{thm:weighted-score-limit}
Under \Cref{ass:weighted-score-regularity}, suppose $\Delta_n(\boldsymbol\omega)\to\delta\in\R$ and $V_{1,n}/s_{0,n}^2\to\tau^2>0$ in probability under $H_1$. Then
\[
 Z_n(Y;\boldsymbol\omega)\Rightarrow N(0,1)\quad\text{under }H_0,
 \qquad
 Z_n(Y;\boldsymbol\omega)\Rightarrow N(\delta,\tau^2)\quad\text{under }H_1.
\]
The upper-tail test with threshold $z_{1-\alpha}$ has asymptotic level $\alpha$ and power $\Phi\{(\delta-z_{1-\alpha})/\tau\}$. For fixed nonnegative shifts $(d_t)$, not all zero, $\Delta_n$ is maximized by $\omega_t\propto d_t$.
\end{theorem}
\begin{proof}[Proof of \Cref{thm:weighted-score-limit}]
See Appendix~\ref{app:proof-detection}.
\end{proof}

\paragraph{Why weight by entropy?}
With fresh independent Gumbel vectors at each position, the following result bounds the mean shift from below by a quantity proportional to the NTP entropy. We use standardized Gumbel scores, with $\mathcal F_{t-1}$ containing the preceding generation history and current partition.

\begin{proposition}[Entropy weighting in the population Gumbel model]
\label{prop:ours-entropy-weighting}
At position $t$, let $\Xi_t=\boldsymbol Z_t\sim\mu=\operatorname{Gumbel}(0,1)^{\otimes B}$ be independent of $\mathcal F_{t-1}$, and set $G_{t,b}=(Z_{t,b}-\gamma)/(\pi/\sqrt6)$. Conditional on that history and the partition, suppose
\[
 \pi_t\in\argmax_{\pi\in\Pi(\boldsymbol P_t^{\rm blk},\mu)}
 \left\{\E_\pi[G_{t,B_t}]: I_\pi(B_t;\Xi_t)\leq\beta H(\boldsymbol P_t)\right\},
 \qquad B_t=g_t(W_t),
\]
for $0\leq\beta\leq1$, with the budget attained. For nonnegative weights determined before observing the current score, with $\sum_t\omega_t^2>0$, the standardized mean shift for the Gumbel scores satisfies
\[
 \Delta_n(\boldsymbol\omega)
 :=\frac{\sum_t\omega_t\E_1(G_{t,B_t}\mid\mathcal F_{t-1})}{\sqrt{\sum_t\omega_t^2}}
 \geq\frac{\sqrt6}{\pi}\,\beta\,
 \frac{\sum_t\omega_tH(\boldsymbol P_t)}{\sqrt{\sum_t\omega_t^2}}.
\]
When $\sum_tH(\boldsymbol P_t)^2>0$, weights $\omega_t\propto H(\boldsymbol P_t)$ maximize this lower bound.
\end{proposition}
\begin{proof}[Proof of \Cref{prop:ours-entropy-weighting}]
See Appendix~\ref{app:proof-detection}.
\end{proof}

This bound concerns population Gumbel scores. Extending it to finite tables, the exponential transform $Y_t$, proxy entropy weights or selection by deduplication requires further analysis.
Empirically, the 300-token comparison in Section~\ref{sec:detector-ablation} shows that proxy-entropy weighting improves detection power over the unweighted sum most clearly at smaller $\beta$ (Figure~\ref{fig:detection-score-current}).

\begin{remark}[Worst-case guarantees and finite-sample power]
\label{rem:detection-optimality}
\citet{li2024statistical} design detection rules that optimize worst-case asymptotic detection efficiency over a specified class of NTP distributions, with the worst case attained at a least-favorable distribution. \citet{li2024optimal} establish optimal detection boundaries under human edits and study least-favorable detection efficiency. Practical generation settings need not resemble these worst-case regimes. We therefore use the unweighted statistic for its simple computation and strong empirical performance.
\end{remark}

%% file: tex/S5-speculative-shared-key.tex
\section{Speculative sampling with a shared key}
\label{sec:shared-key-speculative}

\methodname{} can be combined with speculative sampling to accelerate LLM inference by applying Algorithm~\ref{alg:accelerated-ot} to both the draft and target distributions using a shared secret key.
By the distribution-preserving property of speculative sampling, this construction preserves the average retained entropy and unbiasedness of direct watermarked target generation, as shown in Appendix~\ref{sec:shared-key-preservation}.

\subsection{Generation and detection with speculative sampling}
\label{sec:shared-key-algorithm}

Algorithm~\ref{alg:shared-key-speculative} describes one round of generation, with $i$ indexing positions within that round.
Let $\boldsymbol P_i^{\rm d}$ and $\boldsymbol P_i^{\rm t}$ denote the original draft and target NTP distributions at position $i$ within the round, and let $\boldsymbol Q_i^{\rm d}$ and $\boldsymbol Q_i^{\rm t}$ denote their watermarked distributions obtained from Algorithm~\ref{alg:accelerated-ot}.
The models share a secret key and use the same keyed inputs at a given context, but their different NTP distributions and watermark configurations can produce different token probabilities.
Verification uses these watermarked probabilities to preserve the target's watermarked output distribution.

\begin{algorithm}[t!]
	\caption{One round of shared-key  speculative sampling with \methodname{}}
	\label{alg:shared-key-speculative}
	\begin{algorithmic}[1]
		\Require Previously generated tokens, draft and target models, shared key, and draft length $K$.
		\For{$i=1,\ldots,K$}\label{algline:spec-draft-start} \Comment{Sequential drafting}
		\State Compute $\boldsymbol P_i^{\rm d}$ given the previously generated tokens and $x_{1:i-1}$.
		\State Apply Algorithm~\ref{alg:accelerated-ot} to $\boldsymbol P_i^{\rm d}$ to obtain $\boldsymbol Q_i^{\rm d}$, then sample $x_i\sim\boldsymbol Q_i^{\rm d}$.\label{algline:spec-draft-sample}
		\EndFor\label{algline:spec-draft-end}
		\State Compute $\boldsymbol P_1^{\rm t},\ldots,\boldsymbol P_{K+1}^{\rm t}$ in parallel with one target-model evaluation.\label{algline:spec-target-evaluation}
		\State Apply Algorithm~\ref{alg:accelerated-ot} in parallel to $\boldsymbol P_1^{\rm t},\ldots,\boldsymbol P_{K+1}^{\rm t}$, obtaining $\boldsymbol Q_1^{\rm t},\ldots,\boldsymbol Q_{K+1}^{\rm t}$. \label{algline:spec-target-ot}\Comment{Batched OT}
		\State Compute $Q_i^{\rm t}(x_i)/Q_i^{\rm d}(x_i)$ for all $i=1,\ldots,K$ in parallel.\label{algline:spec-ratios}
		\State Set $r_0=1$ and compute $r_1,\ldots,r_K$ sequentially using \eqref{eq:shared-block-ratios}.\label{algline:spec-recursion}
		\State Compute $h_1,\ldots,h_K$ in parallel using \eqref{eq:shared-block-tests}.\label{algline:spec-thresholds}
		\State Draw independent $U_1,\ldots,U_K\sim\operatorname{Unif}(0,1)$ and evaluate all comparisons $U_i\leq h_i$ in parallel.\label{algline:spec-tests}
		\State Set $L_{\rm keep}=\max\bigl(\{0\}\cup\{i:U_i\leq h_i\}\bigr)$. \Comment{Longest retained prefix}\label{algline:spec-retain}
		\If{$L_{\rm keep}<K$}
		\State Sample $W_{\rm extra}\sim\boldsymbol R_{L_{\rm keep}}$ using \eqref{eq:shared-block-residual}. \Comment{Correction token}\label{algline:spec-correction}
		\Else
		\State Sample $W_{\rm extra}\sim\boldsymbol Q_{K+1}^{\rm t}$. \Comment{Bonus token}\label{algline:spec-bonus}
		\EndIf
		\State Append $(x_1,\ldots,x_{L_{\rm keep}},W_{\rm extra})$ to the previously generated tokens.\label{algline:spec-append}
	\end{algorithmic}
\end{algorithm}

\paragraph{Drafting and target evaluation.}
At the start of each round, the draft model proposes $K$ tokens sequentially from its watermarked distributions (lines~\ref{algline:spec-draft-start}--\ref{algline:spec-draft-end}).
Since the draft model is small, this process is generally very fast.
Then, once the draft tokens $x_{1:K}$ are given, the target model computes the NTP distributions at these positions and the following position in a single model evaluation (line~\ref{algline:spec-target-evaluation}), then solves their OT problems in a batch to obtain the watermarked target distributions (line~\ref{algline:spec-target-ot}).

\paragraph{Block verification.}
Block verification evaluates the draft tokens jointly to determine how many consecutive draft tokens to retain \citep{sun2025blockverification}. It retains at least as many draft tokens on average as standard token-by-token verification. An equivalent algorithm, accelerated speculative sampling, was independently developed by \citet{hu2024accelerated}. Here we adopt the block verification formulation for its simplicity.

For each $i$, let $r_i$ denote the probability of retaining the first $i$ draft tokens $x_{1:i}$. These retention probabilities are computed sequentially from $r_0=1$ (line~\ref{algline:spec-recursion}), using the target-to-draft probability ratios computed in parallel in line~\ref{algline:spec-ratios}:
\begin{equation}
	r_i=\min\left\{r_{i-1}\frac{Q_i^{\rm t}(x_i)}{Q_i^{\rm d}(x_i)},1\right\},\qquad i=1,\ldots,K.
	\label{eq:shared-block-ratios}
\end{equation}

To sample the number of draft tokens to retain, denoted by $L_{\rm keep}$, block verification uses a threshold $h_i$ at each position $i$. They are chosen so that selecting the largest passing index yields the retention probabilities $r_i$ above, that is, $\mathbb{P}(L_{\rm keep}\geq i\mid x_{1:i})=r_i$. Line~\ref{algline:spec-thresholds} computes them in parallel:
\begin{equation}
	z_i=\sum_{w\in\mathcal V}[r_iQ_{i+1}^{\rm t}(w)-Q_{i+1}^{\rm d}(w)]_+,\qquad
	h_i=\frac{z_i}{z_i+1-r_i},\quad 1\leq i<K,\qquad h_K=r_K,
	\label{eq:shared-block-tests}
\end{equation}
where $[a]_+=\max(a,0)$, and $h_i=1$ when both its numerator and denominator are zero. Line~\ref{algline:spec-tests} draws independent $U_i\sim\operatorname{Unif}(0,1)$ and checks $U_i\leq h_i$ in parallel. Line~\ref{algline:spec-retain} sets $L_{\rm keep}$ to the largest index that passes, or zero if none passes. All tokens $x_{1:L_{\rm keep}}$ are retained, even if a comparison at some index $i<L_{\rm keep}$ fails.
After retaining these tokens, the algorithm samples one additional token as follows.

\paragraph{Correction and bonus tokens.}
If $L_{\rm keep}<K$, line~\ref{algline:spec-correction} samples a correction token at position $L_{\rm keep}+1$. Its distribution compensates for the probability mass not supplied by accepted draft tokens. Specifically, the correction token equals $w$ with probability
\begin{equation}
	R_{L_{\rm keep}}(w)=
	\frac{[r_{L_{\rm keep}}Q_{L_{\rm keep}+1}^{\rm t}(w)-Q_{L_{\rm keep}+1}^{\rm d}(w)]_+}
	{\sum_{v\in\mathcal V}[r_{L_{\rm keep}}Q_{L_{\rm keep}+1}^{\rm t}(v)-Q_{L_{\rm keep}+1}^{\rm d}(v)]_+}.
	\label{eq:shared-block-residual}
\end{equation}
In this case, a token $w$ can be sampled as a correction only when $r_{L_{\rm keep}}Q_{L_{\rm keep}+1}^{\rm t}(w)>Q_{L_{\rm keep}+1}^{\rm d}(w)$. The larger this difference, the more likely $w$ is to be sampled as the correction token. The denominator makes these probabilities sum to one. This correction, together with the accepted draft tokens, recovers the watermarked target distribution.

If all $K$ draft tokens are retained, no correction is needed. Line~\ref{algline:spec-bonus} instead samples a bonus token from the already computed $\boldsymbol Q_{K+1}^{\rm t}$. Line~\ref{algline:spec-append} appends the retained draft tokens and the additional token to the previously generated tokens, and generation continues with the next round.

\paragraph{Detection.}
We require the draft and target models to use the same block count $B$ and column count $m$. With a shared key and the same keyed construction, the detector reconstructs the partition, cost table and selected column without knowing whether a token was an accepted draft token, a correction token or a bonus token. Detection therefore follows the same procedure as for direct watermarked target generation, described in Section~\ref{sec:methods-detection}. Since \eqref{eq:shared-conditional-sequence} preserves the output distribution for each pseudorandom realization, the same detector and threshold have the same detection power. Figure~\ref{fig:speculative-current} reports detection and diversity for speculative and direct autoregressive generation.

\subsection{Preservation of unbiasedness and sampling entropy}
\label{sec:shared-key-preservation}

\begin{assumption}[Randomness in speculative sampling]
	\label{ass:shared-key-verification}
	Let $\Xi_t^{\rm d}$ and $\Xi_t^{\rm t}$ denote the keyed pseudorandomness used by the draft and target models at position $t$, respectively. We assume that the pairs are independent across positions: $(\Xi_t^{\rm d},\Xi_t^{\rm t})\perp(\Xi_{1:t-1}^{\rm d},\Xi_{1:t-1}^{\rm t})$ for $t\geq2$.

	In each round, verification uses fresh independent uniforms $U_{1:K}\sim\operatorname{Unif}(0,1)^{\otimes K}$, with $U_{1:K}\perp(\Xi_{1:\infty}^{\rm d},\Xi_{1:\infty}^{\rm t},x_{1:K})$. Token sampling in lines~\ref{algline:spec-draft-sample}, \ref{algline:spec-correction} and~\ref{algline:spec-bonus} also uses fresh randomness independent of the keyed pseudorandomness and the verification uniforms above.
\end{assumption}

This assumption excludes reusing keyed randomness at repeated contexts.

\begin{proposition}[Preservation of the target distribution]
\label{prop:shared-key-preservation}
Under \Cref{ass:shared-key-verification}, for every $n\geq1$, repeated application of Algorithm~\ref{alg:shared-key-speculative} preserves the watermarked target sequence distribution:
\begin{equation}
	\label{eq:shared-conditional-sequence}
	\mathbb{P}_{\rm SD}(W_{1:n}=w_{1:n}\mid\Xi_{1:n}^{\rm d}=\xi_{1:n}^{\rm d},\Xi_{1:n}^{\rm t}=\xi_{1:n}^{\rm t})
	=\prod_{t=1}^n Q_t^{\rm t}(w_t\mid w_{<t},\xi_t^{\rm t}).
\end{equation}
Here SD denotes speculative sampling, and $w_{<t}$ denotes the tokens generated before $w_t$.
\end{proposition}

\begin{proof}[Proof of \Cref{prop:shared-key-preservation}]
See Appendix~\ref{app:proof-speculative-sampling}.
\end{proof}

\begin{corollary}[Sequence-level unbiasedness]
\label{cor:shared-key-unbiasedness}
Under \Cref{ass:shared-key-verification}, suppose the watermarked target distribution is unbiased at each position: $\E_{\Xi_t^{\rm t}}Q_t^{\rm t}(w\mid w_{<t},\Xi_t^{\rm t})=P_t^{\rm t}(w\mid w_{<t})$ for every $t$, $w_{<t}$ and $w$. Then repeated application of Algorithm~\ref{alg:shared-key-speculative} preserves the original target sequence distribution:
\[
\mathbb{P}_{\rm SD}(W_{1:n}=w_{1:n})
=\prod_{t=1}^nP_t^{\rm t}(w_t\mid w_{<t}).
\]
\end{corollary}

\begin{proof}[Proof of \Cref{cor:shared-key-unbiasedness}]
See Appendix~\ref{app:proof-speculative-sampling}.
\end{proof}

The OT problems for computing the watermarked distributions need not be solved exactly, provided the resulting couplings have the prescribed marginals and sampling and verification use the same token probabilities.
In fact, the draft model can use fewer solver iterations $N_{\rm it}$ to reduce the cost of computing its watermarked distribution, while the target model retains its chosen configuration.

\begin{corollary}[Preservation of sampling entropy]
\label{prop:shared-key-entropy}
Under \Cref{ass:shared-key-verification}, for any fixed pseudorandom values $(\xi_{1:t}^{\rm d}, \xi_{1:t}^{\rm t})$ and any preceding text $w_{<t}$ that can occur,
\begin{align*}
H_{\rm SD}(W_t\mid W_{<t}=w_{<t},\Xi_{1:t}^{\rm d}=\xi_{1:t}^{\rm d},\Xi_{1:t}^{\rm t}=\xi_{1:t}^{\rm t})=H\{\boldsymbol Q_t^{\rm t}(\cdot\mid w_{<t},\xi_t^{\rm t})\},
\end{align*}
where $H(\boldsymbol q)=-\sum_{w\in\Voca}q_w\log q_w$ is the entropy of a token distribution $\boldsymbol q$.

Averaging over the pseudorandomness also preserves the average retained entropy of direct watermarked target generation:
\[
\E_{(\Xi_{1:t}^{\rm d},\Xi_{1:t}^{\rm t})\mid W_{<t}=w_{<t}}
H_{\rm SD}(W_t\mid W_{<t}=w_{<t},
\Xi_{1:t}^{\rm d},\Xi_{1:t}^{\rm t})
=
\E_{\Xi_t^{\rm t}}
H\{\boldsymbol Q_t^{\rm t}(\cdot\mid w_{<t},\Xi_t^{\rm t})\}.
\]
\end{corollary}

\begin{proof}[Proof of \Cref{prop:shared-key-entropy}]
See Appendix~\ref{app:proof-speculative-sampling}.
\end{proof}

\begin{remark}[Trade-off with sampling efficiency]
The results above preserve the watermarked target distribution and its sampling entropy, but do not guarantee the same sampling efficiency as unwatermarked speculative sampling. SynthID-Text discusses this trade-off between detectability and sampling efficiency \citep[Supplementary Appendix~I]{dathathri2024scalable}.
\citet{hu2024inevitable} show that preserving the watermarked target distribution cannot, in general, also preserve the acceptance rate of unwatermarked speculative sampling.
\citet{he2026tradeoff} use pseudorandom acceptance to preserve the original acceptance rate while achieving maximal watermark strength.
This guarantee requires deterministic token selection given the pseudorandomness, so it does not directly extend to our setting with retained sampling randomness.
\end{remark}

%% file: tex/S6-experimental-details.tex
\section{Additional experimental details}
\label{app:experimental-details}

\subsection{Sampling and calibration}
\label{app:experiment-calibration}
\paragraph{Generation and response selection.}
The non-speculative experiment uses GPT-5.6 Sol \citep{openai2026gpt56}
with temperature $1.0$, top-$p = 1.0$ and top-$k = 100$. The dataset
comprises 1,000 distinct questions from the ELI5 validation split of
\texttt{facebook/kilt\_tasks} \citep{expeli5,expkilt}. For each
configuration, every question is generated 20 times, each with a
different seed. Each attempt records up to 400 generated tokens.
Analysis uses the first 300 native model tokens of each eligible
response, and shorter responses are excluded without replacement. Each
watermark computes its pseudorandomness from a fixed key and a context
of the three preceding native model tokens.

We evaluate three
\methodname{} configurations, $(B, m, N_{\rm it}) = (32, 64, 5)$,
$(32, 64, 20)$ and $(|\Voca|, 64, 20)$, where the last is the
full-vocabulary configuration with one token per block. SynthID-Text
and TextSeal serve as baselines, and unwatermarked generation serves as
the diversity reference. To trace the detectability--diversity trade-off curve,
each \methodname{} configuration is run at 39 values of $\beta$:
$0.10$, $0.20$, every value from $0.30$ to $0.65$ in steps of $0.01$,
and $0.625$. TextSeal uses $p_{\rm mix} \in \{0, 0.05, \dots, 0.50\}$,
and SynthID-Text uses
$L_{\mathrm{layer}} \in \{2, 4, 6, 10, 15, 20, 25, 30\}$.

\paragraph{Detector calibration.}
Section~\ref{sec:methods-detection} describes calibration with
$M=10{,}000$ random keys and one score per (context, block) pair.
In Figures~\ref{fig:ordinary-tradeoff-current}, \ref{fig:speculative-current},
\ref{fig:parameter-ablation}--\ref{fig:robustness-gpt54} and
\ref{fig:parameter-ablation-n20}, we score only the first eligible
occurrence of each three-token context in a text. Let $n$ be the
number of positions retained. The nominal FPR is 1\% except in
Figure~\ref{fig:low-fpr-calibration}, where it varies.
We set detector-specific thresholds using unwatermarked responses
to the evaluation questions in Figure~\ref{fig:ordinary-tradeoff-current}a,
to a disjoint set of questions in Figure~\ref{fig:ordinary-tradeoff-current}b
and to a subset of the evaluation questions in Figure~\ref{fig:detection-score-current}.
For Figures~\ref{fig:speculative-current} and~\ref{fig:multilingual-current},
we calibrate the mean score using 100,000 draws from the conditional
null distribution given $n$.
For Figures~\ref{fig:parameter-ablation}a and~\ref{fig:parameter-ablation-n20}a,
we use the 99th percentile of the simulated null distribution of the
mean score for each $n$.
In Figure~\ref{fig:low-fpr-calibration}a--c, the upper-tail thresholds
come from the $\mathrm{Gamma}(n,1)$ distribution, a moment-matched
Gamma approximation and the finite-sample one-sided KS distribution,
respectively. In Figure~\ref{fig:robustness-gpt54}, we use the upper
tails of $\mathrm{Gamma}(n,1)$ for \methodname{},
$\mathrm{Gamma}(2n,1/2)$ (shape, scale) for TextSeal and
$\mathrm{Binomial}(nL_{\rm layer},1/2)$ for SynthID-Text.
Figure~\ref{fig:qwen-tradeoff}e also uses a Gamma reference distribution.

\subsection{Diversity and detector implementation}
\label{app:experiment-diversity}

\paragraph{Self-BLEU-4.}
Across experiments, Self-BLEU-4 is computed with
SacreBLEU \citep{post2018clarity} using 13a tokenization, case-sensitive scoring,
exponential smoothing and effective order, and is reported on a
$0$--$1$ scale. Each response uses the other eligible responses to
the same question as references. Scores are averaged within questions,
then equally across questions with at least two eligible responses.

\paragraph{Empirical entropy retention.}
Empirical entropy retention is measured along the generated prefixes.
Let $\boldsymbol P_{i,t}$ and $\boldsymbol Q_{i,t}$ denote the original
NTP distribution and the watermarked conditional token distribution at
position $t = 1, \dots, n$ of eligible response $i$, with $n = 300$.
Both distributions condition on the same generated prefix $w_{1:(t-1)}$. The
watermark key configuration is held fixed, so $H(\boldsymbol Q_{i,t})$
is the conditional sampling entropy at that prefix. We define
\[
  \widehat R_n
  = \frac{\sum_i \sum_{t=1}^{n} H(\boldsymbol Q_{i,t})}
         {\sum_i \sum_{t=1}^{n} H(\boldsymbol P_{i,t})},
\]
the ratio of total conditional sampling entropy to total original NTP
entropy across the evaluated responses. We obtain both distributions by
replaying each recorded response through the model. At each position, they
are computed before the recorded token is forced.

For \methodname{}, $\boldsymbol Q_{i,t}$ is the conditional token
distribution $\boldsymbol Q(\cdot\mid j)$ of \eqref{eq:overview-lift},
evaluated at the partition, cost table and selected column $J = j$ of
position $t$ in response $i$. Its entropy decomposes into the entropy
of sampling a block and the entropy of sampling a token within that
block. Let $\boldsymbol r(\cdot\mid j)$ denote the conditional block
distribution, with $r(b\mid j) = m\pi^\star(b, j)$. Then
\[
 H\{\boldsymbol Q(\cdot\mid j)\}
 = H\{\boldsymbol r(\cdot\mid j)\}
 + \sum_{b:\,P_b^{\rm blk}>0} r(b\mid j)\,
 H\!\left\{\left(\frac{P_w}{P_b^{\rm blk}}\right)_{w:\,g(w)=b}\right\}.
\]
The first term is the entropy of the conditional block distribution.
The second is the entropy of the renormalized NTP distribution within
each block, averaged under $r(b\mid j)$.

\begin{remark}[Large-sample interpretation]
\label{rem:large-sample-interpretation}
This remark relates empirical entropy retention to the average retained
entropy in our formulation. Fix a prompt and consider a single
generated sequence, before response-length filtering, under the
idealized model of \Cref{hyp:conditional-detection-pairs}. We drop the
response index $i$, so that $\boldsymbol Q_t(\cdot\mid J_t)$ plays the
role of $\boldsymbol Q_{i,t}$. At position $t$, let
$\boldsymbol\pi_t^\star \in
\Pi(\boldsymbol P_t^{\rm blk}, \boldsymbol u_m)$ be the coupling
returned by the solver, and let $\boldsymbol Q_t(\cdot\mid j)$ be the
induced token distribution in \eqref{eq:overview-lift}. Let
$\mathcal G_t = \sigma(W_{1:t-1}, \Xi_{1:t-1}, \boldsymbol P_t, g_t,
\boldsymbol C_t, \boldsymbol\pi_t^\star)$ be the $\sigma$-field
generated by the history and the current block construction. We assume
that $J_t$ is uniform on $[m]$ given $\mathcal G_t$, and that
$\liminf_{n\to\infty} n^{-1}\sum_{t=1}^{n} H(\boldsymbol P_t) > 0$
almost surely. Then
\[
 \widehat R_n
 - \left(1 - \frac{\sum_{t=1}^{n}
   \KL{\boldsymbol\pi_t^\star}{\boldsymbol P_t^{\rm blk}\otimes\boldsymbol u_m}}
   {\sum_{t=1}^{n} H(\boldsymbol P_t)}\right)
 \xrightarrow{\mathrm{a.s.}} 0,
 \qquad
 \widehat R_n
 = \frac{\sum_{t=1}^{n} H\{\boldsymbol Q_t(\cdot\mid J_t)\}}
        {\sum_{t=1}^{n} H(\boldsymbol P_t)}.
\]
In words, along a long sequence, the retention actually realized by
the random columns matches the retention implied by the KL divergences
of the computed couplings. The proof can be found in Appendix \ref{app:proof-block-solver}.
\end{remark}

\paragraph{Alternative detection rules.}
The detection-rule comparison in Section~\ref{sec:detector-ablation}
reuses the non-speculative ELI5 responses for
$(B, m, N_{\rm it}) = (32, 64, 5)$, $(32, 64, 20)$ and
$(|\Voca|, 64, 20)$. Within each configuration, all detectors score the
same responses. We keep responses with at least 300 native model tokens
and evaluate their prefixes of 25, 50, 100, 200 and 300 tokens.
Figure~\ref{fig:detection-score-current} shows the 300-token results.
The unweighted statistic is $\sum_t Y_t$, where $Y_t=-\log(1-U_t)$ with $U_t=F_G(Z_t)$,
following \citet{scott2023watermarking}. The proxy-entropy-weighted statistic
is $\sum_t \omega_t Y_t$, with weights from
\citet[Equation~(4)]{sander2026textseal}:
\[
  \omega_t = 0.1 + 0.9\,\frac{H_t - H_{\min}}{H_{\max} - H_{\min}},
  \qquad H_t = H(\widehat{\boldsymbol P}_t).
\]
Here, $\widehat{\boldsymbol P}_t$ is the proxy next-token distribution
given the preceding text, computed by gpt-oss-20b or gpt-oss-120b
\citep{openai2025gptoss}. The quantities $H_{\min}$ and $H_{\max}$ are
the minimum and maximum proxy entropies over the scored token positions
of each evaluated sequence.
For uncertainty quantification, we draw 2,000
bootstrap resamples at the question level. Each resample draws
questions with replacement and includes all retained responses to each
selected question. We recompute detection power on each resample with
the same calibrated critical values, and use the resulting estimates to
construct 90\% pointwise confidence intervals.

\paragraph{KS tests.}
The KS tests compare the empirical distribution of retained pivotal
values $U_t=F_G(Z_t)$ with the $\mathrm{Uniform}(0,1)$ reference,
where $Z_t$ is the keyed Gumbel value associated with the observed
block at scored position $t$ and $F_G$ is the standard Gumbel CDF.
Repeated (context window, block) pairs are excluded as in
Appendix~\ref{sec:detection-thresholds}.
The tests in Figures~\ref{fig:detection-score-current}
and~\ref{fig:low-fpr-calibration} are two-sided and one-sided,
respectively.

\subsection{Speculative sampling evaluation}
\label{app:experiment-reporting}

For the AR and SD comparisons in
Figure~\ref{fig:speculative-current}, we use temperature $1.0$,
top-$p = 1.0$, top-$k = 4096$ and a maximum generation length of
2,048 tokens, with natural stopping
allowed. Our watermark uses $m = 64$, $N_{\rm it} = 5$ and
$\beta = 0.36$ throughout, with a three-token context and the same key
for all configurations. In each SD configuration, the draft and target models share
the same watermark configuration and key.
Responses are evaluated in full, without fixed-length truncation.
Within each configuration, diversity is measured by the Self-BLEU-4 between
the two responses to each question, computed in both directions and
averaged. To quantify uncertainty, we construct 90\% confidence
intervals from 20,000 prompt-paired bootstrap resamples, in which the
AR and SD responses to the same question are resampled together. The
calibrated critical values are held fixed across bootstrap resamples.

\subsection{Additional trade-offs on Qwen3-8B}
\label{app:qwen-tradeoffs}
\begin{figure}[!htbp]
\centering
\includegraphics[width=\linewidth]{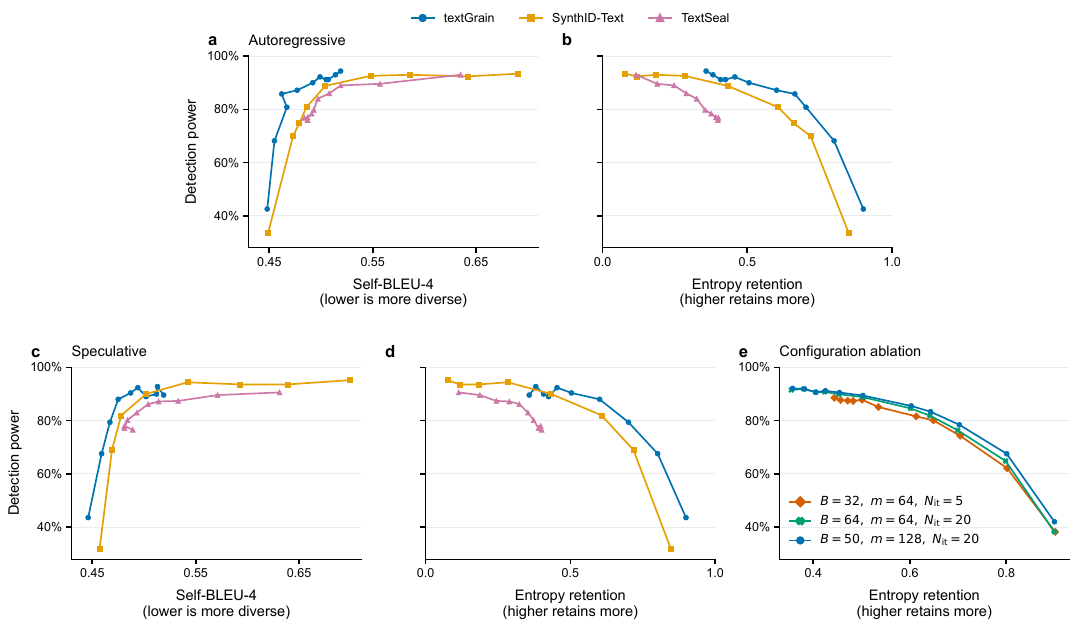}
\caption{\textbf{Detectability--diversity trade-offs on Qwen3-8B.}
\textbf{a,b},~Standard autoregressive sampling.
\textbf{c,d},~Speculative sampling with Qwen3-0.6B as the draft model.
Panels a--d use 100 questions with five responses each.
\textbf{e},~Three \methodname{} configurations under speculative
sampling, using 500 questions with five responses each.}
\label{fig:qwen-tradeoff}
\end{figure}

To complement Figure~\ref{fig:ordinary-tradeoff-current}, we evaluate
Qwen3-8B \citep{expqwen3models} with autoregressive sampling and
speculative sampling using a Qwen3-0.6B draft. Both use ELI5 training
questions, up to 400 response tokens, temperature $0.8$, top-$p=0.9$
and a three-token context. Speculative sampling uses four-token
proposals with block verification and a shared watermark configuration
and key. In Figure~\ref{fig:qwen-tradeoff}a--d, \methodname{} uses
$(B,m,N_{\rm it})=(50,128,20)$. Both settings show trade-offs similar
to GPT-5.6 Sol. The similar \methodname{} curves across sampling modes
are consistent with trade-off preservation under
\Cref{prop:shared-key-preservation,prop:shared-key-entropy}.
Under autoregressive sampling, SynthID-Text ($L_{\mathrm{layer}}=6$)
and TextSeal ($p_{\rm mix}=0.4$) have similar Self-BLEU-4
($0.486$ versus $0.487$) but different entropy retention
($60.66\%$ versus $39.16\%$, Figure~\ref{fig:qwen-tradeoff}a,b).
Figure~\ref{fig:qwen-tradeoff}e further compares three
\methodname{} configurations under speculative sampling. We choose $B$, $m$ and $N_{\rm it}$ for each model and target $\beta$
based on measured entropy retention and detection power.

\subsection{Task and multilingual evaluations}
\label{app:experiment-benchmarks}

\paragraph{Tasks and reasoning.}
For the benchmark comparison in
Figure~\ref{fig:benchmark-reasoning-current},
Table~\ref{tab:dataset-menu} lists the number of tasks
and runs per task. Each run corresponds to one response generation
or task execution. Scores follow each benchmark's native metric,
and we report the 90\% confidence intervals supplied with the
evaluation results where available.

\begin{table}[!htbp]
\centering\small
\begin{tabular}{lrr}
\toprule
Benchmark & Tasks & Runs per task\\
\midrule
GPQA Diamond & 198 & 4\\
HealthBench Professional & 525 & 8\\
BrowseComp OSS & 1,266 & 1\\
MMMU-Pro & 1,730 & 1\\
DeepSWE v1.1 & 113 & 8\\
OSWorld v2 offline & 82 & 4\\
MRCR v2: 256K--512K & 100 & 1\\
MRCR v2: 512K--1M & 100 & 1\\
\bottomrule
\end{tabular}
\caption{Task counts and runs per task for the benchmark evaluations.}
\label{tab:dataset-menu}
\end{table}

\paragraph{Languages.}
In the multilingual evaluation in
Figure~\ref{fig:multilingual-current}, GPT-5.6 Sol generates one complete response per
prompt with speculative sampling, at temperature $1.0$, top-$p = 1.0$
and top-$k = 100$, without fixed-length truncation. English responses
average 239.4 native model tokens. The draft and target models use the same watermark configuration $(B, m, N_{\rm it}, \beta) = (32, 64, 5, 0.36)$.
We increase $\beta$ for 11 languages with initial power below 60\%.
Figure~\ref{fig:multilingual-current} annotates their final values.
The other 13 official EU languages retain $\beta=0.36$.
For each language, we report the final detection power with a 95\%
Wilson confidence interval \citep{wilson1927probable}. Let $k$ be the
number of detected responses among the $n = 500$ evaluated responses,
so that the estimated
detection power is $\hat p = k/n$. The two-sided Wilson interval is
\[
\frac{\hat p + \frac{z^2}{2n}
  \pm z\sqrt{\frac{\hat p(1-\hat p)}{n} + \frac{z^2}{4n^2}}}
     {1 + \frac{z^2}{n}},
\]
where $z = 1.96$ is the 97.5th percentile of the standard normal
distribution. These intervals quantify finite-sample uncertainty in
detection power for the selected $\beta$ and calibrated detection rule.
Because $\beta$ is selected on the same responses, these intervals do
not account for parameter selection.

\subsection{Parameter ablation and low-FPR validation}
\label{app:experiment-ablation}

\begin{figure}[!htbp]
\centering
\includegraphics[width=\linewidth]{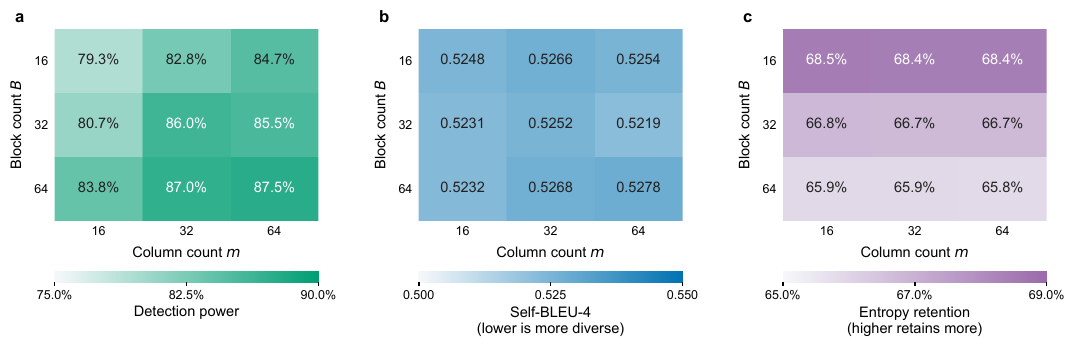}
\caption{\textbf{Parameter ablation with twenty solver iterations.}
GPT-5.4 results at a block-normalized information target of $0.36$
and $N_{\rm it} = 20$, using 1,000
ELI5 questions and ten attempts per question.
\textbf{a},~Detection power at nominal 1\% FPR.
\textbf{b},~Self-BLEU-4.
\textbf{c},~Entropy retention.
Scoring and color scales match Figure~\ref{fig:parameter-ablation}.}
\label{fig:parameter-ablation-n20}
\end{figure}

\paragraph{Parameter grid.}
The GPT-5.4 evaluation in Figures~\ref{fig:parameter-ablation}
and~\ref{fig:parameter-ablation-n20} uses 1,000 ELI5 questions and crosses
$B,m\in\{16,32,64\}$ with $N_{\rm it}\in\{5,20\}$.
The reported block-normalized information target (mutual information
divided by block entropy) is $0.36$, equivalent to
$\beta=0.36\,H(\boldsymbol P^{\rm blk})/H(\boldsymbol P)$ in
Eq.~\eqref{eq:overview-block-budget}. The corresponding token-level budget varies with block entropy, so
comparisons across $B$ should be interpreted jointly with the measured
entropy retention.
Each setting uses ten generation attempts per question, temperature
$1.0$, top-$p=1.0$, top-$k=100$ and a three-token watermark context.
We evaluate the first 300 native model tokens of responses containing at least
300 tokens. Detection power uses nominal 1\% FPR and the calibration in
Appendix~\ref{app:experiment-calibration}. Self-BLEU-4 follows
Appendix~\ref{app:experiment-diversity}. Entropy retention is measured
by replaying the original responses and dividing summed column-averaged
conditional token entropy by summed original NTP entropy.
Remark~\ref{rem:large-sample-interpretation} relates this column average
to the sampled-column estimator in Appendix~\ref{app:experiment-diversity}.
Entropy measurements are complete for 169,135 of 169,140 eligible responses.
The five missing measurements remain in the detection and diversity
analyses. The heatmaps report point estimates.

\paragraph{Low-FPR evaluation.}
The evaluation in Section~\ref{sec:null-length-key} uses the November
2023 snapshot of English Wikipedia. After initial-context and
repeated-context positions are excluded, each 256-token prefix
contributes between 44 and 253 scored positions. For the
proxy-entropy-weighted statistic, entropies are computed with a fixed
gpt-oss-20b model \citep{openai2025gptoss} over its full output
vocabulary. Within each article, these entropies are min--max scaled
to $[0.1, 1]$ over the scored positions to give the detection weights.
Detection uses approximate thresholds that were determined without
access to the validation articles. Each article is treated as one
binary observation, recording whether the detector rejects the null
hypothesis. For a given detector and nominal level, let $k$ be the
number of rejections among the $N = 10^6$ articles, so that the
empirical FPR is $\widehat\alpha = k/N$. We report the exact
(Clopper--Pearson) 95\% confidence interval $[L, U]$, where
\[
 L = \mathrm{Beta}^{-1}\!\left(0.025;\, k,\, N - k + 1\right),
 \qquad
 U = \mathrm{Beta}^{-1}\!\left(0.975;\, k + 1,\, N - k\right),
\]
with $L = 0$ when $k = 0$. Here $\mathrm{Beta}^{-1}(q; a, b)$ denotes
the $q$-quantile of the beta distribution with parameters $a$ and $b$.
This interval inverts two one-sided binomial tests, so its coverage is
at least 95\% for every true FPR. At a nominal FPR of $10^{-5}$, exact
calibration would yield only ten false positives on average among the
one million articles, so the relative uncertainty remains substantial.

\subsection{Robustness to text editing}
\label{app:experiment-robustness}

Generation, response selection, detection calibration and entropy
retention follow Appendices~\ref{app:experiment-calibration}
and~\ref{app:experiment-diversity}, except that generation stops
naturally or at 401 tokens. Configurations follow Section~\ref{sec:robustness-evaluation},
with $\beta=0.68$ for matched entropy retention. Each
edit is applied to the same original 300-token prefix. Deletion removes
a fraction 0.1 or 0.2 of the words at random positions, with the count
rounded to the nearest integer and half-integers rounded up. The
shortened text is not padded. Synonym substitution selects each word
independently with probability 0.1 or 0.2 and replaces it with a
WordNet candidate \citep{miller1995wordnet} matched by part of speech
and inflection. Words without an eligible candidate remain unchanged,
so these probabilities change only about 3\% and 6\% of all words.
Edited text is re-encoded with the same tokenizer and scored in full.
Intervals in Figure~\ref{fig:robustness-gpt54} are pointwise 95\%
percentile intervals from 2,000 question-cluster bootstrap resamples,
with resampling weights shared across configurations and editing
conditions. They describe individual power estimates and are not tests
of differences between methods.

\paragraph{Qwen3.5-27B evaluation.}
We also evaluate the open-weight Qwen3.5-27B \citep{qwen35} on 1,000
ELI5 validation questions, with four attempts per question and
configuration. Generation settings match the GPT-5.4 evaluation. \methodname{} uses $(B, m, N_{\rm it}) = (32, 64, 20)$,
with $\beta$ selected on separate development questions. Against
TextSeal, it uses $\beta = 0.69$. Against SynthID-Text, it uses
$\beta = 0.292$ with $L_{\mathrm{layer}} = 5$ and $\beta = 0.336$ with
$L_{\mathrm{layer}} = 6$, giving two comparisons at higher entropy
retention. Unlike the GPT-5.4 evaluation, substitution strength here is
relative to words eligible for replacement. For $\beta = 0.69$, 20\%
deletion removes 19.97\% of all words, whereas 20\% substitution
changes 9.22\% of all words, or 19.91\% of eligible words. We therefore
compare methods only within each model and protocol. All paired
intervals use 2,000 paired question-cluster bootstrap resamples without
multiplicity adjustment.

Our \methodname{} has higher detection power than the matched baseline in
all three comparisons and under every condition
(Table~\ref{tab:robustness-qwen}), and all fifteen paired 95\%
intervals for the power difference lie above zero.

\newcommand{\robustdiff}[3]{\mbox{$#1$\,{\footnotesize\color{black!60}$[#2, #3]$}}}
\begingroup
\setlength{\intextsep}{6pt}
\begin{table}[!htbp]
\centering
\caption{\textbf{Qwen3.5-27B robustness across entropy-retention levels.}
Power and entropy retention are percentages. Differences
(\methodname{} minus baseline) and pointwise 95\% intervals (gray brackets)
are in percentage points, calculated before rounding.}
\label{tab:robustness-qwen}
\small
\renewcommand{\arraystretch}{1.0}
\begin{tabular*}{\linewidth}{@{\extracolsep{\fill}}lrrr@{}}
\toprule
Condition & \methodname{} & Baseline & Difference \\
\midrule
\multicolumn{4}{@{}l@{}}{\textbf{TextSeal, retention near 34\% ($\beta=0.69$, $p_{\rm mix}=0.5$)}} \\
Entropy retention (\%) & $34.17$ & $33.47$ & --- \\
Original & $99.00$ & $96.72$ & \robustdiff{2.28}{1.60}{3.00} \\
Deletion 10\% & $93.14$ & $84.56$ & \robustdiff{8.59}{7.22}{9.92} \\
Deletion 20\% & $70.95$ & $58.36$ & \robustdiff{12.59}{10.50}{14.58} \\
Substitution 10\% & $97.40$ & $92.99$ & \robustdiff{4.41}{3.41}{5.36} \\
Substitution 20\% & $93.57$ & $84.73$ & \robustdiff{8.84}{7.43}{10.17} \\
\midrule
\multicolumn{4}{@{}l@{}}{\textbf{SynthID-Text, retention near 72\% ($\beta=0.292$, $L_{\mathrm{layer}}=5$)}} \\
Entropy retention (\%) & $71.49$ & $72.13$ & --- \\
Original & $94.77$ & $92.02$ & \robustdiff{2.76}{1.63}{3.81} \\
Deletion 10\% & $77.03$ & $70.79$ & \robustdiff{6.24}{4.37}{8.06} \\
Deletion 20\% & $48.24$ & $40.55$ & \robustdiff{7.69}{5.54}{9.87} \\
Substitution 10\% & $87.82$ & $82.93$ & \robustdiff{4.89}{3.29}{6.43} \\
Substitution 20\% & $77.48$ & $69.16$ & \robustdiff{8.32}{6.39}{10.23} \\
\midrule
\multicolumn{4}{@{}l@{}}{\textbf{SynthID-Text, retention near 67\% ($\beta=0.336$, $L_{\mathrm{layer}}=6$)}} \\
Entropy retention (\%) & $67.41$ & $67.58$ & --- \\
Original & $95.94$ & $94.77$ & \robustdiff{1.18}{0.17}{2.18} \\
Deletion 10\% & $80.60$ & $76.52$ & \robustdiff{4.08}{2.38}{5.75} \\
Deletion 20\% & $52.94$ & $47.28$ & \robustdiff{5.66}{3.51}{7.89} \\
Substitution 10\% & $89.79$ & $86.78$ & \robustdiff{3.00}{1.50}{4.31} \\
Substitution 20\% & $80.20$ & $75.64$ & \robustdiff{4.56}{2.76}{6.36} \\
\bottomrule
\end{tabular*}
\end{table}
\endgroup

\FloatBarrier

\subsection{Generation quality and task performance across models}
\label{app:additional-evaluations}
This section reports the additional evaluations summarized in
Section~\ref{sec:additional-model-evaluations}, grouped by capability.
They supplement the GPT-6 Astra comparison in
Figure~\ref{fig:benchmark-reasoning-current}. Each comparison uses the
task's native metric and is made within a single model and reasoning
setting. Model labels give the reasoning effort where specified, and
``Reasoning off'' indicates that reasoning was disabled.  All figures in this section use the same conventions. Gray circles and
blue squares denote unwatermarked and \methodname{} scores, respectively. Horizontal
bars reproduce the intervals supplied with the evaluation results. Scores
are computed from the available scored responses, whose counts can
differ between conditions.

\par\addvspace{\medskipamount}
\noindent\begin{minipage}{\linewidth}
\paragraph{Naturalness and tool use.}
\methodname{} has little effect on naturalness and no consistent effect
on tool use (Figure~\ref{fig:additional-tools-naturalness}).
Naturalness scores rate how natural the generated text reads on the
reported scale and differ by less than 0.021 in every setting.
Toolathlon \citep{li2026toolathlon} differences vary in direction across models and reasoning
settings.

\par\medskip
\centering
\includegraphics[width=.88\linewidth]{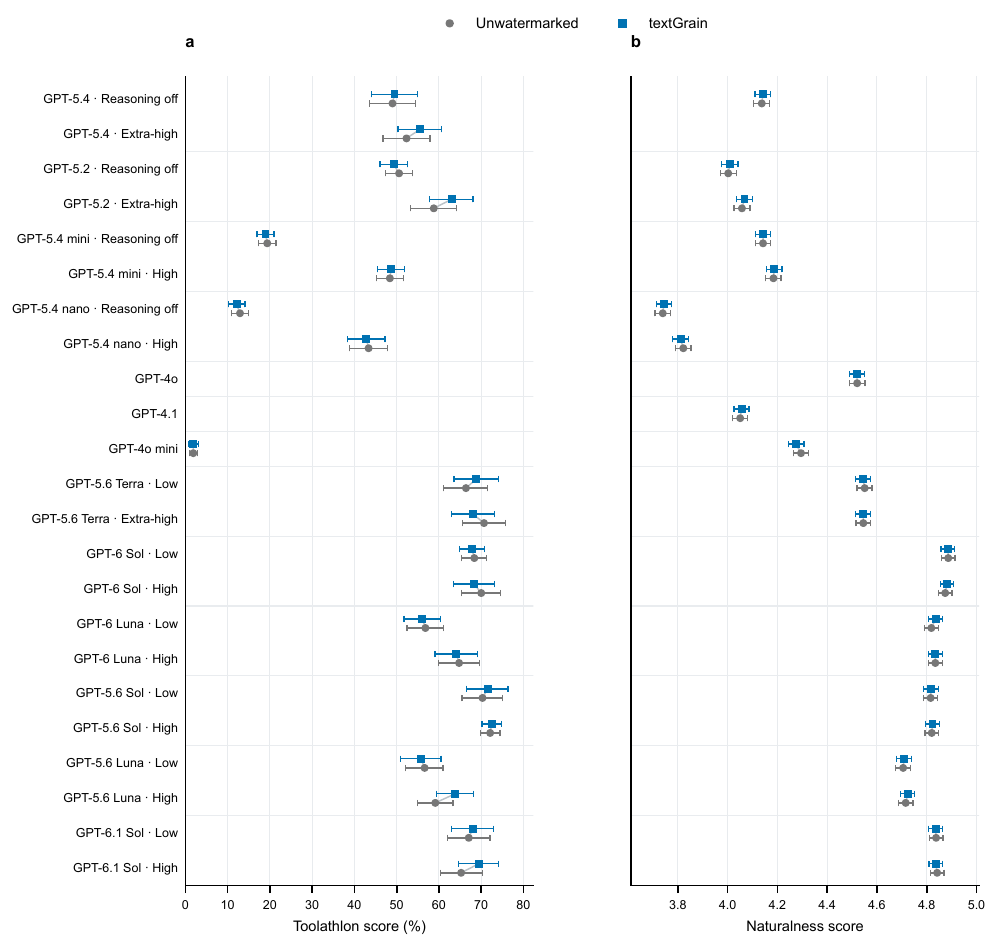}
\captionof{figure}{\textbf{Naturalness and tool use across models.}
\textbf{a},~Toolathlon mean task score (\%).
\textbf{b},~Text naturalness on the reported rating scale.
Both panels use the same model and reasoning-effort rows.}
\label{fig:additional-tools-naturalness}
\end{minipage}
\par\addvspace{\medskipamount}
\noindent\begin{minipage}{\linewidth}
\paragraph{Software engineering and coding.}
\methodname{} also leaves software-engineering and coding performance
largely unchanged (Figure~\ref{fig:additional-software-coding}). On
multilingual software engineering, differences have mixed signs and
stay below 0.03 on the 0--1 reward scale. For earlier models, we
additionally report coding problems and the retail and airline tasks
of $\tau$-bench \citep{yao2024taubench}. These are different tasks from the repository-level
benchmark, so we report each separately rather than combining them
into a single score.

\par\medskip
\centering
\includegraphics[width=\linewidth]{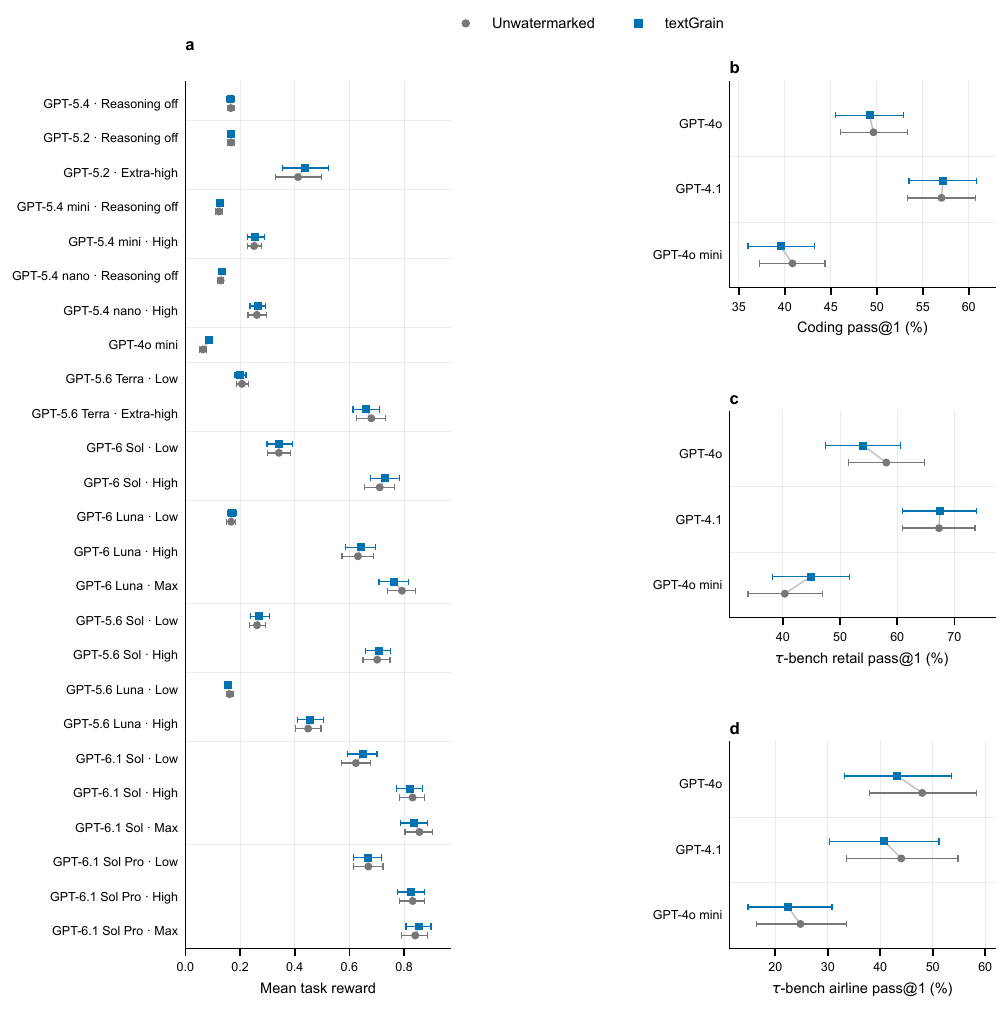}
\captionof{figure}{\textbf{Software engineering, coding and customer-service tasks.}
\textbf{a},~Multilingual software-engineering mean task reward,
allowing partial credit.
\textbf{b},~Coding-problem pass@1.
\textbf{c,d},~Pass@1 on the retail and airline tasks of $\tau$-bench \citep{yao2024taubench}.
Task sets and score scales differ between panels.}
\label{fig:additional-software-coding}
\end{minipage}
\par\addvspace{\medskipamount}
\noindent\begin{minipage}{\linewidth}
\paragraph{Multimodal reasoning.}
On both MMMU-Pro variants, \methodname{} and unwatermarked scores differ
by less than 1.6 percentage points, in both directions
(Figure~\ref{fig:additional-multimodal}).

\par\medskip
\centering
\includegraphics[width=0.9\linewidth]{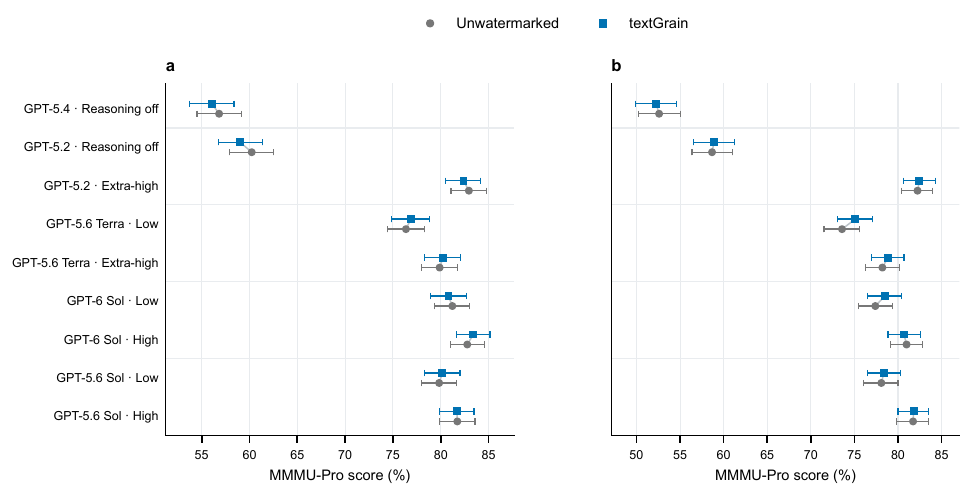}
\captionof{figure}{\textbf{Multimodal reasoning.}
MMMU-Pro scores for the \textbf{a},~Standard and \textbf{b},~Vision
task variants. Standard and Vision denote task variants, not
reasoning-effort levels.}
\label{fig:additional-multimodal}
\end{minipage}
\par\addvspace{\medskipamount}
\noindent\begin{minipage}{\linewidth}
\paragraph{Science, clinical tasks and browsing.}
These benchmarks also appear in Figure~\ref{fig:benchmark-reasoning-current}
for GPT-6 Astra. Here we extend them to further models and reasoning
settings (Figure~\ref{fig:additional-knowledge}). Differences on GPQA
Diamond stay below one percentage point, and differences on
HealthBench Professional stay below 0.01 on its native scale.
On BrowseComp, \methodname{}-minus-unwatermarked differences range
from $-2.45$ to $+2.10$ percentage points.

\par\medskip
\centering
\includegraphics[width=0.9\linewidth]{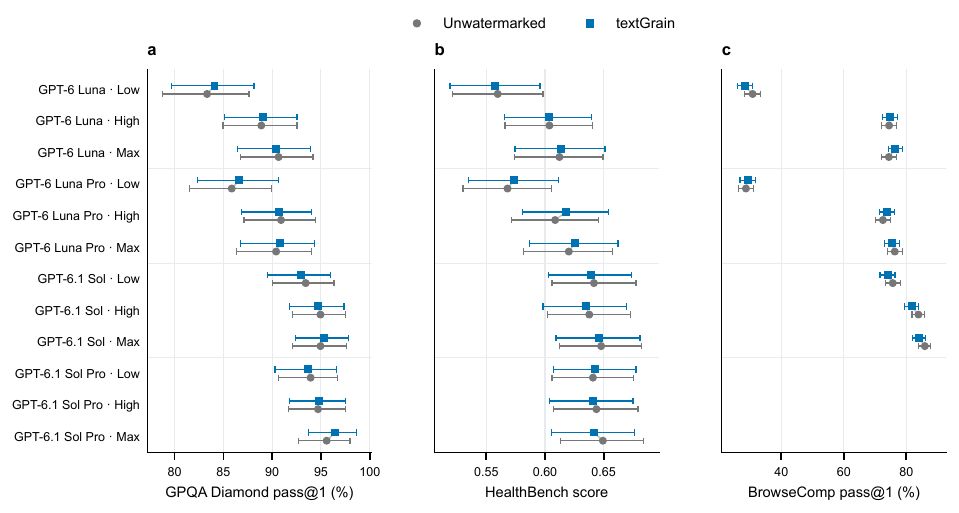}
\captionof{figure}{\textbf{Science, clinical and browsing evaluations.}
\textbf{a},~GPQA Diamond pass@1.
\textbf{b},~HealthBench Professional native rubric score.
\textbf{c},~BrowseComp pass@1.
``Pro'' denotes the enhanced model mode.}
\label{fig:additional-knowledge}
\end{minipage}
\par\addvspace{\medskipamount}
\noindent\begin{minipage}{\linewidth}
\paragraph{Computer use and long-context retrieval.}
On OSWorld and both MRCR context ranges, \methodname{} and unwatermarked
scores remain close, and differences vary across models and settings
(Figure~\ref{fig:additional-computer-context}). The largest
difference is a 12-percentage-point increase for GPT-6 Luna Pro at max
effort in the 256K--512K range, where the reported intervals are wide.
The differences show no systematic direction.

\par\medskip
\centering
\includegraphics[width=\linewidth]{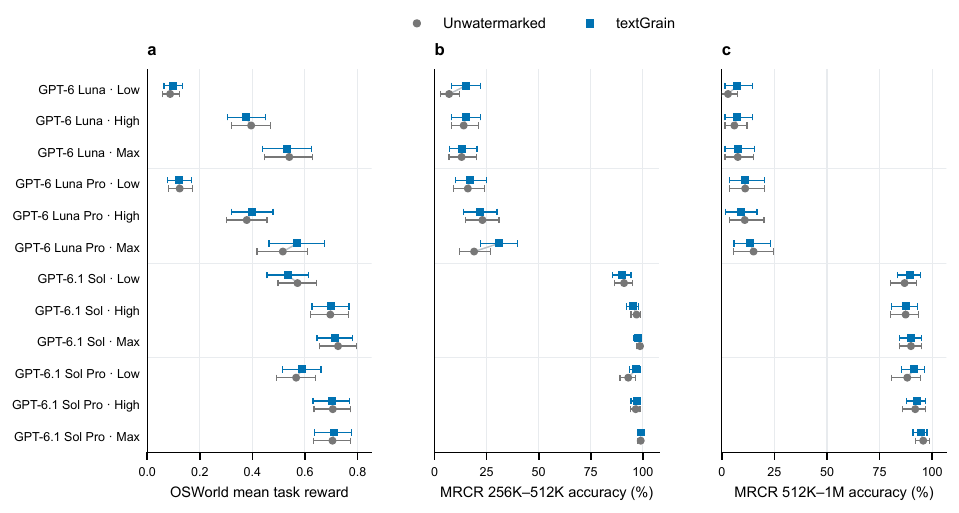}
\captionof{figure}{\textbf{Computer use and long-context retrieval.}
\textbf{a},~OSWorld mean task reward, allowing partial credit.
\textbf{b,c},~MRCR v2 accuracy for the 256K--512K and 512K--1M context
ranges. An MRCR response counts as correct when its match ratio
reaches 0.99.}
\label{fig:additional-computer-context}
\end{minipage}
\par\addvspace{\medskipamount}

%% file: tex/S7-proofs.tex
\section{Proofs}\label{app:proofs}

\subsection{Regularized OT representation}\label{app:proof-transport-representation}

\begin{proof}[Proof of \cref{prop:f-decoder}]
The Lagrangian for \eqref{eq:f-transport} is
\begin{align*}
 \mathcal L(\pi,\bu,v,\eta)
 ={}& \E_\pi[c(W,\Xi)]+\lambda D_f(\pi\Vert\bP\otimes\mu) \\
 &+\sum_{w\in\Voca}u_w\left\{P_w-\int\pi(w\mid\xi)\,\mu(\rd\xi)\right\}
 +\int v(\xi)\left\{1-\sum_{w\in\Voca}\pi(w\mid\xi)\right\}\mu(\rd\xi) \\
 &-\int\sum_{w\in\Voca}\eta_w(\xi)\pi(w\mid\xi)\,\mu(\rd\xi),
 \qquad \eta_w(\xi)\geq0.
\end{align*}
The argument below establishes the required multipliers under the stated assumptions, using convex duality.

Write $\mathcal J(\boldsymbol q)$ for the objective in \eqref{eq:f-transport}, expressed through the conditional probability vector $\boldsymbol q(\xi)$. To obtain the token-marginal multiplier, hold the reference $\bP\otimes\mu$ fixed and define $V(\boldsymbol a)=\inf_{\int\boldsymbol q\,\rd\mu=\boldsymbol a}\mathcal J(\boldsymbol q)$ over measurable probability vectors $\boldsymbol q(\xi)$. The constant choice $\boldsymbol q=\boldsymbol a$ is feasible. Moreover, $0\leq q_w/P_w\leq1/P_w$, on which $f$ is bounded, and the cost has an integrable envelope. Hence $V$ is finite and convex on the probability simplex. Since $\bP$ lies in the relative interior of the simplex, $V$ has a supporting vector $\bu$ there:
\[
 V(\boldsymbol a)\geq V(\bP)+\bu^\top(\boldsymbol a-\bP).
\]
Thus the given optimum also minimizes $\mathcal J(\boldsymbol q)-\bu^\top\int\boldsymbol q\,\rd\mu$ without the token-marginal constraint.

This minimization separates over $\xi$. Its pointwise objective is continuous and convex on the simplex and has measurable minimizers. The given optimum must minimize it almost everywhere, since replacement on a set of positive measure would otherwise lower the integral. If $f'(0+)=-\infty$, transferring a small mass from a positive coordinate to a zero coordinate decreases the objective, so every coordinate is positive. Otherwise, $f'(0+)$ is finite and the simplex admits a strictly positive feasible point. In either case, the pointwise optimality conditions give
\[
 c(w,\xi)+\lambda f'\!\left(\frac{q_w(\xi)}{P_w}\right)
 -u_w-v(\xi)-\eta_w(\xi)=0,
 \qquad \eta_w(\xi)q_w(\xi)=0,
\]
which is \eqref{eq:kkt-general}. Measurability follows by choosing the first positive coordinate to define $v(\xi)$ and then determining each $\eta_w(\xi)$ from this equation.

Conversely, these conditions make $\boldsymbol q(\xi)$ minimize the pointwise convex objective on the simplex. Integrating the resulting inequality and using the common token marginal cancels the terms involving $\bu$, proving global optimality.
\end{proof}

\begin{proof}[Proof of \cref{cor:kl-pearson-decoder}]
For KL, $f'(r)=\log r$ and positivity gives $\eta_w(\xi)=0$, so exponentiating \eqref{eq:kkt-general} and normalizing over $w$ gives \eqref{eq:kl-pearson-laws}. Eliminating $v(\xi)$ from the dual gives \eqref{eq:semi-dual-criterion}. Its derivative is $\partial H_\lambda/\partial u_w=P_w-\E_\Xi\pi_\lambda(w\mid\Xi)$, so maximizing this concave function enforces the token marginal. Opposite constant shifts of $u_w$ and $v(\xi)$ leave the conditional law unchanged. Positivity and uniqueness of the conditional law determine every sum $u_w+v(\xi)$, leaving only this shift.

For Pearson, $f'(r)=r-1$. When $q_w(\xi)>0$, complementary slackness gives the affine expression; when $q_w(\xi)=0$, the same conditions make that expression nonpositive. This gives the positive-part formula. The normalization sum is continuous in $v$, tends from zero to infinity, and is strictly increasing wherever positive. Its value therefore equals one at a unique $v$. The same opposite shift leaves the Pearson formula unchanged, but Pearson solutions may have disconnected positive support and additional multiplier nonuniqueness.
\end{proof}

\begin{proof}[Proof of \cref{prop:lambda-budget}]
Let $v(d)$ be the minimum cost, interpreted as an infimum, under divergence budget $d$. Convexity of the divergence makes $v$ convex and nonincreasing. Slater's condition and the integrable cost envelope make it finite in a neighborhood of $\bar D$, so it has a supporting slope $-\lambda\leq0$ there. For any feasible coupling $\pi$ with finite divergence $D$, this gives $\E_\pi c\geq v(D)\geq v(\bar D)-\lambda(D-\bar D)$. A constrained optimizer attains equality in the resulting Lagrangian bound and therefore solves \eqref{eq:f-transport}. When $\lambda=0$, the objective is interpreted as the unregularized cost.  If $0\leq\lambda_1<\lambda_2$ and $\pi_j$ minimizes
the regularized objective at $\lambda_j$, the two optimality inequalities imply
\begin{equation*}
 (\lambda_2-\lambda_1)
 \{D_f(\pi_2\Vert\bP\otimes\mu)-D_f(\pi_1\Vert\bP\otimes\mu)\}\leq0.
\end{equation*}
This proves monotonicity.
\end{proof}

\subsection{Tournament form}\label{app:proof-exponential-tournament}

\begin{proof}[Proof of \cref{thm:synthid-chi2}]
First integrate out the two internal candidate draws. Conditional on $\boldsymbol G$, let $q=q(\boldsymbol G)$. If $G_w=1$, an occurrence of token
$w$ wins against a second draw with probability $1-q/2$. If $G_w=0$, it wins
with probability $(1-q)/2$.  Either candidate position can contain $w$, so
\begin{equation*}
 \PP(W_{\mathrm{next}}=w\mid\boldsymbol G)
 =\begin{cases}
   P_w(2-q),&G_w=1,\\
   P_w(1-q),&G_w=0,
  \end{cases}
 =P_w\{1+G_w-q(\boldsymbol G)\}.
\end{equation*}
This proves \eqref{eq:synthid-token-kernel}.

The pointwise Pearson optimization is established by \citet[Theorems~D.7--D.8]{gloaguen2026unified}. We verify its fixed-marginal formulation directly. Write
$r(w,\boldsymbol G)=\pi(w\mid\boldsymbol G)/P_w$. The proposed density ratio $r^*(w,\boldsymbol G)=1+G_w-q(\boldsymbol G)$ is nonnegative and satisfies both marginal constraints:
\begin{equation*}
 \sum_wP_wr^*(w,\boldsymbol G)=1,
 \qquad
 \E_{\boldsymbol G}[r^*(w,\boldsymbol G)]=1,
\end{equation*}
where the second equality follows from $\E[G_w]=\E[q(\boldsymbol G)]=1/2$.
For $f_{\chi^2}(r)=(r-1)^2/2$, the KKT equation
\eqref{eq:kkt-general} holds with $u_w=0$ and
$v(\boldsymbol G)=-q(\boldsymbol G)$:
\begin{equation*}
 f_{\chi^2}'\{r^*(w,\boldsymbol G)\}
 =G_w-q(\boldsymbol G)
 =u_w+v(\boldsymbol G)-c(w,\boldsymbol G).
\end{equation*}
Because the problem is convex, these KKT conditions, together with primal and dual feasibility, are sufficient for optimality. Strict convexity of the Pearson objective gives uniqueness on the support of
$\bP$, proving the claimed OT characterization.
\end{proof}

\subsection{Local universality}\label{app:proof-local-universality}

\begin{proof}[Proof of \cref{thm:f-local}]
Write $q_{wj}=P_w\mu_j$ and use the weighted inner product
\[
 \langle A,B\rangle_q=\sum_{w,j}q_{wj}A_{wj}B_{wj}.
\]
Every coupling can be represented by its density ratio
$r_{wj}=\pi_{wj}/q_{wj}$ and by $h=r-1$.  The two marginal constraints are
equivalent to $h\in\mathcal H$, where
\[
 \mathcal H=\left\{h:
 \sum_j\mu_jh_{wj}=0\ \text{for every }w,\quad
 \sum_wP_wh_{wj}=0\ \text{for every }j
 \right\}.
\]
For any array $A$, let $A^\circ$ denote the result of applying the
double-centering operation in \eqref{eq:weighted-double-centering} to $A$.
This is its orthogonal projection onto $\mathcal H$ under
$\langle\cdot,\cdot\rangle_q$. Indeed, $A^\circ\in\mathcal H$ and
$A-A^\circ$ is the sum of a row-only and a column-only array, both orthogonal
to $\mathcal H$.

Put $t=\lambda^{-1}$. After dividing the objective by $\lambda$ and subtracting the constant independent cost term, the problem is equivalent to minimizing
\begin{equation}\label{eq:local-ift-objective}
 \Phi_t(h)=\sum_{w,j}q_{wj}f(1+h_{wj})
 +t\langle c,h\rangle_q
\end{equation}
over $h\in\mathcal H$ with $h\geq-1$.  This feasible set is compact: because
the marginals have full support, every feasible density ratio is bounded
coordinatewise.  At $t=0$, the unique minimizer is $h=0$: convexity and $f'(1)=0$ give $f(r)\geq f(1)=0$, and $f''(1)>0$ excludes any other zero.

If $h_t$ is any minimizer of \eqref{eq:local-ift-objective}, comparison with
$h=0$ gives
\[
 0\leq\sum_{w,j}q_{wj}f(1+h_{t,wj})
 \leq -t\langle c,h_t\rangle_q=O(t).
\]
Compactness and uniqueness of the zero therefore imply $h_t\to0$.  Hence all
minimizers are interior for sufficiently small $t$, and $f''$ is strictly
positive on the common neighborhood that contains them.  The objective is
then strictly convex there, so the optimizer is unique.

Let $\mathsf P_{\mathcal H}$ denote weighted orthogonal projection onto
$\mathcal H$.  The interior first-order condition is
\begin{equation}\label{eq:local-projected-kkt}
 \mathcal F(h,t):=
 \mathsf P_{\mathcal H}\{f'(1+h)+tc\}=0.
\end{equation}
At $(h,t)=(0,0)$, the derivative of $\mathcal F$ with respect to $h$, as a
map from $\mathcal H$ to itself, is the identity because $f''(1)=1$.
The implicit-function theorem therefore gives a twice continuously
differentiable solution $h(t)\in\mathcal H$ near zero.  Differentiating
\eqref{eq:local-projected-kkt} once and twice at zero yields
\[
 h'(0)=-c^\circ,
 \qquad
 h''(0)=-f'''(1)\left\{(c^\circ)^2\right\}^\circ.
\]
Taylor expansion of $h(t)$ proves \eqref{eq:local-expansion}.

Let $\varsigma=f'''(1)$ and
$d=\{(c^\circ)^2\}^\circ$.  The expansion just obtained is
\[
 h=-tc^\circ-\frac{\varsigma t^2}{2}d+o(t^2).
\]
Because $h,c^\circ\in\mathcal H$, additive row and column components of the
cost vanish in the weighted inner product.  The projection identity also
gives $\langle c^\circ,d\rangle_q=M_{3,c}$.  Consequently,
\[
 \langle c,h\rangle_q
 =-t\sigma_c^2-\frac{\varsigma t^2}{2}M_{3,c}+o(t^2),
\]
which is the stated cost expansion. Uniformly over the finite table,
Taylor's theorem gives
\[
 f(1+h)=\frac{h^2}{2}+\frac{\varsigma h^3}{6}+o(|h|^3).
\]
Substituting the expansion of $h$ and again using the projection identity
gives
\[
 \sum_{w,j}q_{wj}f(1+h_{wj})
 =\frac{t^2}{2}\sigma_c^2
 +\frac{\varsigma t^3}{3}M_{3,c}+o(t^3),
\]
which proves the stated divergence expansion.

Finally, for two normalized generators $f$ and $g$, subtraction of their
density-ratio expansions gives
\[
 \lambda^2(r^f-r^g)
 \longrightarrow
 -\frac{f'''(1)-g'''(1)}{2}
 \left\{(c^\circ)^2\right\}^\circ
\]
coordinatewise.  Since
$\E_\Xi\TV(\pi^f(\cdot\mid\Xi),\pi^g(\cdot\mid\Xi))
=\frac12\sum_{w,j}q_{wj}|r^f_{wj}-r^g_{wj}|$, finiteness of the table proves
the stated total-variation limit.
\end{proof}

\subsection{Hard limit}\label{app:proof-hard-limit}

\begin{proof}[Proof of \cref{thm:hard-limit}]
Comparing the regularized optimizer with $\pi_0$ gives both the cost
bound and the limiting result. Write $C_0=\E_{\pi_0}c$ for the
unregularized optimal cost. By optimality,
\begin{equation*}
 \E_{\pi_\lambda^f}c+\lambda D_f(\pi_\lambda^f\Vert\bP\otimes\mu)
 \leq C_0+\lambda D_f(\pi_0\Vert\bP\otimes\mu).
\end{equation*}
The divergence on the left is nonnegative, so
$0\leq\E_{\pi_\lambda^f}c-C_0
\leq\lambda D_f(\pi_0\Vert\bP\otimes\mu)$, proving
\eqref{eq:hard-value-rate} and $\E_{\pi_\lambda^f}c\to C_0$.
The feasible couplings form a closed, bounded set of finite matrices.
Every sequence $\lambda_k\downarrow0$ therefore has a subsequence
along which $\pi_{\lambda_k}^f$ converges entrywise to a feasible
coupling $\bar\pi$. Since the expected cost is a finite sum,
$\E_{\bar\pi}c=\lim_k\E_{\pi_{\lambda_k}^f}c=C_0$, so
$\bar\pi\in\mathcal A_0$. If $\mathcal A_0=\{\pi_0\}$, all such
limits equal $\pi_0$, proving \eqref{eq:hard-endpoint}.

Both rate claims use the fact that, for a unique optimum, the cost
increases at least linearly with distance from $\pi_0$. Discard
zero-mass rows and columns. If only one feasible coupling remains,
both claims are immediate. Otherwise, the finite polytope of feasible
couplings satisfies
\begin{equation*}
 \E_\pi c-C_0\geq\delta\|\pi-\pi_0\|_1
 \qquad\text{for every feasible }\pi
\end{equation*}
for some $\delta>0$. To see this, take $\delta$ to be the minimum
of $(\E_v c-C_0)/\|v-\pi_0\|_1$ over its vertices $v\ne\pi_0$.
This minimum is positive because there are finitely many vertices
and $\pi_0$ is the unique minimizer. Expressing any feasible coupling
as a convex combination of vertices and applying the triangle
inequality gives the bound.

For KL, the possible gain in entropy determines how far the optimizer
can move from $\pi_0$. Let $d$ be the number of remaining table entries
and put $t=\|\pi_\lambda^{\rm KL}-\pi_0\|_1/2$.
With fixed marginals,
$\KL{\pi}{\bP\otimes\mu}=H(\bP)+H(\mu)-H(\pi)$,
where $H(\pi)$ is the entropy of the joint table.
The entropy increase is at most $h_2(t)+t\log(d-1)$, where
$h_2(t)=-t\log t-(1-t)\log(1-t)$.
Indeed, couple two variables with laws $\pi_\lambda^{\rm KL}$
and $\pi_0$ so that they differ with probability $t$.
Conditional on a mismatch and one variable, the other has at most
$d-1$ possible values. Conditioning on this event bounds their
entropy difference as claimed. Combining this bound with optimality,
the cost bound above and $h_2(t)\leq t\log(e/t)$ gives, for $t>0$,
\begin{equation*}
 2\delta t
 \leq\lambda\{H(\pi_\lambda^{\rm KL})-H(\pi_0)\}
 \leq\lambda t\log\!\frac{e(d-1)}{t}.
\end{equation*}
Rearranging yields
$\|\pi_\lambda^{\rm KL}-\pi_0\|_1
\leq2e(d-1)e^{-2\delta/\lambda}$, which also holds for $t=0$.
Thus we may take $a=2e(d-1)$ and $b=2\delta$.

For Pearson, the decrease in the penalty is bounded by a constant
times the distance from $\pi_0$, so a sufficiently small $\lambda$
cannot offset the increase in cost. The divergence has gradient
$g_{wj}=\pi_0(w,j)/(P_w\mu_j)-1$ at $\pi_0$.
Writing $L=\max_{w,j}|g_{wj}|$, convexity gives
\begin{equation*}
 D_{\chi^2}(\pi\Vert\bP\otimes\mu)
 -D_{\chi^2}(\pi_0\Vert\bP\otimes\mu)
 \geq -L\|\pi-\pi_0\|_1.
\end{equation*}
The regularized objective difference is therefore at least
$(\delta-\lambda L)\|\pi-\pi_0\|_1$.
For $0<\lambda<\lambda_*:=\delta/(1+L)$, it is strictly positive
unless $\pi=\pi_0$, proving exact recovery.
\end{proof}

\subsection{Block OT solver and entropy guarantees}\label{app:proof-block-solver}

\begin{proof}[Proof of \Cref{prop:main-information-monotone}]
Let $0<\lambda_1<\lambda_2$, and denote $\boldsymbol\pi_i=\boldsymbol\pi_{\lambda_i}$, $S_i=\langle\boldsymbol\pi_i,\boldsymbol G\rangle$ and $D_i=\KL{\boldsymbol\pi_i}{\boldsymbol P^{\rm blk}\otimes\boldsymbol u_m}$ for simplicity. Since $\boldsymbol\pi_1$ and $\boldsymbol\pi_2$ maximize
\eqref{eq:main-block-ot} at $\lambda_1$ and $\lambda_2$,
respectively, we have $S_1-\lambda_1D_1\geq S_2-\lambda_1D_2$, and $S_2-\lambda_2D_2\geq S_1-\lambda_2D_1.$
Adding these inequalities yields $(\lambda_2-\lambda_1)(D_1-D_2)\geq0$, so $D_1\geq D_2$. If $D_1=D_2$, the two optimality inequalities imply $S_1=S_2$,
so $\boldsymbol\pi_2$ is also optimal at $\lambda_1$. For fixed $\lambda_1>0$, the objective in \eqref{eq:main-block-ot} is strictly concave in $\boldsymbol\pi$,
so its optimizer is unique. Thus $D_1=D_2$ implies $\boldsymbol\pi_1=\boldsymbol\pi_2$, so $D_1>D_2$ whenever $\boldsymbol\pi_1\neq\boldsymbol\pi_2$.
\end{proof}

\begin{proof}[Proof of \Cref{thm:main-feedback-rate}]
Put $\phi(\theta)=\log \beta_{\rm eff}(\theta)-\log\beta$. Then $\phi(\theta^\star)=0$ and $\phi'(\theta)=-\nu(\theta)$. By the definition of $e_s$, the update is $\theta_{s+1}=\operatorname{proj}_\Theta\{\theta_s+a\phi(\theta_s)+ae_s\}$. Before projection, the mean-value theorem gives $\theta_s+a\phi(\theta_s)-\theta^\star=\{1-a\nu(\xi_s)\}(\theta_s-\theta^\star)$ for some $\xi_s$ between $\theta_s$ and $\theta^\star$. Projection onto an interval containing $\theta^\star$ is nonexpansive, so \cref{ass:main-feedback-regularity} gives $|\theta_{s+1}-\theta^\star|\leq q|\theta_s-\theta^\star|+a|e_s|$. Iterating this inequality proves the result.
\end{proof}

\begin{proof}[Proof of \Cref{thm:main-block-structure}]
We first verify that averaging over the selected column recovers the NTP distribution. For $w\in\mathcal A$ and $b=g(w)$, the sampling rule gives $Q(w\mid j)=m\pi^\star(b,j)P_w/P_b^{\rm blk}$. Since the row sums of $\boldsymbol\pi^\star$ are $P_b^{\rm blk}$,
\[
\frac1m\sum_{j=1}^m Q(w\mid j)
=\frac{P_w}{P_b^{\rm blk}}\sum_{j=1}^m\pi^\star(b,j)
=P_w.
\]
Both sides are zero for $w\notin\mathcal A$.

We next show that the token $W_{\mathrm{next}}$ and its block $B_{\mathrm{next}}=g(W_{\mathrm{next}})$ carry the same mutual information about the selected column $J$. Within block $b$, the sampling rule gives $Q(w\mid j)/P_w=m\pi^\star(b,j)/P_b^{\rm blk}$, which does not depend on the individual token. By the definition of mutual information,
\begin{align*}
I_{\pi^{\rm tok}}(W_{\mathrm{next}};J)
&=\frac1m\sum_{j=1}^m\sum_{w\in\mathcal A}
Q(w\mid j)\log\frac{Q(w\mid j)}{P_w}\\
&=\sum_{b,j}\pi^\star(b,j)
\log\frac{m\pi^\star(b,j)}{P_b^{\rm blk}}\\
&=\KL{\boldsymbol\pi^\star}{\boldsymbol P^{\rm blk}\otimes\boldsymbol u_m}
=I_{\boldsymbol\pi^\star}(B_{\mathrm{next}};J).
\end{align*}
The second equality groups tokens by block and uses $\sum_{w:g(w)=b}Q(w\mid j)=m\pi^\star(b,j)$.

To obtain the entropy identity, expand the logarithm in the
definition of mutual information:
\begin{align*}
	I_{\pi^{\rm tok}}(W_{\mathrm{next}};J)
	&=\frac1m\sum_{j,w}Q(w\mid j)\log Q(w\mid j)
	-\sum_w\left\{\frac1m\sum_jQ(w\mid j)\right\}\log P_w\\
	&=-\frac1m\sum_jH\{\boldsymbol Q(\cdot\mid j)\}
	-\sum_wP_w\log P_w\\
	&=H(\boldsymbol P)-\E_JH\{\boldsymbol Q(\cdot\mid J)\}.
\end{align*}
The second equality uses the marginal identity
$m^{-1}\sum_jQ(w\mid j)=P_w$ established above.

Finally, mutual information cannot exceed the entropy of either
variable, because conditional entropy is nonnegative, that is, $I_{\boldsymbol\pi^\star}(B_{\mathrm{next}};J)
=H(B_{\mathrm{next}})-H(B_{\mathrm{next}}\mid J)
\leq H(B_{\mathrm{next}}),$
and similarly
$I_{\boldsymbol\pi^\star}(B_{\mathrm{next}};J)
=H(J)-H(J\mid B_{\mathrm{next}})\leq H(J)$.
Since $B_{\mathrm{next}}\sim\boldsymbol P^{\rm blk}$ and
$J\sim\operatorname{Unif}([m])$, these inequalities give
\[
I_{\boldsymbol\pi^\star}(B_{\mathrm{next}};J)
\leq\min\{H(\boldsymbol P^{\rm blk}),\log m\}.
\]

\end{proof}

\begin{proof}[Proof of the almost-sure convergence in \Cref{rem:large-sample-interpretation}]
For each $t$, define
\[
 D_t = H\{\boldsymbol Q_t(\cdot\mid J_t)\}
 - \mathbb E[H\{\boldsymbol Q_t(\cdot\mid J_t)\} \mid \mathcal G_t].
\]
By the uniformity of $J_t$ and \Cref{thm:main-block-structure},
\[
 \mathbb E[H\{\boldsymbol Q_t(\cdot\mid J_t)\} \mid \mathcal G_t]
 = \frac1m\sum_{j=1}^{m} H\{\boldsymbol Q_t(\cdot\mid j)\}
 = H(\boldsymbol P_t)
 - \KL{\boldsymbol\pi_t^\star}{\boldsymbol P_t^{\rm blk}\otimes\boldsymbol u_m}.
\]
Substituting this into the definition of $\widehat R_n$, the difference
in the convergence statement equals
\[
 \frac{n^{-1}\sum_{t=1}^{n} D_t}
      {n^{-1}\sum_{t=1}^{n} H(\boldsymbol P_t)}.
\]
It remains to show that the numerator vanishes almost surely. Each
$D_t$ is $\mathcal G_{t+1}$-measurable and satisfies
$\mathbb E[D_t \mid \mathcal G_t] = 0$. Since every entropy lies in
$[0, \log|\Voca|]$, we also have $|D_t| \le \log|\Voca|$. Thus
$(D_t)_{t\ge1}$ is a bounded martingale difference sequence, and the
Azuma--Hoeffding inequality gives, for every $\varepsilon > 0$,
\[
 \mathbb P\Bigl(\Bigl|\frac1n\sum_{t=1}^{n} D_t\Bigr| > \varepsilon\Bigr)
 \le 2\exp\Bigl(-\frac{n\varepsilon^2}{2\log^2|\Voca|}\Bigr).
\]
The right-hand side is summable in $n$. By the Borel--Cantelli lemma,
$n^{-1}\sum_{t=1}^{n} D_t \to 0$ almost surely. Finally, the liminf
condition keeps the denominator bounded away from zero for all large
$n$, almost surely. The ratio therefore converges to zero almost
surely.
\end{proof}

\subsection{Detection results}\label{app:proof-detection}

\begin{proof}[Proof of \Cref{prop:power-entropy-bound}]
Under \Cref{hyp:conditional-detection-pairs}, the KL chain rule gives
\[
D_{\rm KL}(P_1^{(n)}\Vert P_0^{(n)})
=\sum_{t=1}^n\E_1 D_{\rm KL}(\pi_t\Vert\boldsymbol P_t\otimes\mu)
=\mathcal I_n.
\]
For any level-$\alpha$ test $\varphi\in[0,1]$, the total-variation bound and Pinsker's inequality give $\E_1\varphi\leq\E_0\varphi+\TV(P_1^{(n)},P_0^{(n)})\leq\alpha+\sqrt{\mathcal I_n/2}$. Power is also at most one, proving \eqref{eq:general-power-entropy}. If $\mathcal I_n=0$, the two laws coincide, and the constant randomized test $\varphi=\alpha$ attains optimal power $\alpha$. Rearranging the bound shows that power at least $\alpha+\varepsilon$ requires $\mathcal I_n\geq2\varepsilon^2$.
\end{proof}

\begin{proof}[Proof of \Cref{thm:local-pareto-frontier}]
By the Neyman--Pearson lemma, an upper-tail likelihood-ratio test is optimal. Its level-$\alpha$ null threshold converges to $-\mathcal I_\infty+\sqrt{2\mathcal I_\infty}\,z_{1-\alpha}$, with randomization at finite-sample atoms if needed. The alternative Gaussian limit therefore gives power $\Phi(\sqrt{2\mathcal I_\infty}-z_{1-\alpha})$. Since $\mathcal I_n\to \mathcal I_\infty$, this equals $\Phi(\sqrt{2\mathcal I_n}-z_{1-\alpha})+o(1)$. When $D_{\rm KL}(\pi_t\Vert\boldsymbol P_t\otimes\mu)=\beta H(\boldsymbol P_t)$ almost surely under $H_1$ at every position, taking expectations and summing gives $\mathcal I_n=\beta\mathcal H_n$, yielding the second expression.
\end{proof}

\begin{proof}[Proof of \Cref{thm:weighted-score-limit}]
Under $H_0$, the increments $\omega_t(Y_t-\mu_0)$ have conditional mean zero and accumulated conditional variance $s_{0,n}^2$. Dividing their sum by $a_{0,n}$ gives limiting variance one and the assumed conditional Lindeberg condition. The martingale central limit theorem, followed by $s_{0,n}/a_{0,n}\to1$, yields the null limit \citep{hall1980martingale}.

Under $H_1$, write $\varepsilon_t=Y_t-\E_1(Y_t\mid\mathcal F_{t-1})$ and decompose the statistic as
\begin{equation*}
 Z_n(Y;\boldsymbol\omega)
 =\Delta_n(\boldsymbol\omega)
 +\frac{\sum_t\omega_t\varepsilon_t}{s_{0,n}}.
\end{equation*}
The same theorem applied with $a_{1,n}$ gives a centered Gaussian limit with variance $\tau^2$. Slutsky's theorem and $\Delta_n\to\delta$ then give $N(\delta,\tau^2)$. Its upper-tail probability at $z_{1-\alpha}$ is the stated power. Finally, Cauchy--Schwarz bounds $\sum_t\omega_td_t$ by $\|\boldsymbol\omega\|_2\|\boldsymbol d\|_2$, with equality when $\boldsymbol\omega$ is proportional to $\boldsymbol d$. If every $d_t=0$, all nonzero weight vectors give zero drift.
\end{proof}

\begin{proof}[Proof of \Cref{prop:ours-entropy-weighting}]
At a fixed position and history, let $V_t(I)$ be the largest mean standardized Gumbel value over couplings with KL divergence at most $I$. Mixing feasible couplings shows that $V_t$ is concave, and independence gives $V_t(0)=0$. To identify the other endpoint, let $B_t$ maximize $\log P_{t,b}^{\rm blk}+Z_{t,b}$. The Gumbel-max identity gives $\E\max_b(\log P_{t,b}^{\rm blk}+Z_{t,b})=\gamma$ and $B_t\sim\boldsymbol P_t^{\rm blk}$, so $\E Z_{t,B_t}=\gamma+H(\boldsymbol P_t^{\rm blk})$. This deterministic coupling has KL divergence $H(\boldsymbol P_t^{\rm blk})$ and mean standardized value $\sqrt6H(\boldsymbol P_t^{\rm blk})/\pi$. Concavity between the two endpoints therefore gives $V_t(I)\geq\sqrt6I/\pi$ for $0\leq I\leq H(\boldsymbol P_t^{\rm blk})$. The assumed constrained optimizer attains $V_t(I)$. A KL-regularized optimizer also attains this value at its achieved KL budget, since a better feasible score would improve the regularized objective. Substituting $I=\beta H(\bP_t)$ and summing the weighted positionwise shifts proves the bound. Cauchy--Schwarz shows that its right-hand side is maximized by $\omega_t\propto H(\bP_t)$.
\end{proof}

\subsection{Speculative sampling guarantees}\label{app:proof-speculative-sampling}

\begin{proof}[Proof of \Cref{prop:shared-key-preservation}]
Fix the keyed pseudorandom values at each position. For every preceding text $w_{<t}$, $\boldsymbol Q_t^{\rm d}(\cdot\mid w_{<t},\xi_t^{\rm d})$ and $\boldsymbol Q_t^{\rm t}(\cdot\mid w_{<t},\xi_t^{\rm t})$ are then fixed token distributions. They therefore define a draft model and a target model to which block verification can be applied. Algorithm~\ref{alg:shared-key-speculative} samples from the former and uses both in \eqref{eq:shared-block-ratios}--\eqref{eq:shared-block-residual}. With the independent sampling randomness in \Cref{ass:shared-key-verification}, \citet[Theorem~1]{sun2025blockverification} gives the target sequence distribution on the right-hand side of \eqref{eq:shared-conditional-sequence}.
\end{proof}

\begin{proof}[Proof of \Cref{cor:shared-key-unbiasedness}]
	For a fixed text $w_{1:n}$, taking expectations on both sides of \eqref{eq:shared-conditional-sequence} gives
	\begin{align*}
		\mathbb{P}_{\rm SD}(W_{1:n}=w_{1:n})
		&=\E_{\Xi_{1:n}^{\rm t}}\prod_{t=1}^nQ_t^{\rm t}(w_t\mid w_{<t},\Xi_t^{\rm t})\\
		&=\prod_{t=1}^n\E_{\Xi_t^{\rm t}}Q_t^{\rm t}(w_t\mid w_{<t},\Xi_t^{\rm t})\\
		&=\prod_{t=1}^nP_t^{\rm t}(w_t\mid w_{<t}).
	\end{align*}
	The second equality uses independence across positions, since $w_{1:n}$ is fixed. The last uses the assumed single-position unbiasedness of the watermarked target distributions.
\end{proof}

\begin{proof}[Proof of \Cref{prop:shared-key-entropy}]
By \Cref{prop:shared-key-preservation}, dividing the probability of $w_{1:t}=(w_{<t},w)$ by that of $w_{<t}$ gives
\[
\mathbb{P}_{\rm SD}(W_t=w\mid W_{<t}=w_{<t},\Xi_{1:t}^{\rm d}=\xi_{1:t}^{\rm d},\Xi_{1:t}^{\rm t}=\xi_{1:t}^{\rm t})
=Q_t^{\rm t}(w\mid w_{<t},\xi_t^{\rm t}).
\]
The two conditional distributions therefore have the same entropy. This holds for every choice of $\xi_{1:t}^{\rm d}$, since the right-hand side does not depend on the draft pseudorandom values. Taking expectations over the pseudorandomness conditional on $W_{<t}=w_{<t}$ also gives the same average retained entropy. Independence across positions ensures that conditioning on $W_{<t}=w_{<t}$ does not change the distribution of $\Xi_t^{\rm t}$.
\end{proof}